\pdfoutput=1

\documentclass[11pt,letterpaper]{article}

\usepackage[margin=1in]{geometry}
\usepackage{times}
\usepackage{xspace}
\usepackage[dvipsnames]{xcolor}
\usepackage{graphicx}
\usepackage{booktabs}
\usepackage[numbers,sort&compress]{natbib}
\usepackage[format=plain,labelformat=simple,labelsep=period,font=small,compatibility=false]{caption}
\usepackage[font=footnotesize,skip=3pt,subrefformat=parens]{subcaption}
\usepackage[hyphens]{url}
\usepackage{adjustbox}
\makeatletter
\DeclareRobustCommand\onedot{\futurelet\@let@token\@onedot}
\def\@onedot{\ifx\@let@token.\else.\null\fi\xspace}

 \def\vs{\emph{vs}\onedot}

\makeatother

\usepackage{amsmath, amsthm, amssymb}
\usepackage{mathtools}
\usepackage{bm}
\usepackage{bbm}
\usepackage{xcolor}
\usepackage[normalem]{ulem}
\usepackage{algorithm}
\usepackage{algpseudocode}
\usepackage{placeins}
\usepackage{tikz}
\usetikzlibrary{positioning, arrows.meta, calc, fit, backgrounds,
  patterns, decorations.pathreplacing}
\definecolor{ink}{RGB}{0,0,0}
\definecolor{muted}{RGB}{77,77,77}
\definecolor{panelfill}{RGB}{247,247,247}
\definecolor{paneledge}{RGB}{191,191,191}
\definecolor{trainline}{RGB}{217,95,2}
\definecolor{trainfill}{RGB}{253,224,197}
\definecolor{frozenline}{RGB}{49,104,155}
\definecolor{frozenfill}{RGB}{214,228,242}
\definecolor{creditline}{RGB}{27,128,90}
\definecolor{creditfill}{RGB}{210,238,224}
\definecolor{chunkline}{RGB}{117,80,170}
\definecolor{deployline}{RGB}{176,132,0}
\definecolor{deployfill}{RGB}{255,243,201}
\definecolor{basered}{RGB}{200,32,38}
\definecolor{accent}{RGB}{37,72,246}
\definecolor{inkc}{RGB}{43,43,43}
\definecolor{mutedc}{RGB}{90,90,90}
\definecolor{linkc}{RGB}{140,140,136}
\definecolor{keyline}{RGB}{190,190,184}
\definecolor{plotgray}{RGB}{154,154,154}
\definecolor{plotlightblue}{RGB}{127,179,217}
\definecolor{plotblue}{RGB}{0,114,178}
\definecolor{plotverm}{RGB}{213,94,0}
\definecolor{plotink}{RGB}{34,34,34}
\definecolor{plotmuted}{RGB}{102,102,102}
\definecolor{plothair}{RGB}{187,187,187}

\newcommand{\figtitlefont}{\fontsize{9}{11}\selectfont\bfseries}
\newcommand{\figlabelfont}{\fontsize{8}{9.5}\selectfont}
\newcommand{\fignotefont}{\fontsize{7}{8.4}\selectfont}

\newcommand{\lwhair}{0.5pt}
\newcommand{\lwstd}{0.8pt}
\newcommand{\lwemph}{1.2pt}

\tikzset{
  figpanel/.style={draw=paneledge, fill=panelfill, rounded corners=2pt,
      line width=\lwhair},
  figbox/.style={draw=black, fill=white, rounded corners=2pt,
      line width=\lwstd, align=center},
  figarrow/.style={-{Stealth[length=4pt]}, line width=\lwstd, draw=black!75},
  figphoto/.style={draw=ink!40, line width=\lwhair},
  figtitle/.style={font=\figtitlefont, text=ink, inner sep=0pt},
  figicon/.style={baseline=0pt, line cap=round, line join=round},
}

\newcommand{\panellabel}[2]{(#1)\hspace{0.45em}#2}

\usepackage{fontawesome5}
\newcommand{\trainicon}{\textcolor{trainline}{\faFire}}
\newcommand{\frozenicon}{\textcolor{frozenline}{\faSnowflake}}
\usepackage{colortbl}
\colorlet{oursrow}{plotblue!12}
\newcommand{\oursrow}{\rowcolor{oursrow}}

\theoremstyle{plain}

\theoremstyle{definition}

\theoremstyle{remark}

\DeclarePairedDelimiterX{\infdiv}[2]{(}{)}{#1\;\delimsize\|\;#2}

\newcommand{\gridtimeaxis}[1]{%
  \draw[-{Stealth[length=4pt]}, black!60, line width=0.5pt]
      ($(g.north west)+(0,0.12)$) -- ($(g.north east)+(0,0.12)$);
  \foreach \t [count=\c from 0] in {#1} {
    \coordinate (tk) at ($(g.north west)!{(\c+0.5)/6}!(g.north east)+(0,0.12)$);
    \draw[black!60, line width=0.5pt] ($(tk)+(0,-0.05)$) -- ($(tk)+(0,0.05)$);
    \node[above, font=\scriptsize, inner sep=1.5pt] at ($(tk)+(0,0.04)$)
        {\t\,s};
  }}

\newcommand{\qualgrid}[3][\dimexpr\textwidth-0.45cm\relax]{%
  \begin{tikzpicture}
    \node[inner sep=0pt, anchor=south west] (g) at (0,0)
        {\includegraphics[width=#1]{figs/qualitative/#2}};
    \foreach \lab [count=\r from 0] in {Input, Base model, Ours}
      \node[rotate=90, font=\scriptsize\bfseries, inner sep=0pt]
          at ($(g.north west)!{(\r+0.5)/3}!(g.south west)+(-0.22,0)$) {\lab};
    \gridtimeaxis{#3}
  \end{tikzpicture}}

\newcommand{\livegrid}[3][\dimexpr\textwidth-0.45cm\relax]{%
  \begin{tikzpicture}
    \node[inner sep=0pt, anchor=south west] (g) at (0,0)
        {\includegraphics[width=#1]{figs/live/#2}};
    \foreach \lab [count=\r from 0] in {Input, Ours}
      \node[rotate=90, font=\scriptsize\bfseries, inner sep=0pt]
          at ($(g.north west)!{(\r+0.5)/2}!(g.south west)+(-0.22,0)$) {\lab};
    \gridtimeaxis{#3}
  \end{tikzpicture}}

\usepackage{capt-of}
\usepackage[most]{tcolorbox}
\usepackage{microtype}

\newtcolorbox{questionbox}{
  colback=gray!12,
  colframe=black,
  boxrule=0.8pt,
  arc=2mm,
  left=6pt, right=6pt, top=4pt, bottom=4pt,
  fontupper=\itshape
}

\definecolor{linkblue}{rgb}{0.21,0.49,0.74}
\usepackage[breaklinks,colorlinks,allcolors=linkblue]{hyperref}

\title{Recover, Then Reinforce: \\ Post-Training Distilled World Models for Long-Horizon Interaction}

\author{%
Chuyang Ke$^{1}$ \quad
Nikhil Vemuri$^{2}$\thanks{Work done while at Decart.ai.} \quad
Kuangxiao Gu$^{1}$ \quad
Gabriele Serussi$^{1,3}$ \\
Kfir Aberman$^{4}$\footnotemark[1] \quad
Noam Malali$^{1}$ \quad
Chaim Baskin$^{1,3}$ \\[6pt]
$^{1}$Decart.ai \qquad
$^{2}$Massachusetts Institute of Technology \\
$^{3}$INSIGHT Lab, Ben-Gurion University of the Negev, Israel \\
$^{4}$Google DeepMind \\[8pt]
{\normalsize \href{https://chuyangke.github.io/recover-then-reinforce/}{\faGlobe\ Project Page}}
}

\date{}

\begin{document}

\maketitle

\begin{center}
  \includegraphics[width=\textwidth]{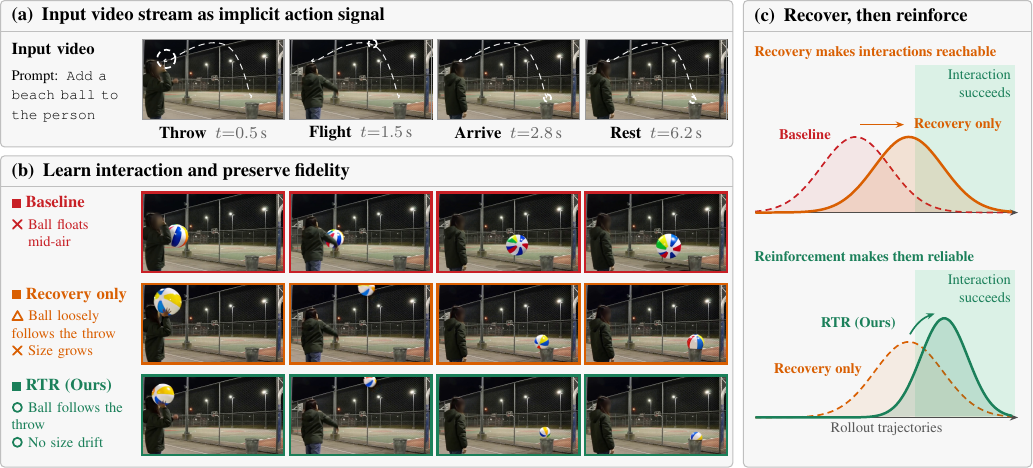}
  \captionof{figure}{
Learning long-horizon interactions in real-time video world models.
(a)~The user's motion in the input video serves as the control signal.
(b)~After adding a virtual object, the model must infer the user's intended action from input pixel stream, and render virtual human-object interaction in the generated world over time autoregressively.
(c)~Compared with the \textcolor{basered}{baseline}, \textcolor{trainline}{recovery} brings successful interactions into the reachable distribution of the distilled world model; \textcolor{creditline}{reinforcement} makes them reliable over long horizons.
}
  \label{fig:teaser}
\end{center}

\begin{abstract}
World models enable interactive generation by evolving virtual environments in response to user actions.
While traditionally driven by discrete controls, real-time video-to-video world models support richer interactions by continuously responding to visual inputs.
Such interactions can span long horizons, requiring the generated world to remain consistent with the input.
However, these behaviors are often sparsely represented in training data and fragile in aggressively distilled autoregressive generators.
Mode-seeking distillation can suppress rare interaction trajectories, leaving successful behaviors inaccessible to reinforcement learning; supervised fine-tuning on the few-step model can degrade generation quality.
We introduce Recover, Then Reinforce (RTR), a two-stage post-training framework for enhancing long-horizon interactions in distilled autoregressive models.
The recovery stage fine-tunes the non-distilled teacher on interaction data and transfers the resulting task vector to the distilled generator, making successful interactions reachable without redistillation.
The reinforcement stage optimizes the recovered generator using its own rollouts through Dual-horizon Autoregressive Video Policy Optimization (DAVPO), which estimates each chunk's advantage at two horizons: short-horizon credit captures its immediate consequences, while long-horizon credit captures its impact over the remainder of the episode.
We evaluate RTR on Lucy, a real-time video world model, across three interaction scenarios: ball interaction, cat following, and punching bag interaction. RTR reduces trajectory error by 73.6\%, 67.8\%, and 21.3\% over the baseline. Live deployments demonstrate that these improvements persist during real-time interaction.
\end{abstract}

\section{Introduction}

Video world models are becoming capable of producing interactive visual environments that evolve in response to user control.
Traditionally, world models often adopt a video game-like setting~\citep{ha2018worldmodels,bruce2024genie,valevski2024gamengen,gao2026lingbotworld}, where generation of the next state is driven by a small, predefined set of explicit actions like arrow keys for moving around.
Real-time video-to-video (V2V) models have recently emerged as a new paradigm of interactive world model~\citep{decart2026lucy}.
They take a live video stream, typically from the user's camera, and re-render it as a virtual world, with applications in character and scene editing, e-commerce, virtual try-on, live streaming, and more.

\begin{figure*}[t]
  \centering
  \includegraphics[width=\textwidth]{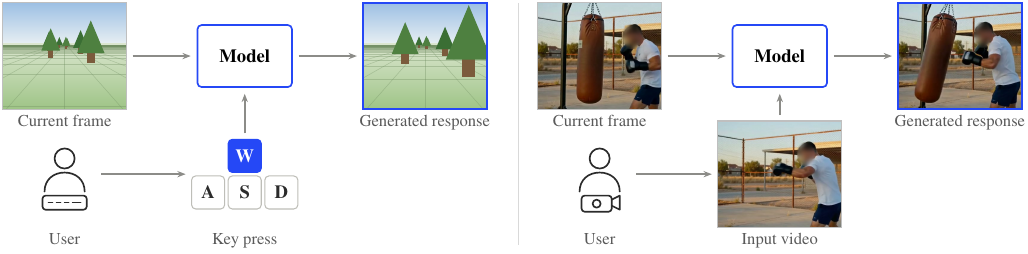}
  \caption{Explicit and implicit control in interactive world models.
  Left: a key-controlled model receives a discrete action from a predefined set
  (here W, A, S, D); pressing W moves the viewpoint forward. Right: a real-time
  video-to-video model has no separate action channel: the user's motion in
  the input video is the control signal. The model infers the punch from
  pixels and renders its physical consequence as the generated bag swings
  away.}
  \label{fig:implicit-control}
\end{figure*}

In this setting there is no separate action channel: the user's motion in the input video is itself the control signal, an open-ended, high-dimensional interface in place of a fixed key set (Figure~\ref{fig:implicit-control}).
The model must infer continuously evolving actions directly from pixels and render their physically plausible consequences over time.
Across these applications, the rendered world contains virtual content that the user acts on: a try-on garment should swing and crease as the user turns, an inserted object should move when struck or carried, and a virtual character should react to the user's movements.
Many such interactions are inherently long-horizon, for example, a virtual basketball thrown by the user toward a wall should smoothly leave the hand, travel, hit the wall, and bounce back, long after the user's throwing motion has ended.
The model must therefore not merely generate plausible frames, but keep the virtual world on a physically consistent trajectory over many frames in response to an implicit action signal.

In practice, maintaining such interactions over time remains challenging in real-time models.
Interactive deployment typically requires aggressively distilled, few-step generators, whose mode-seeking objectives can substantially contract the distribution represented by the original model~\citep{wu2026dpdmd,chen2026dataforcing}.
Long-horizon interactions with virtual content are already sparse in training data, and after distillation, successful trajectories can become extremely rare under the deployed generator.
If successful trajectories lie too far in the tail of the distilled policy, on-policy reinforcement learning (RL) receives little or no positive signal from which to improve.
On the other hand, direct supervised fine-tuning (SFT) of the distilled model is known to degrade its few-step outputs~\citep{miao2025tuning,jiang2026d}, and SFT of the many-step teacher model plus redistillation can be computationally expensive.

These emerging demands and limitations raise a key question:
\begin{questionbox}
Can we recover long-horizon interactions suppressed by distillation and make them reliable in the few-step generator?
\end{questionbox}

To address this, we introduce \emph{Recover, Then Reinforce} (RTR), a novel post-training framework for long-horizon interactions in distilled autoregressive video world models (Figure~\ref{fig:teaser}).
RTR separates the problem into two stages:
\begin{itemize}
\item In the \emph{recovery stage}, we fine-tune the original, non-distilled model, whose richer distribution makes rare interactions easier to learn, and transfer the resulting weight update as a task vector directly to the distilled few-step generator, without redistillation.
This brings successful interactions back into the reachable distribution of the deployed generator.
\item Recovery alone makes the desired interaction reachable but not yet reliable, and degrades few-step video quality.
In the \emph{reinforcement stage}, we therefore optimize the deployed generator on its own rollouts, rewarding consistent trajectory and restoring fidelity to the input.
\end{itemize}

From a reinforcement learning perspective, an autoregressive video model makes a sequence of interaction decisions: each chunk is shaped by the input and the history generated so far, and in turn shapes every chunk in the future.
Reinforcing a long-horizon interaction therefore requires assigning credit to individual decisions at two horizons.
In the basketball example, the ball may fail locally by briefly lagging behind the throwing hand, or globally by leaving the hand too late, traveling in the physically implausible direction, and missing the wall.
A single episode-level outcome cannot tell which decisions caused a failure, while purely local credit ignores whether the interaction is successful after a long horizon.

To address this challenge in autoregressive video world models, we introduce \emph{Dual-horizon Autoregressive Video Policy Optimization} (DAVPO), a group-based reinforcement learning method that credits each chunk at both horizons: a short-horizon advantage from a discounted return over the next few chunks, and a long-horizon advantage from the return over the rest of the episode.
Both returns are computed from state-grounded rewards that compare the interacted object with its target state at every chunk, so they reflect both the timing and the persistence of the interaction.
To the best of authors' knowledge, DAVPO is the first to formulate dual-horizon credit assignment for learning interaction dynamics in autoregressive video world models.

We evaluate RTR on Lucy~\citep{decart2026lucy}, a real-time video-to-video world model, quantitatively across three human--object interactions: ball interaction, cat following, and punching bag interaction, with additional qualitative results on garment zipping.
The two stages play complementary roles: recovery makes the interaction reachable, while reinforcement with DAVPO makes it reliable and restores background fidelity.
Detailed ablations on the ball interaction tasks show that neither stage alone matches their combination.
Our contributions are summarized as follows:
\begin{enumerate}
    \item We identify a long-horizon interaction challenge in real-time video world models: user motion controls virtual content through pixels, but distillation suppresses interaction trajectories that cannot be fully recovered through direct fine-tuning or reinforcement learning.
    \item We propose RTR, which recovers the support of interaction through teacher task-vector transfer without redistillation, then reinforces the recovered few-step generator using its own rollouts.
    \item We introduce DAVPO, which assigns credit to each autoregressively generated video chunk at two horizons: its immediate consequences and its effects over the remainder of the episode.
    \item RTR reduces trajectory error relative to the base Lucy model by 73.6\% for ball interaction, 67.8\% for cat following, and 21.3\% for punching bag interaction, complemented by qualitative live demonstrations.
\end{enumerate}

\section{Related Work}
\label{sec:related_work}

\subsection{Interactive Video World Models}

Interactive video world models generate a video stream in response to a stream of input actions.
Many adopt a game-like interface, in which generation is driven by the user's commands from a small, predefined set, such as keyboard and mouse inputs~\citep{ha2018worldmodels,bruce2024genie,alonso2024diamond,valevski2024gamengen,decart2024oasis,microsoft2025whamm,he2025matrixgame2,gao2026lingbotworld}.
With so few actions, interaction is largely limited to navigating the scene.

Beyond fixed command sets, other world models adopt richer, domain-specific actions, such as ego-vehicle controls~\citep{hu2023gaia1,decart2026oasis3} and robot actions~\citep{yang2023unisim,agarwal2025cosmos}.
Human-centric world models are driven by signals captured from the user, such as tracked poses~\citep{bai2025peva,xie2026generatedreality} and speech~\citep{low2025talkingmachines,xie2025xstreamer,sun2026streamavatar,ki2026avatarforcing,huang2026wanstreamer}.
Recent real-time video-to-video models take the raw video stream itself, typically from the user's camera, as the control signal~\citep{liang2025streamv2v,decart2026lucy}.
With no separate action channel, such models must infer open-ended actions from pixels and render their physical consequences on virtual content in the generated world.
For example, in virtual try-on, when the user pulls the front of a virtual jacket outward, the fabric should lift away from the body and settle back once released.
We therefore study such models as world models: at each step, the action is the user's motion in the incoming video chunk, the state is the world rendered so far, and each generated chunk advances this state in response to the user's motion.

\subsection{Distillation and Support Recovery}

Real-time autoregressive video generators are often distilled from many-step teachers into few-step causal students~\citep{yin2025causvid,huang2025selfforcing,li2026forgewm,ge2026salt}, for example with distribution matching distillation~\citep{yin2024dmd,yin2024dmd2}.
It is known that such objective is mode-seeking and some recent work mitigates it by modifying the distillation objective~\citep{lu2025dmdx,wu2026dpdmd,chen2026dataforcing}. However these methods must be applied when distilling.
For our interactive model, reinforcement learning alone is not feasible, as it can only reinforce behaviors the policy already samples~\citep{yue2025rlbeyond}, but successful interactions lie outside the distilled few-step generator's support.
On the other hand, directly fine-tuning the distilled model degrades its few-step outputs~\citep{miao2025tuning,jiang2026d}, while fine-tuning the teacher from scratch requires computationally expensive redistillation.

Weight-space transfer offers an alternative, enabling fine-tuned behaviors to be transferred between related models~\citep{ilharco2023taskarithmetic,huang2024chatvector,luo2023lcmlora,wang2026casa}.
In the recovery stage, we use this approach to transfer an interaction learned by the teacher into the distilled student, restoring the interaction to the few-step student's support and providing a starting point for RL.

\subsection{Rewards for Diffusion and Flow Post-Training}

Reinforcement learning for diffusion and flow models developed in image generation, including methods like policy gradients~\citep{black2024ddpo,fan2023dpok}, preference optimization~\citep{wallace2024diffusiondpo,liu2025flowdpo}, and group-relative updates~\citep{liu2025flowgrpo,xue2025dancegrpo,luo2026dgpo,he2026neighborgrpo}.
These methods primarily optimize rewards like image quality, prompt alignment, object composition, and text rendering.
Video RL methods follow a similar pattern, rewarding visual quality~\citep{yuan2024instructvideo,prabhudesai2024vader}, motion quality and text alignment~\citep{xue2025dancegrpo}, or physical plausibility as judged by a vision--language model~\citep{cai2026phygdpo}.

However, a visually realistic rollout may still fail to respond correctly to user actions. For example, when a user pulls up a jacket zipper, the generated zipper may fail to follow the hand. Such interaction failures are not reliably captured by visual quality or preference scores. Instead, we use state-grounded rewards that compare the object's state with its target throughout the clip, capturing both the timing and persistence of the interaction.

\subsection{Credit Assignment for Autoregressive Video}

Credit assignment is a central challenge in reinforcement learning for multi-turn large language model (LLM) agents, where the policy makes a sequence of decisions and receives feedback from the environment after each turn. Assigning the same outcome advantage to every turn, as in GRPO~\citep{shao2024deepseekmath}, dilutes the learning signal~\citep{pernot2026drowning}. To address this limitation, multi-turn methods estimate turn-level credit using additional continuations~\citep{kazemnejad2025vineppo}, rollout trees~\citep{ji2026treegrpo}, or repeated visits to the same state~\citep{feng2025gigpo}. Some methods further combine turn-level and episode-level credit~\citep{feng2025gigpo,wei2025mtgrpo,yang2026duca}.

In contrast, reinforcement learning for autoregressive video generation has only recently emerged~\citep{zhang2026rewardforcing,zhang2026astrolabe,zhang2026kvpo,lu2026raven,wang2026tempact,wang2026worldcompass,gu2026worldcycle}. Existing methods typically evaluate entire rollouts or optimize individual clips, despite the inherently multi-turn nature of autoregressive video generation: each generated chunk influences subsequent chunks, while user feedback depends on the generated content. AR-CoPO~\citep{he2026arcopo} assigns credit to a single pivot chunk per group, but does not address credit assignment across the full chunk sequence.

To our knowledge, DAVPO is the first to introduce dual-horizon credit assignment to autoregressive video post-training, combining short-horizon returns evaluated at the same chunk index across a group of rollouts with long-horizon episode returns.

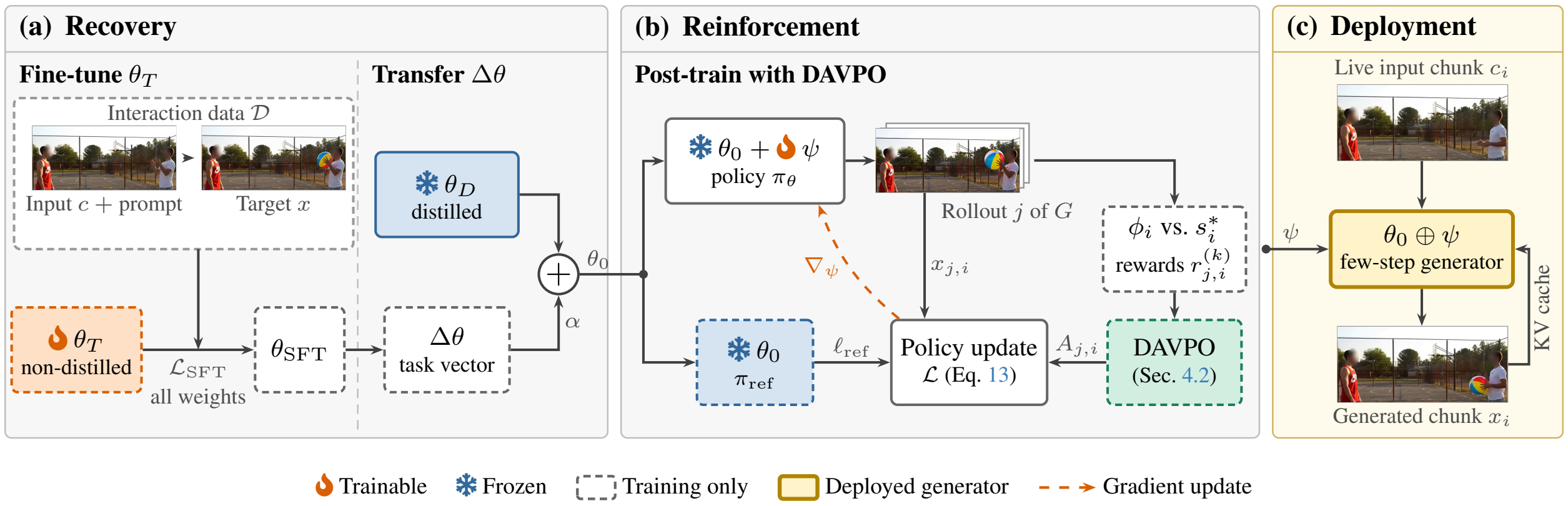
\begin{figure*}[t]
\centering
\begin{adjustbox}{max width=\linewidth}
\begin{tikzpicture}[
    y=0.94cm,
    font=\figlabelfont,
    box/.style={figbox, inner sep=3pt, minimum height=0.95cm},
    train/.style={box, draw=trainline, fill=trainfill},
    frozen/.style={box, draw=frozenline, fill=frozenfill},
    plain/.style={box, draw=black!60},
    credit/.style={box, draw=creditline, fill=creditfill},
    tonly/.style={dash pattern=on 2.2pt off 1.4pt},
    final/.style={box, draw=deployline, fill=deployfill, line width=\lwemph},
    flow/.style={figarrow},
    grad/.style={figarrow, dashed, draw=trainline},
    group/.style={figpanel},
    head/.style={figtitle, anchor=west},
    title/.style={anchor=north west, font=\figlabelfont\bfseries, text=ink,
        inner sep=0pt},
    lab/.style={font=\fignotefont, text=black!70, inner sep=1.5pt},
    thumb/.style={inner sep=0pt, anchor=south west, figphoto},
]
\def\tw{1.6}\def\th{0.709}
\def\dw{1.9}\def\dh{0.842}

\begin{scope}[on background layer]
  \draw[group] (0,-0.30) rectangle (6.75,4.85);
  \draw[group] (6.9,-0.30) rectangle (14.05,4.85);
  \draw[group, draw=deployline!60, fill=deployfill!35]
      (14.2,-0.30) rectangle (17.45,4.85);
  \draw[paneledge, line width=\lwhair]
      (0,4.3) -- (6.75,4.3) (6.9,4.3) -- (14.05,4.3);
  \draw[deployline!60, line width=\lwhair] (14.2,4.3) -- (17.45,4.3);
  \draw[paneledge, line width=\lwhair, densely dashed]
      (3.95,-0.20) -- (3.95,4.2);
\end{scope}
\node[head] at (0.15,4.58) {\panellabel{a}{Recovery}};
\node[head] at (7.05,4.58) {\panellabel{b}{Reinforcement}};
\node[head] at (14.35,4.58) {\panellabel{c}{Deployment}};

\node[title] at (0.15,4.15) {Fine-tune $\theta_T$};
\node[title] at (4.1,4.15) {Transfer $\Delta\theta$};
\node[title] at (7.05,4.15) {Post-train with DAVPO};

\node[thumb] (din) at (0.3,2.65)
    {\includegraphics[width=\tw cm]{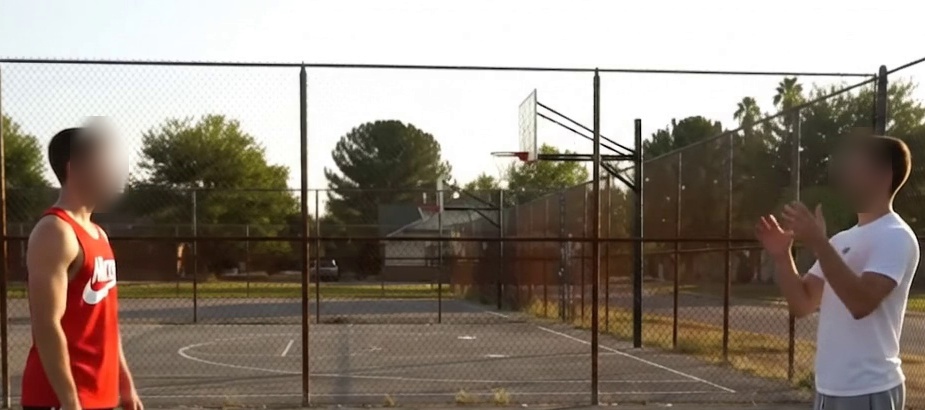}};
\node[thumb] (dgt) at (2.2,2.65)
    {\includegraphics[width=\tw cm]{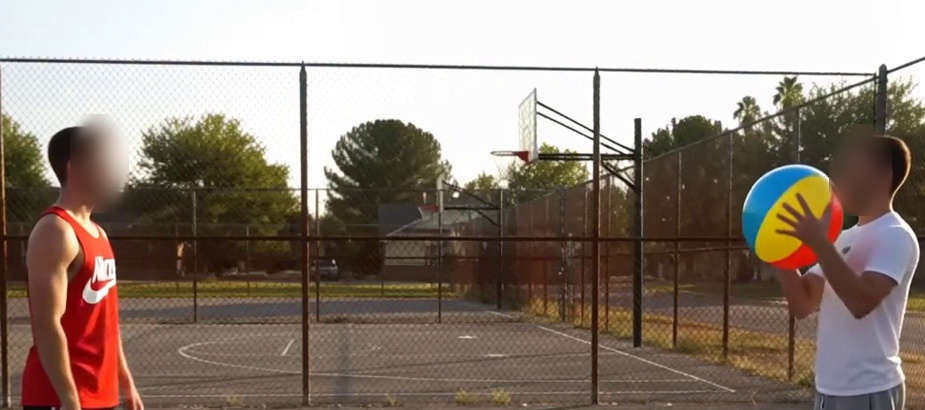}};
\node[lab, anchor=north, align=center] at (din.south)
    {Input $c$ $+$ prompt};
\node[lab, anchor=north, align=center] at (dgt.south)
    {Target $x$};
\node[lab, anchor=south] at ($(din.north)!0.5!(dgt.north)$)
    {Interaction data $\mathcal{D}$};
\draw[flow] ([xshift=0.08cm]din.east) -- ([xshift=-0.08cm]dgt.west);
\begin{scope}[on background layer]
  \draw[black!40, line width=\lwstd, tonly, rounded corners=2pt, fill=white]
      (0.1,1.95) rectangle (3.9,3.75);
\end{scope}

\node[train, tonly, minimum width=1.4cm] (thetaT) at (0.8,0.75)
    {\trainicon\ $\theta_T$\\[-1pt]{\fignotefont non-distilled}};
\node[plain, tonly, minimum width=1.0cm] (thetaSFT) at (3.3,0.75)
    {$\theta_{\mathrm{SFT}}$};
\coordinate (mid1) at ($(thetaT.east)!0.5!(thetaSFT.west)$);
\draw[flow] (thetaT) -- node[lab, below=1pt, align=center]
    {$\mathcal{L}_{\mathrm{SFT}}$\\[1pt]all weights}
    (thetaSFT);
\draw[flow] (mid1 |- 0,1.95) -- (mid1);

\node[frozen, minimum width=1.6cm] (thetaD) at (4.95,2.6)
    {\frozenicon\ $\theta_D$\\[-1pt]{\fignotefont distilled}};
\node[plain, tonly, minimum width=1.4cm] (delta) at (4.95,0.75)
    {$\Delta\theta$\\[-1pt]{\fignotefont task vector}};
\node[draw=black!75, circle, line width=\lwstd, inner sep=0.5pt, fill=white,
      font=\normalsize] (plus) at (6.2,1.65) {$+$};
\draw[flow] (thetaSFT) -- (delta);
\draw[flow] (delta.east) -| node[lab, right, pos=0.75] {$\alpha$} (plus.south);
\draw[flow] (thetaD.east) -| (plus.north);

\draw[line width=\lwstd, black!75] (plus.east)
    -- node[lab, above, pos=0.3] {$\theta_0$} (7.15,1.65) coordinate (p0);
\fill[black!75] (p0) circle (1.4pt);

\node[plain, minimum width=2.0cm] (policy)
    at (8.4,3.0)
    {\frozenicon\ $\theta_0$ $+$ \trainicon\ $\psi$\\[-1pt]
     {\fignotefont policy $\pi_\theta$}};
\node[frozen, tonly, minimum width=1.3cm] (ref) at (8.4,0.6)
    {\frozenicon\ $\theta_0$\\[-1pt]{\fignotefont $\pi_{\mathrm{ref}}$}};
\draw[flow] (p0) |- (policy.west);
\draw[flow] (p0) |- (ref.west);

\foreach \n/\x in {r1/9.75} {
  \begin{scope}[on background layer]
    \foreach \o in {0.12,0.06}
      \draw[figphoto, fill=white] (\x+\o,2.62+\o) rectangle
          ++(\tw,\th);
  \end{scope}
  \node[thumb] (\n) at (\x,2.62)
      {\includegraphics[width=\tw cm]{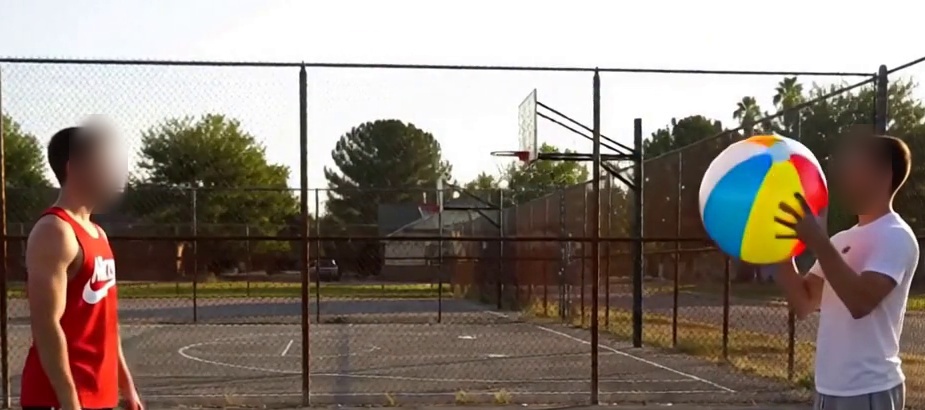}};
}
\node[lab, anchor=west] at ([xshift=0.68cm,yshift=-0.22cm]r1.south west)
    {Rollout $j$ of $G$};
\draw[flow] (policy) -- (r1);

\node[plain, tonly, minimum width=1.6cm] (rew) at (13.1,1.95)
    {$\phi_i$ vs.\ $s^\ast_i$\\[1pt]
     {\fignotefont rewards $r^{(k)}_{j,i}$}};
\node[credit, tonly, minimum width=1.5cm] (cred) at (13.1,0.6)
    {DAVPO\\[-1pt]{\fignotefont (Sec.~\ref{sec:two-level-credit})}};
\node[plain, minimum width=1.5cm] (loss) at (10.8,0.6)
    {Policy update\\[-1pt]
     {\fignotefont $\mathcal{L}$ (Eq.~\ref{eq:posttraining-loss})}};

\draw[flow] ([xshift=0.16cm]r1.east) -| (rew);
\draw[flow] (rew) -- (cred);
\draw[flow] (cred.west) -- node[lab, above] {$A_{j,i}$}
    (cred.west -| loss.east);
\draw[flow] ([xshift=0.55cm]r1.south west) -- node[lab, right, pos=0.6]
    {$x_{j,i}$} ([xshift=0.55cm]r1.south west |- loss.north);
\draw[flow] (ref) -- node[lab, above] {$\ell_{\mathrm{ref}}$} (loss);
\draw[grad] ([xshift=0.1cm]loss.north west) to[bend left=15]
    node[lab, pos=0.5, left=1pt, text=trainline] {$\nabla_\psi$}
    ([xshift=-0.3cm]policy.south east);

\node[thumb] (lin) at (14.92,3.0)
    {\includegraphics[width=\dw cm]{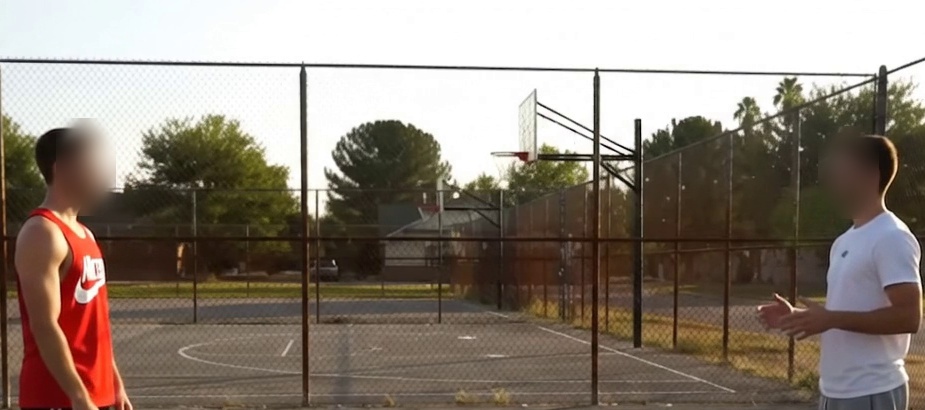}};
\node[lab, anchor=south] at (lin.north) {Live input chunk $c_i$};
\node[final, minimum width=2.0cm, minimum height=0.85cm] (gen)
    at (15.87,1.95)
    {$\theta_0\oplus\psi$\\[-1pt]{\fignotefont few-step generator}};
\fill[black!75] (14.125,1.95) circle (1.4pt);
\draw[flow] (14.125,1.95) -- node[lab, above, pos=0.4] {$\psi$}
    (gen.west);
\node[thumb] (lout) at (14.92,0.12)
    {\includegraphics[width=\dw cm]{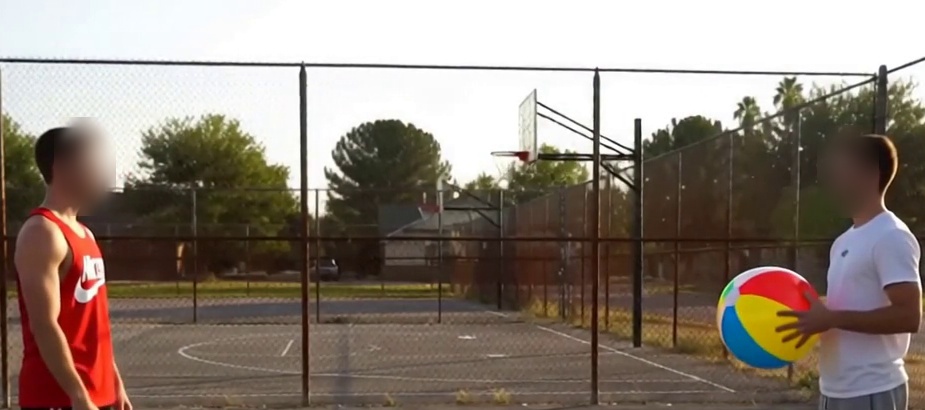}};
\node[lab, anchor=north] at (lout.south) {Generated chunk $x_i$};
\draw[flow] (lin.south -| gen) -- (gen);
\draw[flow] (gen) -- (lout.north -| gen);
\draw[flow] (lout.east) -- (lout.east -| 17.07,0) |- (gen.east);
\node[lab, rotate=90, anchor=north] at (17.07,1.25) {KV cache};
\end{tikzpicture}
\end{adjustbox}

\smallskip
{\fignotefont
\trainicon\ Trainable \quad \frozenicon\ Frozen \quad
\tikz[baseline=-0.6ex]\draw[black!60, line width=\lwstd,
    dash pattern=on 2.2pt off 1.4pt, rounded corners=1pt]
    (0,-0.12) rectangle (0.4,0.12);\ Training only
\quad
\tikz[baseline=-0.6ex]\draw[deployline, fill=deployfill, line width=\lwemph,
    rounded corners=1pt] (0,-0.12) rectangle (0.4,0.12);\ Deployed generator
\quad
\tikz[baseline=-0.6ex]\draw[figarrow, dashed, draw=trainline] (0,0) -- (0.6,0);\
Gradient update}
\caption{Overview of RTR. (a)~Recovery fine-tunes the
non-distilled teacher $\theta_T$ and transfers its task vector to the
distilled model $\theta_D$, producing the recovered initialization $\theta_0$
without redistillation. (b)~Reinforcement freezes $\theta_0$ and trains a LoRA adapter
$\psi$ on grouped on-policy rollouts using DAVPO. (c)~At deployment, $\psi$ is
merged into $\theta_0$, retaining few-step autoregressive generation.}
\label{fig:framework}
\end{figure*}

\section{Preliminaries}
\label{sec:prelim}

We distinguish two video-to-video generators with the same architecture: the non-distilled teacher $\theta_T$ is a causal flow model with many denoising steps, and the few-step generator $\theta_D$ is distilled from $\theta_T$. Only $\theta_D$ is deployed at inference time.

A V2V generator produces latent video chunks $x_{1:N}$ causally. Each chunk is
sampled from $\pi_\theta(x_i\mid c_i,x_{<i})$, where
$c_i=(c^{\mathrm{prompt}},c_i^{\mathrm{video}})$ contains the global prompt
and the current input-video chunk, and the generated history $x_{<i}$ is carried by a KV cache. A chunk is produced by a rectified-flow sampler
$x_i=S_\theta(\xi_i;c_i,x_{<i})$ that integrates the velocity field
$v_\theta$ from initial noise $\xi_i\sim\mathcal{N}(0,I)$~\citep{liu2023rectifiedflow}.

To train this causal flow model, a clean latent chunk $x_i$ is perturbed by
sampling a noise level
$\tau_i\in[0,1]$ and Gaussian noise $\epsilon_i\sim\mathcal{N}(0,I)$. This
defines the linear flow-matching path~\citep{lipman2023flowmatching,liu2023rectifiedflow}
\begin{equation}
    \tilde{x}_i(\tau_i)=(1-\tau_i)x_i+\tau_i\epsilon_i,
    \qquad v_i^{\ast}=\epsilon_i-x_i.
    \label{eq:interp}
\end{equation}
The velocity reconstruction error is
\begin{equation}
    \ell_\theta(x_i,\tau_i)
    =\tfrac{1}{d}\bigl\|v_\theta(\tilde{x}_i(\tau_i),\tau_i\mid c_i,
    \tilde{x}_{<i})-v_i^{\ast}\bigr\|_2^2,
    \label{eq:flowerr}
\end{equation}
where $d$ is the chunk dimension and $\tilde{x}_{<i}$ denotes the perturbed
preceding chunks under diffusion forcing~\citep{chen2024diffusionforcing}.

\section{Method}
\label{sec:method}

In this section, we present \emph{Recover, Then Reinforce} (RTR), a two-stage
framework for restoring and improving interactions in a distilled
autoregressive video model (Figure~\ref{fig:framework} and
Algorithm~\ref{alg:rtr}). The recovery stage fine-tunes the original
non-distilled model and transfers the resulting task vector to its distilled
counterpart, producing a recovered few-step initialization $\theta_0$
(Section~\ref{sec:task-vector}). Starting from $\theta_0$, the reinforcement stage
uses \emph{Dual-horizon Autoregressive Video Policy Optimization} (DAVPO) to
optimize the model on its own rollouts, assigning every trained chunk credit
for both its near-term consequences and the quality of the full continuation
(Section~\ref{sec:two-level-credit}).

\begin{algorithm}[t]
\caption{Recover, Then Reinforce (RTR)}
\label{alg:rtr}
\begin{algorithmic}[1]
\Require non-distilled model $\theta_T$; distilled model $\theta_D$ obtained
    from $\theta_T$; interaction data $\mathcal{D}$; scale $\alpha$;
    window length $W$
\Statex \textbf{Recovery} \Comment{Section~\ref{sec:task-vector}}
\State $\theta_{\mathrm{SFT}}\gets$ minimize
    Eq.~\eqref{eq:sft} over $\mathcal{D}$, initialized at $\theta_T$
\State $\Delta\theta\gets\theta_{\mathrm{SFT}}-\theta_T$
\State $\theta_0\gets\theta_D+\alpha\,\Delta\theta$
\Statex \textbf{Reinforcement} \Comment{Section~\ref{sec:two-level-credit}}
\State Attach a LoRA adapter $\psi$ to $\theta_0$; set
    $\pi_{\mathrm{ref}}\gets\theta_0$
\For{each training step}
    \State Sample $c\sim\mathcal{D}$
    \State Sample a window $\mathcal{W}=\{i_0,\ldots,i_0+W-1\}$
    \State $\{x_{j,i}\},\{A_{j,i}\}\gets$
        \Call{DAVPO}{$\pi_\theta,c,\mathcal{W}$}
    \State Update $\psi$ with $\nabla_\psi\mathcal{L}(\theta)$,
        Eq.~\eqref{eq:posttraining-loss}
\EndFor
\State \Return $\theta_0$ with $\psi$ merged
\end{algorithmic}
\end{algorithm}

\subsection{Task-Vector Transfer}
\label{sec:task-vector}

To recover interactions that are difficult to learn directly in the
few-step distilled model, we first fine-tune the non-distilled model
$\theta_T$ on the interaction data
$\mathcal{D}$, which pairs a conditioning sequence $c_{1:N}$ with a target
video $x_{1:N}$, as shown in the left half of Figure~\ref{fig:framework}a.
Following the training recipe of $\theta_T$, we use a flow-matching objective with an independent
$(\tau_i,\epsilon_i)$ pair per chunk:
\begin{equation}
    \mathcal{L}_{\mathrm{SFT}}(\theta)
    =\mathbb{E}_{(c,x)\sim\mathcal{D}}\,
    \mathbb{E}_{\tau_{1:N},\epsilon_{1:N}}
    \sum_{i=1}^{N}\ell_\theta(x_i,\tau_i),
    \label{eq:sft}
\end{equation}
where $\ell_\theta$ is defined in Eq.~\eqref{eq:flowerr}. All weights of
$\theta_T$ are updated, yielding $\theta_{\mathrm{SFT}}$.

The fine-tuning update defines a task vector~\citep{ilharco2023taskarithmetic}
\begin{equation}
    \Delta\theta=\theta_{\mathrm{SFT}}-\theta_T,
    \label{eq:task-vector}
\end{equation}
which we add to the distilled model:
\begin{equation}
    \theta_0=\theta_D+\alpha\,\Delta\theta,
    \label{eq:transfer}
\end{equation}
with transfer scale $\alpha>0$, as shown in the right half of Figure~\ref{fig:framework}a. The intuition is that $\theta_D$ and $\theta_{\mathrm{SFT}}$ share the same architecture, and both distillation and fine-tuning start from the same checkpoint $\theta_T$, allowing $\Delta\theta$ to be applied directly to $\theta_D$.

\subsection{Dual-Horizon Autoregressive Video Policy Optimization (DAVPO)}
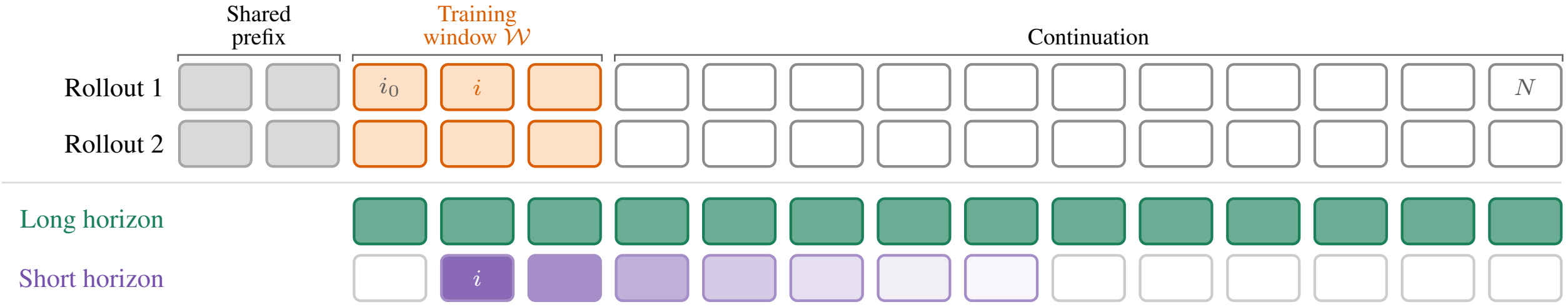
\begin{figure}[t]
\centering
\begin{tikzpicture}[
    font=\figlabelfont,
    cell/.style={minimum width=0.76cm, minimum height=0.48cm,
        inner sep=0pt, rounded corners=2pt, line width=\lwstd},
    prefixcell/.style={cell, draw=black!35, fill=black!15},
    window/.style={cell, draw=trainline, fill=trainfill},
    future/.style={cell, draw=black!45, fill=white},
    horizonempty/.style={cell, draw=black!20, fill=white},
    lab/.style={inner sep=1pt, align=center},
    celllab/.style={lab, font=\fignotefont, inner sep=0pt},
    note/.style={lab, font=\fignotefont, text height=1.5ex,
        text depth=0.4ex},
    rowlab/.style={lab, anchor=east},
    bracket/.style={line width=\lwhair, black!60},
]
\def\pitch{0.924}
\def\ya{1.28}\def\yb{0.68}
\def\yl{-0.14}\def\ys{-0.74}
\def\ybr{1.62}
\newcommand{\creditx}[1]{2.26+(#1-1)*\pitch}

\path[use as bounding box] (0,-1.06) rectangle (16.5,2.36);

\foreach \row/\yy in {a/\ya,b/\yb} {
    \foreach \c in {1,2}
        \node[prefixcell] (\row\c) at ({\creditx{\c}},\yy) {};
    \foreach \c in {3,4,5}
        \node[window] (\row\c) at ({\creditx{\c}},\yy) {};
    \foreach \c in {6,...,16}
        \node[future] (\row\c) at ({\creditx{\c}},\yy) {};
}
\node[rowlab] at (1.76,\ya) {Rollout 1};
\node[rowlab] at (1.76,\yb) {Rollout 2};
\foreach \l/\r in {1/2,3/5,6/16}
    \draw[bracket] (a\l.west |- 0,\ybr-0.07) -- (a\l.west |- 0,\ybr)
        -- (a\r.east |- 0,\ybr) -- (a\r.east |- 0,\ybr-0.07);
\node[note, anchor=south] at ($(a1.west |- 0,\ybr)!0.5!(a2.east |- 0,\ybr)$)
    {Shared\\[-1.5pt]prefix};
\node[note, anchor=south, text=trainline]
    at ($(a3.west |- 0,\ybr)!0.5!(a5.east |- 0,\ybr)$)
    {Training\\[-1.5pt]window $\mathcal{W}$};
\node[note, anchor=south] at ($(a6.west |- 0,\ybr)!0.5!(a16.east |- 0,\ybr)$)
    {Continuation};
\node[celllab, text=black!65] at (a3) {$i_0$};
\node[celllab, text=trainline] at (a4) {$i$};
\node[celllab, text=black!65] at (a16) {$N$};

\draw[black!15, line width=\lwhair] (0,0.27) -- (16.5,0.27);
\node[rowlab, text=creditline] at (1.76,\yl) {Long horizon};
\node[rowlab, text=chunkline] at (1.76,\ys) {Short horizon};

\foreach \c in {3,...,16}
    \node[cell, draw=creditline, fill=creditline!65]
        at ({\creditx{\c}},\yl) {};

\node[horizonempty] at ({\creditx{3}},\ys) {};
\foreach \c/\shade in {4/85,5/65,6/45,7/30,8/18,9/10,10/5}
    \node[cell, draw=chunkline!65, fill=chunkline!\shade]
        at ({\creditx{\c}},\ys) {};
\foreach \c in {11,...,16}
    \node[horizonempty] at ({\creditx{\c}},\ys) {};
\node[celllab, text=white] at ({\creditx{4}},\ys) {$i$};
\end{tikzpicture}
\caption{Training window and two credit horizons in DAVPO. Top: rollouts
share a prefix and use matched noise after the training window. Bottom: each window chunk receives a long-horizon signal for episode reward and a short-horizon signal that emphasizes its nearby consequences with a discount factor.}
\label{fig:credit}
\end{figure}

\label{sec:two-level-credit}

Starting from the recovered initialization $\theta_0$, we freeze its weights
and attach a trainable LoRA adapter $\psi$~\citep{hu2022lora}. The current
policy $\pi_\theta$ includes the adapter, whereas the fixed reference policy
$\pi_{\mathrm{ref}}$ disables it, as shown in Figure~\ref{fig:framework}b. DAVPO updates $\psi$ from groups of on-policy
continuations using the rollout, dual-horizon credit-assignment, and
flow-matching steps below (Figure~\ref{fig:credit} and
Algorithm~\ref{alg:credit}).

For a conditioning example $c$, we first sample a training window
$\mathcal{W}=\{i_0,\ldots,i_0+W-1\}$ and generate $G$ rollouts that share the
prefix $x_{<i_0}$, as illustrated by the top rows of Figure~\ref{fig:credit}.
Each rollout samples its own initial noise $\xi_{j,i}$
inside the window; afterward, all rollouts reuse the same noise $\xi_i$ at each
position through chunk $N$. This common-random-numbers
coupling~\citep{glasserman1992crn} reduces continuation noise when comparing
window samples, although their generated histories can still diverge. We
evaluate rewards through chunk $N$ but update only chunks in $\mathcal{W}$.

We score a rollout by reading task-relevant state from its decoded video. Let
$\phi_i(x_{1:i})$ denote the state at chunk $i$, and let $s_i^\ast(c)$ be the
corresponding target. A task defines $K$ reward components. For rollout $j$,
component $k$ assigns reward $r^{(k)}_{j,i}$ and a nonnegative weight
$w^{(k)}_i$ reflecting target reliability at chunk $i$. Larger rewards indicate
better alignment; evaluating them throughout the continuation captures the
interaction's timing and persistence.

Each reward component produces two complementary returns. The long-horizon
return of rollout $j$ is its weighted mean reward over the full continuation,
\begin{equation}
    R^{(k)}_j=
    \frac{\sum_{i'=i_0}^{N}w^{(k)}_{i'}\,r^{(k)}_{j,i'}}
         {\sum_{i'=i_0}^{N}w^{(k)}_{i'}},
    \label{eq:traj-return}
\end{equation}
whereas the short-horizon return assigned to chunk $i\in\mathcal{W}$ discounts
later rewards by $\gamma\in[0,1]$:
\begin{equation}
    U^{(k)}_{j,i}=
    \frac{\sum_{i'=i}^{N}\gamma^{\,i'-i}\,w^{(k)}_{i'}\,r^{(k)}_{j,i'}}
         {\sum_{i'=i}^{N}\gamma^{\,i'-i}\,w^{(k)}_{i'}}.
    \label{eq:chunk-return}
\end{equation}
Figure~\ref{fig:credit} illustrates the two horizons of a single chunk.

To compare returns within the rollout group while accounting for readout
noise, let $\mu(u)$ and $s(u)$ denote the mean and population standard deviation
of group values $u_{1:G}$, and define the gated z-score
\begin{equation}
    z^{(k)}_j(u)=
    \frac{s(u)}{s(u)+\delta_k}\cdot
    \frac{u_j-\mu(u)}{s(u)+\eta},
    \label{eq:gated-z}
\end{equation}
where $\delta_k\geq0$ sets a noise scale that suppresses advantages when
the group's reward differences are comparable to readout noise, and
$\eta$ is a small stabilizing constant. Motivated by GiGPO for LLM agent
training~\citep{feng2025gigpo}, we combine a group-normalized long-horizon
term with a group-normalized short-horizon term at each chunk:
\begin{equation}
    A^{(k)}_{j,i}=
    z^{(k)}_j\bigl(R^{(k)}_{1:G}\bigr)
    +\omega\,z^{(k)}_j\bigl(U^{(k)}_{1:G,i}\bigr),
    \label{eq:two-level}
\end{equation}
where $\omega\geq0$ controls the short-horizon contribution.
After that, we aggregate the separately normalized components and clip the
result:
\begin{equation}
    A_{j,i}=\operatorname{clip}\Bigl(
    \sum_{k=1}^{K}\lambda_k A^{(k)}_{j,i},
    \,-A_{\max},A_{\max}\Bigr),
    \label{eq:combined-advantage}
\end{equation}
with component weights $\lambda_k\geq0$, $\sum_k\lambda_k=1$.
Separate normalization prevents differences in component scale from dominating
the combined advantage~\citep{liu2026gdpo}.

\begin{algorithm}[t]
\caption{Dual-horizon credit in DAVPO}
\label{alg:credit}
\begin{algorithmic}[1]
\Function{DAVPO}{$\pi_\theta,c,\mathcal{W}$}
    \State $x_{j,<i_0}\gets x_{<i_0}$ for all $j$
        \Comment{shared prefix}
    \State Draw shared $\xi_i\sim\mathcal{N}(0,I)$ for $i>i_0+W-1$
    \For{$j=1,\ldots,G$}
        \For{$i=i_0,\ldots,N$}
            \State $\xi_{j,i}\gets$ fresh draw if $i\in\mathcal{W}$,
                else $\xi_i$
            \State $x_{j,i}\gets S_\theta(\xi_{j,i};c_i,x_{j,<i})$
        \EndFor
        \State Decode $x_{j,1:N}$; read out $r^{(k)}_{j,i}$ for all $k,i$
    \EndFor
    \For{$k=1,\ldots,K$}
        \State $R^{(k)}_j$ by Eq.~\eqref{eq:traj-return} for all $j$
        \For{$i\in\mathcal{W}$}
            \State $U^{(k)}_{j,i}$ by Eq.~\eqref{eq:chunk-return}
                for all $j$
            \State $A^{(k)}_{j,i}\gets z^{(k)}_j(R^{(k)}_{1:G})
                +\omega\,z^{(k)}_j(U^{(k)}_{1:G,i})$
        \EndFor
    \EndFor
    \State $A_{j,i}\gets\operatorname{clip}(\sum_k\lambda_k A^{(k)}_{j,i},
        -A_{\max},A_{\max})$
    \State \Return $\{x_{j,i}\}_{i\in\mathcal{W}},\{A_{j,i}\}_{i\in\mathcal{W}}$
\EndFunction
\end{algorithmic}
\end{algorithm}

Finally, the policy-update block in Figure~\ref{fig:framework}b combines the
sampled chunks, their fixed advantages, and the reference reconstruction
errors to update the adapter $\psi$.
We use the reconstruction error in Eq.~\eqref{eq:flowerr} as a compatibility
proxy for likelihoods~\citep{wallace2024diffusiondpo,luo2026dgpo}.
For every position $i\in\mathcal{W}$, we sample $(\tau_i,\epsilon_i)$ once and share the sampled pair across the rollout group at that position.
The motivation is to make it less sensitive to unrelated sampling variation.
We then evaluate $x_{j,i}$ under the trainable and reference policies using the same pair. The improvement over the reference is
\begin{equation}
    \Delta\ell_{j,i}(\theta,\tau_i)
    =\ell_{\mathrm{ref}}(x_{j,i},\tau_i)
    -\ell_\theta(x_{j,i},\tau_i),
    \label{eq:flow-improvement}
\end{equation}
which is positive when the trainable policy reconstructs the chunk better.
We aggregate the advantage-weighted improvements over the window and rollout group,
\begin{equation}
    m(\theta)=\frac{1}{W}
    \sum_{i\in\mathcal{W}}\sum_{j=1}^{G} A_{j,i}
    \,\Delta\ell_{j,i}(\theta,\tau_i),
    \label{eq:advantage-flow-score}
\end{equation}
and minimize the logistic loss
\begin{equation}
    \mathcal{L}(\theta)
    =\mathbb{E}_{\tau_{\mathcal{W}},\epsilon_{\mathcal{W}}}\bigl[
    -\log\sigma\bigl(\beta\,m(\theta)\bigr)\bigr],
    \label{eq:posttraining-loss}
\end{equation}
where $\sigma$ is the sigmoid and $\beta>0$ controls the preference scale. A
positive advantage encourages the policy to reduce its reconstruction error
relative to the reference, while a negative advantage reverses that
preference.

The trained adapter is merged into $\theta_0$ for few-step autoregressive deployment (Figure~\ref{fig:framework}c).

\section{Experiments}
\label{sec:experiments}

Our experiments address three questions:
\begin{enumerate}
    \item[\textbf{Q1.}] Does RTR outperform its individual stages and existing post-training methods for distilled autoregressive video models?
    \item[\textbf{Q2.}] Does dual-horizon credit assignment help?
    \item[\textbf{Q3.}] Does our method generalize across different scenarios of interactions and in real time?
\end{enumerate}

\begin{figure*}[t]
  \centering
  \livegrid{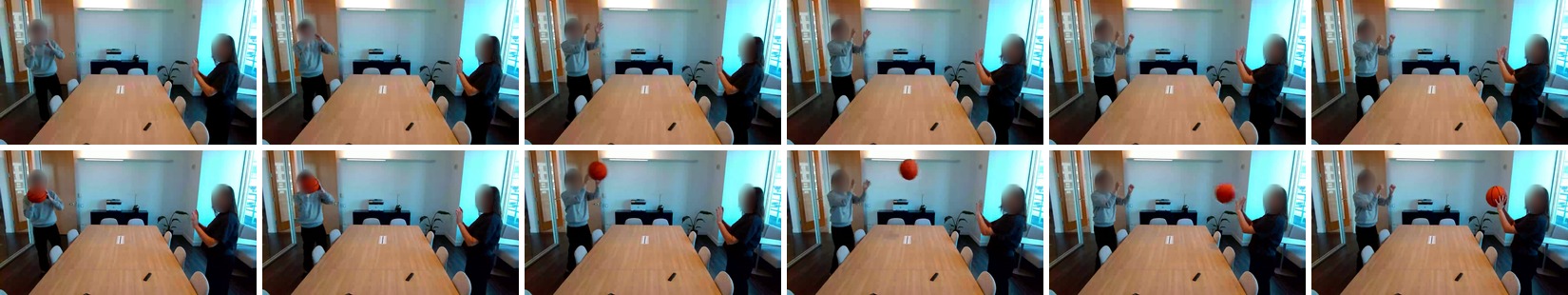}{0.0, 0.2, 0.5, 0.7, 1.0, 1.2}\par\vspace{4pt}
  \livegrid{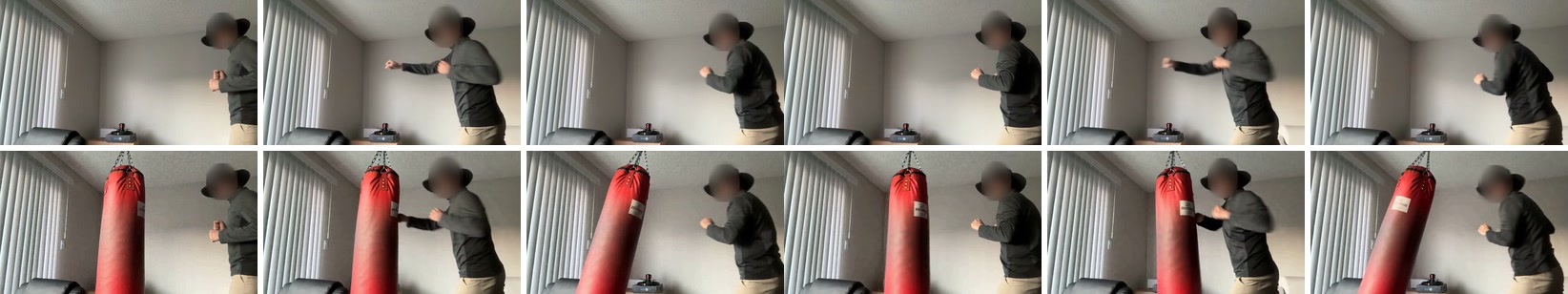}{0.0, 0.6, 1.3, 1.8, 2.4, 2.9}\par\vspace{4pt}
  \livegrid{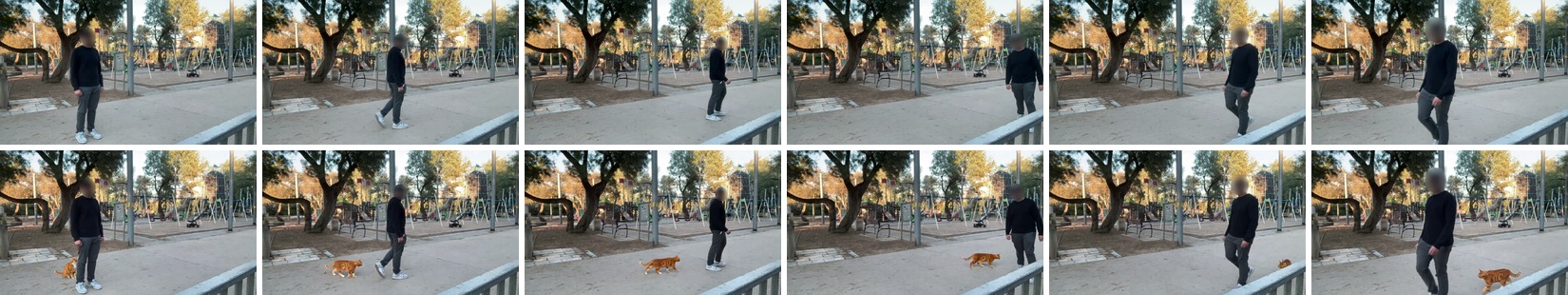}{0.0, 1.4, 2.8, 4.2, 5.6, 7.0}\par\vspace{4pt}
  \livegrid{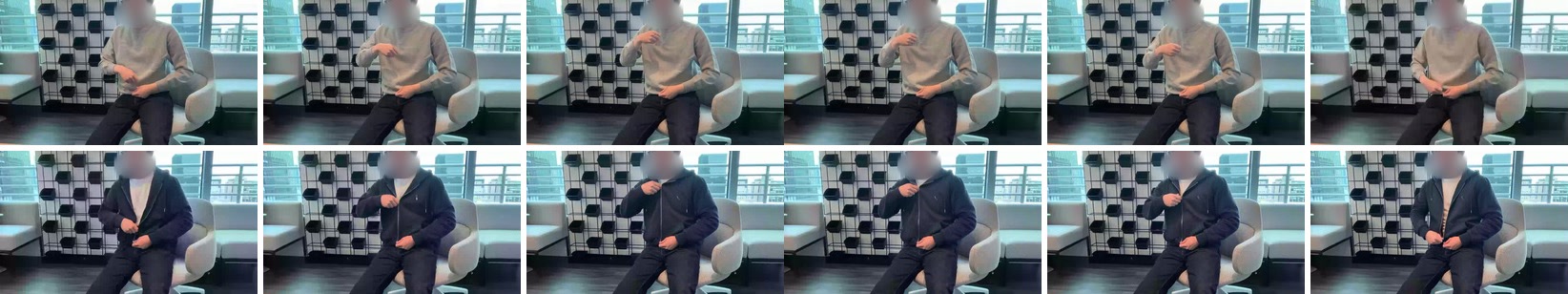}{0.0, 0.8, 1.6, 2.0, 2.8, 3.5}
  \caption{Live, open-ended interaction.
  Videos are recorded from live camera sessions using the deployed few-step generator trained with RTR. The input video is shown above the generated output.
  Top: Throwing an added basketball.
  Second: Punching an added punching bag.
  Third: Adding an orange cat that follows the user.
  Bottom: Replacing the clothing with a zip-up hoodie.
  In all cases, the user's motion in the live camera stream is the only control signal.}
  \label{fig:live-main}
\end{figure*}

\subsection{Experimental Setup}
\label{sec:exp-setup}

We evaluate RTR on Lucy 2.5~\citep{decart2026lucy}, using its few-step policy $\theta_D$ and many-step causal teacher $\theta_T$.

\paragraph{Task and data.}
We aim to enable a user experience in which a person can interact naturally with a virtual object, such as adding a ball to a scene and physically interacting with it by throwing or catching it.
To model this experience, we formulate a long-horizon interaction generation task using a causal video-to-video model. Conditioned on an evolving input video and its own generated history, the model must infer the person's actions from visual observations and generate coherent motion for the virtual object.

To instantiate this task, we construct video data tuples of ball interactions, and then remove the balls from these videos to create conditioning inputs, in which people appear to interact with a ``ghost ball.'' The prompt specifies only the ball to add, without the person's actions or the ball's motion. This setup closely mirrors the intended inference-time experience, requiring the model to infer the interaction dynamics from the input video rather than relying on predefined actions or trajectories.

The dataset contains 990 videos, with 940 for training and 50 for validation.
Each video has 160 frames at $1280\times720$ resolution.
The dataset includes ball interaction types such as two-person passing, wall rebounds, dribbling, upward tossing, directed throwing, kicking, and juggling.

\paragraph{Evaluation metrics.}
We measure whether the generated object follows the target motion and whether the rest of the scene is preserved.
SAM~3~\citep{carion2025sam3} tracks the inserted object in each frame; differences in presence, center, size, and velocity define a per-frame scalar error in $[0,1]$.
Trajectory error averages this error over frames, while background L1 measures the mean absolute pixel difference between the generated and input videos outside the object regions, in 8-bit pixel-intensity units from $0$ to $255$.
During evaluation, each model generates all output chunks from the input video and prompt, as in deployment.
We evaluate every validation clip with 10 random seeds.

\paragraph{Compared methods.}
We compare with the \emph{baseline} $\theta_D$, \emph{Recovery only} $\theta_0$, \emph{Reinforcement only} (DAVPO applied to $\theta_D$), direct SFT of $\theta_D$, and teacher SFT followed by redistillation.
We also implement AR-CoPO~\citep{he2026arcopo} with softmax temperature $\kappa=1$ or the median pairwise candidate distance. Both variants start from $\theta_0$ for a fair comparison of reinforcement methods.

\paragraph{Training details.}
Task prompts, reward definitions, and training settings are provided in Appendix~\ref{appendix:experimental-details}.

\subsection{Recovery and Reinforcement (Q1)}
\label{sec:exp-framework}

\begin{figure}[t]
  \centering
  \begin{minipage}[t]{0.485\linewidth}
    \centering
    \includegraphics[width=\linewidth]{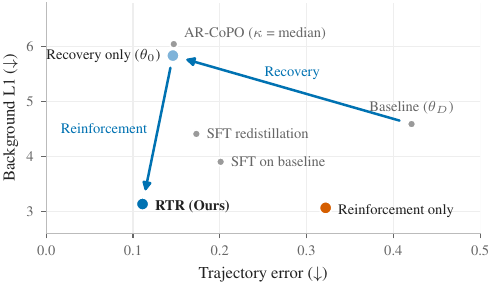}
    \caption{Trajectory error against background L1 for the models in Table~\ref{tab:framework}. Lower left is better.
    Arrows mark the recovery and reinforcement stages.}
    \label{fig:ball-tradeoff}
  \end{minipage}\hfill
  \begin{minipage}[t]{0.485\linewidth}
    \centering
    \includegraphics[width=\linewidth]{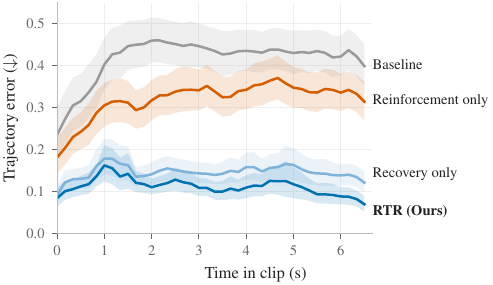}
    \caption{Trajectory error throughout 6.7\,s ball-interaction rollouts. Curves show average frame error on 50 evaluation clips with 10 seeds for the baseline, each RTR stage alone, and full RTR. Lower is better. Shaded regions show 95\% confidence intervals.}
    \label{fig:ball-time}
  \end{minipage}
\end{figure}

Table~\ref{tab:framework} and Figure~\ref{fig:ball-tradeoff} demonstrate the performance of RTR on ball interaction tasks.
RTR achieves significantly lower trajectory error compared to other methods, showing a reduction of 73.6\% compared to the baseline model.

The blue arrows in Figure~\ref{fig:ball-tradeoff} illustrate why both stages are necessary.
Recovery only learns the rough ball dynamics but damages the background through weight-space transfer, whereas Reinforcement only struggles to discover successful interactions from the collapsed distribution of the few-step model.
AR-CoPO's errors degrade further after 100 iterations. We report its result at step 100. More details are provided in Appendix~\ref{appendix:arcopo-steps}.

\begin{table}[t]
\centering
\caption{Performance on ball interaction tasks.
Each method generates complete videos for 50 held-out clips with 10 random seeds per clip. Trajectory error is in $[0,1]$ and background L1 in $[0,255]$. Lower is better. $\pm$ shows 95\% confidence intervals.}
\small
\setlength{\tabcolsep}{4pt}
\begin{tabular}{@{}lcc@{}}
\toprule
Method & Traj.\ err.\,$\downarrow$ & BG L1\,$\downarrow$ \\
\midrule
Baseline ($\theta_D$) & 0.421 {\scriptsize$\pm$0.047} & 4.59 {\scriptsize$\pm$0.26} \\
\midrule
SFT on baseline & 0.201 {\scriptsize$\pm$0.032} & 3.90 {\scriptsize$\pm$0.24} \\
SFT redistillation & 0.173 {\scriptsize$\pm$0.027} & 4.41 {\scriptsize$\pm$0.27} \\
\midrule
AR-CoPO~\citep{he2026arcopo} ($\kappa=1$) & 0.160 {\scriptsize$\pm$0.020} & 11.64 {\scriptsize$\pm$0.83} \\
AR-CoPO ($\kappa=$ median) & 0.147 {\scriptsize$\pm$0.019} & 6.05 {\scriptsize$\pm$0.32} \\
\midrule
Recovery only ($\theta_0$) & 0.146 {\scriptsize$\pm$0.020} & 5.84 {\scriptsize$\pm$0.29} \\
Reinforcement only & 0.322 {\scriptsize$\pm$0.039} & \textbf{3.06} {\scriptsize$\pm$0.15} \\
\midrule
\oursrow
\textbf{RTR (Ours)} & \textbf{0.111} {\scriptsize$\pm$0.017} & 3.13 {\scriptsize$\pm$0.16} \\
\bottomrule
\end{tabular}
\label{tab:framework}
\end{table}

Figure~\ref{fig:ball-time} shows that the gain persists over the long horizon.
The baseline and Reinforcement only start the interaction at a high error (around 0.4 and 0.35), while Recovery only and RTR stay below 0.18 for the rest of the clip.
Recovery is therefore what moves the model into the correct interaction regime, and reinforcement alone cannot reach it from the collapsed few-step distribution.
On the other hand, reinforcement adds most at the end of the clip: over the final 20 frames, RTR averages 0.08 versus 0.14 for Recovery only (a 43\% reduction), suggesting that the DAVPO stage improves interaction reliability over long horizons.

\subsection{DAVPO Ablation Study (Q2)}
\label{sec:exp-ablations}
\label{sec:exp-credit}
We first study which credit horizons are necessary in DAVPO, and then the effect of sharing post-window noise across the rollout group.
All variants in Table~\ref{tab:credit} start from Recovery only checkpoint $\theta_0$.

\begin{table}[t]
\centering
\caption{Credit-assignment and post-window noise ablations for reinforcement from the recovered checkpoint $\theta_0$ on ball interactions. $\Delta$ denotes the relative change from training-window-only credit. Lower is better.}
\small
\setlength{\tabcolsep}{3pt}
\begin{tabular}{@{}llcccc@{}}
\toprule
Credit assignment & Noise & Traj.\ err.\,$\downarrow$ & $\Delta\downarrow$ & BG L1\,$\downarrow$ & $\Delta\downarrow$ \\
\midrule
Training window only & Shared & 0.140 & -- & 3.97 & -- \\
AR-CoPO-style pivot & Shared & 0.135 & $-$3.6\% & 3.50 & $-$11.8\% \\
Short horizon only & Shared & 0.129 & $-$7.9\% & 3.34 & $-$15.9\% \\
Long horizon only & Shared & 0.129 & $-$7.9\% & 3.29 & $-$17.1\% \\
Long horizon only & Independent & 0.121 & $-$13.6\% & 3.28 & $-$17.4\% \\
Dual horizon (DAVPO) & Independent & 0.126 & $-$10.0\% & \textbf{3.12} & \textbf{$\bm{-}$21.4\%} \\
\midrule
\oursrow
\textbf{Dual horizon (DAVPO)} & Shared & \textbf{0.111} & \textbf{$\bm{-}$20.7\%} & 3.13 & $-$21.2\% \\
\bottomrule
\end{tabular}
\label{tab:credit}
\end{table}

First, we fix shared post-window noise.
Restricting the rewards to the training window gives the worst trajectory error and background L1, showing that rewards after the window carry useful information about the downstream consequences of window decisions.
Replacing it with AR-CoPO-style pivot credit reaches 0.135 trajectory error and 3.50 background L1.
Using either long-horizon or short-horizon credit in DAVPO alone further reduces trajectory error to 0.129.
Combining both horizons, DAVPO achieves 0.111 trajectory error, a 20.7\% reduction over the training-window baseline.
The dual-horizon advantage is significantly better than both single-horizon variants while matching their background fidelity, showing that both credit horizons are necessary.

We next analyze the effect of the group noise mechanism.
For DAVPO, sharing post-window noise reduces trajectory error from 0.126 to 0.111 while leaving background L1 essentially unchanged (3.12 \vs 3.13).
This suggests that controlling exogenous post-window randomness better isolates the effect of window decisions, creating cleaner advantage estimates within the group.

\subsection{Generalization and Live Deployment (Q3)}
\label{sec:exp-breadth}

To study the performance of RTR in more scenarios, we consider two completely different interaction tasks: cat following and punching bag interaction.
The cat-following dataset contains 498 videos of a cat following a person, walking or standing, split into 448 training clips and 50 validation clips.
We remove the cat from each input, and the model must restore it walking in alignment with the person's motion.
The punching-bag dataset contains 617 videos of a person striking a punching bag, split into 585 training clips and 32 validation clips.
We remove the bag from each input, and the model must restore a punching bag that moves in response to the person's punches.

\begin{table}[t]
\centering
\caption{RTR across three interaction tasks. Each task compares the distilled baseline with RTR trained on that task's data. Lower is better. Parentheses show relative reductions from the baseline.}
\small
\begin{tabular}{@{}lcc@{}}
\toprule
Interaction & Traj. err. Base $\rightarrow$ RTR & BG L1 Base $\rightarrow$ RTR \\
\midrule
Ball & $0.421 \rightarrow \mathbf{0.111}$ \;($-$73.6\%) & $4.59 \rightarrow \mathbf{3.13}$ \;($-$31.8\%) \\
Cat following & $0.709 \rightarrow \mathbf{0.228}$ \;($-$67.8\%) & $7.83 \rightarrow \mathbf{3.57}$ \;($-$54.4\%) \\
Punching bag & $0.784 \rightarrow \mathbf{0.617}$ \;($-$21.3\%) & $5.03 \rightarrow \mathbf{4.21}$ \;($-$16.3\%) \\
\bottomrule
\end{tabular}
\label{tab:generalization}
\end{table}

Table~\ref{tab:generalization} shows that RTR improves both interaction accuracy and background fidelity across all three quantitative tasks. Additionally, we study garment zipping, a task in which a virtual garment's zipper must move with the person's hand, opening or closing the garment accordingly.

Figure~\ref{fig:live-main} presents recordings from the real-time deployment, showing that the learned interactions remain successful in real-world settings.
Appendices~\ref{appendix:qualitative} and \ref{appendix:live} provide further qualitative comparisons on all tasks and more results.

\FloatBarrier

\section{Discussion}

We proposed Recover, Then Reinforce (RTR) for enhancing long-horizon interactions in real-time video world models controlled by user motion. Task-vector transfer from the non-distilled teacher recovers interaction behaviors without redistillation, while DAVPO uses dual-horizon credit to improve interaction reliability and scene preservation on the generator's own rollouts. Relative to the base Lucy model, RTR reduces trajectory error by 73.6\%, 67.8\%, and 21.3\% on ball interaction, cat following, and punching-bag interaction, respectively. Live demonstrations, including garment zipping, further illustrate these capabilities during real-time interaction. These results support RTR as a practical approach to post-training distilled video world models for long-horizon interactions.

\paragraph{Limitations.}
Our experiments focus on physical interactions whose progress can be tracked through continuous states, such as a ball's trajectory, a cat's path, a punching bag's location, or a zipper's position. These measurements provide dense reward signals for DAVPO throughout the interaction. In contrast, physical events such as glass breaking involve structural changes that are more difficult to track and quantify over time. Extending RTR to such events with suitable reward signals remains future work.

{
    \small
    \bibliographystyle{natfull}
    \bibliography{references}

@article{yin2024dmd2,
  title={Improved distribution matching distillation for fast image synthesis},
  author={Yin, Tianwei and Gharbi, Micha{\"e}l and Park, Taesung and Zhang, Richard and Shechtman, Eli and Durand, Fr{\'e}do and Freeman, William T},
  journal={Advances in Neural Information Processing Systems},
  volume={37},
  pages={47455--47487},
  year={2024}
}

@inproceedings{he2026neighborgrpo,
  title={{Neighbor GRPO}: Contrastive {ODE} policy optimization aligns flow models},
  author={He, Dailan and Feng, Guanlin and Ge, Xingtong and Niu, Yazhe and Zhang, Yi and Ma, Bingqi and Song, Guanglu and Liu, Yu and Li, Hongsheng},
  booktitle={Proceedings of the IEEE/CVF conference on computer vision and pattern recognition},
  pages={6033--6042},
  year={2026}
}

@inproceedings{lipman2023flowmatching,
title={Flow Matching for Generative Modeling},
author={Yaron Lipman and Ricky T. Q. Chen and Heli Ben-Hamu and Maximilian Nickel and Matthew Le},
booktitle={The Eleventh International Conference on Learning Representations},
year={2023},
url={https://openreview.net/forum?id=PqvMRDCJT9t}
}

@inproceedings{liu2023rectifiedflow,
title={Flow Straight and Fast: Learning to Generate and Transfer Data with Rectified Flow},
author={Xingchao Liu and Chengyue Gong and Qiang Liu},
booktitle={The Eleventh International Conference on Learning Representations},
year={2023},
url={https://openreview.net/forum?id=XVjTT1nw5z}
}

@article{glasserman1992crn,
  title={Some guidelines and guarantees for common random numbers},
  author={Glasserman, Paul and Yao, David D},
  journal={Management Science},
  volume={38},
  number={6},
  pages={884--908},
  year={1992},
  publisher={INFORMS}
}

@misc{decart2026lucy,
  title         = {Lucy 2.5: Raising the Bar for Live {AI}},
  author        = {{Decart}},
  year          = {2026},
  month         = jul,
  url           = {https://decart.ai/publications/lucy-2-5-raising-the-bar-for-live-ai}
}

@article{ha2018worldmodels,
  title={Recurrent world models facilitate policy evolution},
  author={Ha, David and Schmidhuber, J{\"u}rgen},
  journal={Advances in Neural Information Processing Systems},
  volume={31},
  year={2018}
}

@inproceedings{yang2023unisim,
  author = {Yang, Sherry and Du, Yilun and Ghasemipour, Seyed and Tompson, Jonathan and Kaelbling, Leslie and Schuurmans, Dale and Abbeel, Pieter},
  booktitle = {International Conference on Learning Representations},
  editor = {B. Kim and Y. Yue and S. Chaudhuri and K. Fragkiadaki and M. Khan and Y. Sun},
  pages = {45210--45234},
  title = {Learning Interactive Real-World Simulators},
  url = {https://proceedings.iclr.cc/paper_files/paper/2024/file/c4d66eae503694424123b93ac0fbaf17-Paper-Conference.pdf},
  volume = {2024},
  year = {2024}
}

@article{hu2023gaia1,
  title={{GAIA-1}: A generative world model for autonomous driving},
  author={Hu, Anthony and Russell, Lloyd and Yeo, Hudson and Murez, Zak and Fedoseev, George and Kendall, Alex and Shotton, Jamie and Corrado, Gianluca},
  journal={arXiv preprint arXiv:2309.17080},
  year={2023}
}

@misc{decart2026oasis3,
  title         = {Oasis 3: The Interactive World Model for Physical {AI}},
  author        = {{Decart}},
  year          = {2026},
  month         = jun,
  url           = {https://decart.ai/oasis}
}

@inproceedings{bruce2024genie,
  title={Genie: Generative interactive environments},
  author={Bruce, Jake and Dennis, Michael D and Edwards, Ashley and Parker-Holder, Jack and Shi, Yuge and Hughes, Edward and Lai, Matthew and Mavalankar, Aditi and Steigerwald, Richie and Apps, Chris and others},
  booktitle={Forty-first international conference on machine learning},
  year={2024}
}

@article{alonso2024diamond,
  title={Diffusion for world modeling: Visual details matter in {Atari}},
  author={Alonso, Eloi and Jelley, Adam and Micheli, Vincent and Kanervisto, Anssi and Storkey, Amos and Pearce, Tim and Fleuret, Fran{\c{c}}ois},
  journal={Advances in Neural Information Processing Systems},
  volume={37},
  pages={58757--58791},
  year={2024}
}

@inproceedings{valevski2024gamengen,
  title={Diffusion models are real-time game engines},
  author={Valevski, Dani and Leviathan, Yaniv and Arar, Moab and Fruchter, Shlomi},
  booktitle={International Conference on Learning Representations},
  volume={2025},
  pages={73754--73776},
  year={2025}
}

@misc{decart2024oasis,
  author    = {Decart and Julian Quevedo and Quinn McIntyre and Spruce Campbell and Xinlei Chen and Robert Wachen},
  title     = {Oasis: A Universe in a Transformer},
  year      = {2024},
  url       = {https://oasis-model.github.io/}
}

@misc{microsoft2025whamm,
  title         = {{WHAMM}! Real-time world modelling of interactive environments},
  author        = {{Microsoft Research}},
  year          = {2025},
  month         = apr,
  url           = {https://www.microsoft.com/en-us/research/articles/whamm-real-time-world-modelling-of-interactive-environments/}
}

@article{gao2026lingbotworld,
  title={Advancing open-source world models},
  author={Team, Robbyant and Gao, Zelin and Wang, Qiuyu and Zeng, Yanhong and Zhu, Jiapeng and Cheng, Ka Leong and Li, Yixuan and Wang, Hanlin and Xu, Yinghao and Ma, Shuailei and others},
  journal={arXiv preprint arXiv:2601.20540},
  year={2026}
}

@article{agarwal2025cosmos,
  title={Cosmos world foundation model platform for physical {AI}},
  author={Agarwal, Niket and Ali, Arslan and Bala, Maciej and Balaji, Yogesh and Barker, Erik and Cai, Tiffany and Chattopadhyay, Prithvijit and Chen, Yongxin and Cui, Yin and Ding, Yifan and others},
  journal={arXiv preprint arXiv:2501.03575},
  year={2025}
}

@inproceedings{xie2026generatedreality,
  title={Generated Reality: Human-Centric World Simulation Using Interactive Video Generation with Hand and Camera Control},
  author={Linxi Xie and Lisong C. Sun and Ashley Neall and Tong Wu and Shengqu Cai and Gordon Wetzstein},
  booktitle={Proceedings of the IEEE/CVF Conference on Computer Vision and Pattern Recognition (CVPR) Findings},
  pages={3998--4008},
  year={2026}
}

@inproceedings{yin2024dmd,
  title         = {One-Step Diffusion with Distribution Matching Distillation},
  author={Yin, Tianwei and Gharbi, Micha{\"e}l and Zhang, Richard and Shechtman, Eli and Durand, Fr{\'e}do and Freeman, William T and Park, Taesung},
  booktitle={2024 IEEE/CVF Conference on Computer Vision and Pattern Recognition ({CVPR})},
  pages={6613--6623},
  year={2024},
  organization={IEEE}
}

@inproceedings{yin2025causvid,
  title={From slow bidirectional to fast autoregressive video diffusion models},
  author={Yin, Tianwei and Zhang, Qiang and Zhang, Richard and Freeman, William T and Durand, Fr{\'e}do and Shechtman, Eli and Huang, Xun},
  booktitle={2025 IEEE/CVF Conference on Computer Vision and Pattern Recognition (CVPR)},
  pages={22963--22974},
  year={2025},
  organization={IEEE}
}

@article{huang2025selfforcing,
  title={Self forcing: Bridging the train-test gap in autoregressive video diffusion},
  author={Huang, Xun and Li, Zhengqi and He, Guande and Zhou, Mingyuan and Shechtman, Eli},
  journal={Advances in Neural Information Processing Systems},
  volume={38},
  pages={167283--167308},
  year={2026}
}

@article{li2026forgewm,
  title={{ForgeWM}: Progressive Causal Training for Few-Step Action-Conditioned Video World Models},
  author={Li, Xinye and Lin, Lingshuai and Wang, Lei and Zhang, Liuzhou and Cui, Jialin and Li, Qingshan and Wang, Guanchu and Liu, Qingbin and Chen, Xi and Bian, Jiang and others},
  journal={arXiv preprint arXiv:2608.14022},
  year={2026}
}

@article{zhang2026astrolabe,
  title={Astrolabe: Steering Forward-Process Reinforcement Learning for Distilled Autoregressive Video Models},
  author={Zhang, Songchun and Xue, Zeyue and Fu, Siming and Huang, Jie and Kong, Xianghao and Ma, Yue and Huang, Haoyang and Duan, Nan and Rao, Anyi},
  journal={arXiv preprint arXiv:2603.17051},
  year={2026}
}

@article{zhang2026kvpo,
  title={{KVPO}: {ODE}-native {GRPO} for autoregressive video alignment via {KV} semantic exploration},
  author={Zhang, Ruicheng and Cong, Kaixi and Zhou, Jun and Zhong, Zhizhou and Xu, Zunnan and Mao, Shuiyang and Liu, Wei and Li, Xiu},
  journal={arXiv preprint arXiv:2605.14278},
  year={2026}
}

@inproceedings{lu2025dmdx,
  title={Adversarial distribution matching for diffusion distillation towards efficient image and video synthesis},
  author={Lu, Yanzuo and Ren, Yuxi and Xia, Xin and Lin, Shanchuan and Wang, Xing and Xiao, Xuefeng and Ma, Andy J and Xie, Xiaohua and Lai, Jian-Huang},
  booktitle={2025 IEEE/CVF International Conference on Computer Vision (ICCV)},
  pages={16818--16829},
  year={2025},
  organization={IEEE}
}

@inproceedings{wu2026dpdmd,
  title={Diversity-preserved distribution matching distillation for fast visual synthesis},
  author={Wu, Tianhe and Li, Ruibin and Zhang, Lei and Ma, Kede},
  booktitle={Proceedings of the 43rd International Conference on Machine Learning},
  series={Proceedings of Machine Learning Research},
  volume={306},
  pages={136351--136369},
  year={2026},
  publisher={PMLR},
  url={https://proceedings.mlr.press/v306/wu26ag.html}
}

@article{chen2026dataforcing,
  title={Data-Forcing Distillation: Restoring Diversity and Fidelity in Few-Step Video Generation},
  author={Chen, Siyi and Liu, Shaowei and Jia, Yixuan and Wang, Zian and Ling, Huan and Qu, Qing and Gao, Jun},
  journal={arXiv preprint arXiv:2606.18478},
  year={2026}
}

@inproceedings{black2024ddpo,
  title={Training diffusion models with reinforcement learning},
  author={Black, Kevin and Janner, Michael and Du, Yilun and Kostrikov, Ilya and Levine, Sergey},
  booktitle={International Conference on Learning Representations},
  volume={2024},
  pages={4965--4987},
  year={2024}
}

@inproceedings{wallace2024diffusiondpo,
  title={Diffusion model alignment using direct preference optimization},
  author={Wallace, Bram and Dang, Meihua and Rafailov, Rafael and Zhou, Linqi and Lou, Aaron and Purushwalkam, Senthil and Ermon, Stefano and Xiong, Caiming and Joty, Shafiq and Naik, Nikhil},
  booktitle={2024 IEEE/CVF Conference on Computer Vision and Pattern Recognition (CVPR)},
  pages={8228--8238},
  year={2024},
  organization={IEEE}
}

@inproceedings{liu2025flowgrpo,
  title={Flow-{GRPO}: Training flow matching models via online {RL}},
  author={Liu, Jie and Liu, Gongye and Liang, Jiajun and Li, Yangguang and Liu, Jiaheng and Wang, Xintao and Wan, Pengfei and Zhang, Di and Ouyang, Wanli},
  booktitle={Advances in Neural Information Processing Systems},
  volume={38},
  pages={40783--40818},
  year={2026}
}

@misc{prabhudesai2024vader,
      title={Video Diffusion Alignment via Reward Gradients},
      author={Mihir Prabhudesai and Russell Mendonca and Zheyang Qin and Katerina Fragkiadaki and Deepak Pathak},
      year={2024},
      eprint={2407.08737},
      archivePrefix={arXiv},
      primaryClass={cs.CV},
      url={https://arxiv.org/abs/2407.08737},
}

@inproceedings{wang2026worldcompass,
  title = 	 {{W}orld{C}ompass: Reinforcement Learning for Long-Horizon World Models},
  author =       {Wang, Zehan and Wang, Tengfei and Zhang, Haiyu and Zuo, Xuhui and Wu, Junta and Wang, Haoyuan and Sun, Wenqiang and Wang, Zhenwei and Cao, Chenjie and Zhao, Hengshuang and Guo, Chunchao and Zhao, Zhou},
  booktitle = 	 {Proceedings of the 43rd International Conference on Machine Learning},
  pages = 	 {131140--131155},
  year = 	 {2026},
  editor = 	 {Zhang, Tong and Dudik, Miroslav and Jaggi, Martin and Agarwal, Alekh and Li, Sharon and Schuurmans, Dale and Zhu, Jerry and Berkenkamp, Felix and Dong, Hanze and Bietti, Alberto},
  volume = 	 {306},
  series = 	 {Proceedings of Machine Learning Research},
  month = 	 {06--11 Jul},
  publisher =    {PMLR},
  url = 	 {https://proceedings.mlr.press/v306/wang26iu.html}
}

@article{gu2026worldcycle,
  title={{WorldCycle}: Self-Verifiable Reinforcement Learning for Long-Horizon Video World Models},
  author={Gu, Bohai and Yuan, Yueyang and Wu, Taiyi and Du, Dazhao and Liu, Jian and Pang, Xiaoyi and Zhang, Jie and Lu, Xiaocheng and Zhong, Haobin and Zhao, Xiaotong and others},
  journal={arXiv preprint arXiv:2608.04964},
  year={2026}
}

@inproceedings{wang2026casa,
  title = 	 {Exploring Data-Free {L}o{RA} Transferability for Video Diffusion Models},
  author =       {Wang, Yuchen and Zhong, Wenliang and Bai, Lichen and Zhou, Zikai and Shao, Shitong and Cheng, Bojun and Chen, Shuo and Yang, Shuo and Xie, Zeke},
  booktitle = 	 {Proceedings of the 43rd International Conference on Machine Learning},
  pages = 	 {132866--132887},
  year = 	 {2026},
  editor = 	 {Zhang, Tong and Dudik, Miroslav and Jaggi, Martin and Agarwal, Alekh and Li, Sharon and Schuurmans, Dale and Zhu, Jerry and Berkenkamp, Felix and Dong, Hanze and Bietti, Alberto},
  volume = 	 {306},
  series = 	 {Proceedings of Machine Learning Research},
  month = 	 {06--11 Jul},
  publisher =    {PMLR},
  url = 	 {https://proceedings.mlr.press/v306/wang26ll.html}
}

@article{li2026dart,
  title={{DART}: Distillation-Aware Reparameterization for Training-Free {LoRA} Reuse in Few-Step Video Diffusion Models},
  author={Li, Shihong and Xu, Juntao and Cao, Jin and Tang, Maowen and Huang, Jun and Li, Jintao},
  journal={arXiv preprint arXiv:2609.20051},
  year={2026}
}

@inproceedings{he2026arcopo,
  title={{AR-CoPO}: Align Autoregressive Video Generation with Contrastive Policy Optimization},
  author={He, Dailan and Feng, Guanlin and Ge, Xingtong and Zhang, Yi and Ma, Bingqi and Song, Guanglu and Liu, Yu and Li, Hongsheng},
  booktitle={European Conference on Computer Vision},
  pages={57--73},
  year={2026},
  organization={Springer}
}

@article{wang2026tempact,
  title={{TempAct}: Advancing temporal plausibility in autoregressive video generation via planner-executor {RL}},
  author={Wang, Jing and Zhou, Xiangxin and Liang, Jiajun and Liu, Kaiqi and Pang, Wanyuan and Xie, Zhenyu and Pang, Tianyu and Liang, Xiaodan},
  journal={arXiv preprint arXiv:2606.28016},
  year={2026}
}

@inproceedings{liu2026gdpo,
  title={{GDPO}: Group reward-decoupled normalization policy optimization for multi-reward {RL} optimization},
  author={Liu, Shih-Yang and Dong, Xin and Lu, Ximing and Diao, Shizhe and Belcak, Peter and Liu, Mingjie and Chen, Min-Hung and Yin, Hongxu and Wang, Yu-Chiang Frank and Cheng, Kwang-Ting and others},
  booktitle={Proceedings of the 43rd International Conference on Machine Learning},
  series={Proceedings of Machine Learning Research},
  volume={306},
  pages={75978--76000},
  year={2026},
  publisher={PMLR},
  url={https://proceedings.mlr.press/v306/liu26aa.html}
}

@inproceedings{yue2025rlbeyond,
  title={Does reinforcement learning really incentivize reasoning capacity in {LLMs} beyond the base model?},
  author={Yue, Yang and Chen, Zhiqi and Lu, Rui and Zhao, Andrew and Wang, Zhaokai and Yue, Yang and Song, Shiji and Huang, Gao},
  booktitle={Advances in Neural Information Processing Systems},
  volume={38},
  pages={57654--57689},
  year={2026}
}

@inproceedings{
  kazemnejad2025vineppo,
  title={Vine{PPO}: Refining Credit Assignment in {RL} Training of {LLM}s},
  author={Amirhossein Kazemnejad and Milad Aghajohari and Eva Portelance and Alessandro Sordoni and Siva Reddy and Aaron Courville and Nicolas Le Roux},
  booktitle={Forty-second International Conference on Machine Learning},
  year={2025},
  url={https://openreview.net/forum?id=Myx2kJFzAn}
}

@inproceedings{ji2026treegrpo,
  title={Tree search for {LLM} agent reinforcement learning},
  author={Ji, Yuxiang and Ma, Ziyu and Wang, Yong and Chen, Guanhua and Chu, Xiangxiang and Wu, Liaoni},
  booktitle={International Conference on Learning Representations},
  volume={2026},
  pages={87362--87388},
  year={2026}
}

@inproceedings{ilharco2023taskarithmetic,
  title={Editing models with task arithmetic},
  author={Gabriel Ilharco and Marco Tulio Ribeiro and Mitchell Wortsman and Ludwig Schmidt and Hannaneh Hajishirzi and Ali Farhadi},
  booktitle={The Eleventh International Conference on Learning Representations},
  year={2023},
  url={https://openreview.net/forum?id=6t0Kwf8-jrj}
}

@inproceedings{feng2025gigpo,
  title={Group-in-group policy optimization for {LLM} agent training},
  author={Feng, Lang and Xue, Zhenghai and Liu, Tingcong and An, Bo},
  booktitle={Advances in Neural Information Processing Systems},
  volume={38},
  pages={46375--46408},
  year={2026}
}

@inproceedings{yang2026duca,
  title={Harmonizing Dense and Sparse Signals in Multi-turn {RL}: Dual-Horizon Credit Assignment for Industrial Sales Agents},
  author={Yang, Haojin and Jian, Ai and Wang, Yiwei and Huang, Xinyue and Zhang, Weipeng and Zeng, Ke and Cai, Xunliang and Ruan, Jingqing},
  booktitle={Proceedings of the 64th Annual Meeting of the Association for Computational Linguistics (Volume 6: Industry Track)},
  pages={1067--1076},
  year={2026}
}

@article{chen2024diffusionforcing,
  title={Diffusion forcing: Next-token prediction meets full-sequence diffusion},
  author={Chen, Boyuan and Mart{\'\i} Mons{\'o}, Diego and Du, Yilun and Simchowitz, Max and Tedrake, Russ and Sitzmann, Vincent},
  journal={Advances in Neural Information Processing Systems},
  volume={37},
  pages={24081--24125},
  year={2024}
}

@inproceedings{hu2022lora,
  title         = {{LoRA}: Low-Rank Adaptation of Large Language Models},
  author={Edward J Hu and Yelong Shen and Phillip Wallis and Zeyuan Allen-Zhu and Yuanzhi Li and Shean Wang and Lu Wang and Weizhu Chen},
  booktitle={International Conference on Learning Representations},
  year={2022},
  url={https://openreview.net/forum?id=nZeVKeeFYf9}
}

@inproceedings{carion2025sam3,
  title={{SAM} 3: Segment anything with concepts},
  author={Carion, Nicolas and Gustafson, Laura and Hu, Yuan-Ting and Debnath, Shoubhik and Hu, Ronghang and Suris Coll-Vinent, Didac and Ryali, Chaitanya and Alwala, Kalyan Vasudev and Khedr, Haitham and Huang, Andrew and others},
  booktitle={International Conference on Learning Representations},
  pages={138846--138923},
  year={2026}
}

@article{shao2024deepseekmath,
  title={{DeepSeekMath}: Pushing the limits of mathematical reasoning in open language models},
  author={Shao, Zhihong and Wang, Peiyi and Zhu, Qihao and Xu, Runxin and Song, Junxiao and Bi, Xiao and Zhang, Haowei and Zhang, Mingchuan and Li, YK and Wu, Yang and others},
  journal={arXiv preprint arXiv:2402.03300},
  year={2024}
}

@inproceedings{ge2026salt,
  title={{Salt}: Self-consistent distribution matching with cache-aware training for fast video generation},
  author={Ge, Xingtong and Zhang, Yi and Huang, Yushi and He, Dailan and Wang, Xiahong and Ma, Bingqi and Song, Guanglu and Liu, Yu and Zhang, Jun},
  booktitle={European Conference on Computer Vision},
  pages={367--385},
  year={2026},
  organization={Springer}
}

@inproceedings{pernot2026drowning,
  title={Drowning in Routine: Signal Dilution in Multi-Turn Agent Training},
  author={Yann Pernot and Vi Retault},
  booktitle={Workshop on Failure Modes of Agentic AI at ICML 2026},
  year={2026},
  url={https://openreview.net/forum?id=Gq9ejAhVzs}
}

@inproceedings{wei2025mtgrpo,
  title={Reinforcing Multi-Turn Reasoning in {LLM} Agents via Turn-Level Credit Assignment},
  author={Siliang Zeng and Quan Wei and William Brown and Oana Frunza and Yuriy Nevmyvaka and Yang Katie Zhao and Mingyi Hong},
  booktitle={ICML 2025 Workshop on Computer Use Agents},
  year={2025},
  url={https://openreview.net/forum?id=h83vIG5Hre}
}

@inproceedings{luo2026dgpo,
  title={Reinforcing diffusion models by direct group preference optimization},
  author={Luo, Yihong and Hu, Tianyang and Tang, Jing},
  booktitle={International Conference on Learning Representations},
  volume={2026},
  pages={21438--21454},
  year={2026}
}

@inproceedings{cai2026phygdpo,
  title={{PhyGDPO}: Physics-aware groupwise direct preference optimization for physically consistent text-to-video generation},
  author={Cai, Yuanhao and Li, Kunpeng and Jia, Menglin and Wang, Jialiang and Sun, Junzhe and Liang, Feng and Chen, Weifeng and Juefei-Xu, Felix and Wang, Chu and Thabet, Ali and others},
  booktitle={European Conference on Computer Vision},
  pages={91--109},
  year={2026},
  organization={Springer}
}

@inproceedings{jiang2026d,
  title={{D-OPSD}: On-Policy Self-Distillation for Continuously Tuning Step-Distilled Diffusion Models},
  author={Jiang, Dengyang and Jin, Xin and Liu, Dongyang and Wang, Zanyi and Zheng, Mingzhe and Du, Ruoyi and Yang, Xiangpeng and Wu, Qilong and Li, Zhen and Gao, Peng and Yang, Harry and Hoi, Steven},
  booktitle={Advances in Neural Information Processing Systems},
  volume={39},
  year={2026}
}

@inproceedings{miao2025tuning,
  title={Tuning timestep-distilled diffusion model using pairwise sample optimization},
  author={Miao, Zichen and Yang, Zhengyuan and Lin, Kevin and Wang, Ze and Liu, Zicheng and Wang, Lijuan and Qiu, Qiang},
  booktitle={International Conference on Learning Representations},
  volume={2025},
  pages={13809--13830},
  year={2025}
}

@inproceedings{lu2026raven,
  title={{RAVEN}: Real-time Autoregressive Video Extrapolation with Consistency-model {GRPO}},
  author={Lu, Yanzuo and Zuo, Ronglai and Deng, Jiankang},
  booktitle={Advances in Neural Information Processing Systems},
  volume={39},
  year={2026},
  url={https://openreview.net/forum?id=2TF93oa5z0}
}

@article{zhang2026rewardforcing,
  title={Reward-forcing: Autoregressive video generation with reward feedback},
  author={Zhang, Jingran and Li, Ning and Ban, Yuanhao and Bai, Andrew and Cui, Justin},
  journal={arXiv preprint arXiv:2601.16933},
  year={2026}
}

@article{xue2025dancegrpo,
  title={{DanceGRPO}: Unleashing {GRPO} on visual generation},
  author={Xue, Zeyue and Wu, Jie and Gao, Yu and Kong, Fangyuan and Zhu, Lingting and Chen, Mengzhao and Liu, Zhiheng and Liu, Wei and Guo, Qiushan and Huang, Weilin and others},
  journal={arXiv preprint arXiv:2505.07818},
  year={2025}
}

@inproceedings{liang2025streamv2v,
  title={Looking backward: Streaming video-to-video translation with feature banks},
  author={Liang, Feng and Kodaira, Akio and Xu, Chenfeng and Tomizuka, Masayoshi and Keutzer, Kurt and Marculescu, Diana},
  booktitle={International Conference on Learning Representations},
  volume={2025},
  pages={46425--46445},
  year={2025}
}

@article{he2025matrixgame2,
  title={{Matrix-Game 2.0}: An open-source, real-time, and streaming interactive world model},
  author={He, Xianglong and Peng, Chunli and Liu, Zexiang and Wang, Boyang and Zhang, Yifan and Cui, Qi and Kang, Fei and Jiang, Biao and An, Mengyin and Ren, Yangyang and others},
  journal={arXiv preprint arXiv:2508.13009},
  year={2025}
}

@article{bai2025peva,
  title={Whole-body conditioned egocentric video prediction},
  author={Bai, Yutong and Tran, Danny and Bar, Amir and LeCun, Yann and Darrell, Trevor and Malik, Jitendra},
  journal={Advances in Neural Information Processing Systems},
  volume={38},
  pages={164375--164418},
  year={2026}
}

@article{low2025talkingmachines,
  title={{TalkingMachines}: Real-time audio-driven {FaceTime}-style video via autoregressive diffusion models},
  author={Low, Chetwin and Wang, Weimin},
  journal={arXiv preprint arXiv:2506.03099},
  year={2025}
}

@article{xie2025xstreamer,
  title={{X-Streamer}: Unified human world modeling with audiovisual interaction},
  author={Xie, You and Gu, Tianpei and Li, Zenan and Zhang, Chenxu and Song, Guoxian and Zhao, Xiaochen and Liang, Chao and Jiang, Jianwen and Xu, Hongyi and Luo, Linjie},
  journal={arXiv preprint arXiv:2509.21574},
  year={2025}
}

@inproceedings{sun2026streamavatar,
  title={{StreamAvatar}: Streaming diffusion models for real-time interactive human avatars},
  author={Sun, Zhiyao and Peng, Ziqiao and Ma, Yifeng and Chen, Yi and Zhou, Zhengguang and Zhou, Zixiang and Zhang, Guozhen and Zhang, Youliang and Zhou, Yuan and Lu, Qinglin and others},
  booktitle={Proceedings of the IEEE/CVF Conference on Computer Vision and Pattern Recognition},
  pages={10887--10897},
  year={2026}
}

@inproceedings{ki2026avatarforcing,
  title={Avatar forcing: Real-time interactive head avatar generation for natural conversation},
  author={Ki, Taekyung and Jang, Sangwon and Jo, Jaehyeong and Yoon, Jaehong and Hwang, Sung Ju},
  booktitle={Proceedings of the IEEE/CVF Conference on Computer Vision and Pattern Recognition},
  year={2026}
}

@article{huang2026wanstreamer,
  title={{Video = World + Event Stream}},
  author={Huang, Lianghua and Wu, Zhi-Fan and Shi, Yupeng and Wang, Wei and Feng, Mengyang and Yu, Cheng and Liang, Chen and He, Junjie and Xie, Chen-Wei and Liu, Yu and others},
  journal={arXiv preprint arXiv:2607.15038},
  year={2026}
}

@inproceedings{huang2024chatvector,
  title={Chat vector: A simple approach to equip {LLMs} with instruction following and model alignment in new languages},
  author={Huang, Shih-Cheng and Li, Pin-Zu and Hsu, Yu-Chi and Chen, Kuang-Ming and Lin, Yu Tung and Hsiao, Shih-Kai and Tsai, Richard and Lee, Hung-yi},
  booktitle={Proceedings of the 62nd Annual Meeting of the Association for Computational Linguistics (Volume 1: Long Papers)},
  pages={10943--10959},
  year={2024}
}

@article{luo2023lcmlora,
  title={{LCM-LoRA}: A universal {Stable-Diffusion} acceleration module},
  author={Luo, Simian and Tan, Yiqin and Patil, Suraj and Gu, Daniel and Von Platen, Patrick and Passos, Apolin{\'a}rio and Huang, Longbo and Li, Jian and Zhao, Hang},
  journal={arXiv preprint arXiv:2311.05556},
  year={2023}
}

@article{fan2023dpok,
  title={{DPOK}: Reinforcement learning for fine-tuning text-to-image diffusion models},
  author={Fan, Ying and Watkins, Olivia and Du, Yuqing and Liu, Hao and Ryu, Moonkyung and Boutilier, Craig and Abbeel, Pieter and Ghavamzadeh, Mohammad and Lee, Kangwook and Lee, Kimin},
  journal={Advances in Neural Information Processing Systems},
  volume={36},
  pages={79858--79885},
  year={2023}
}

@inproceedings{yuan2024instructvideo,
  title={{InstructVideo}: Instructing video diffusion models with human feedback},
  author={Yuan, Hangjie and Zhang, Shiwei and Wang, Xiang and Wei, Yujie and Feng, Tao and Pan, Yining and Zhang, Yingya and Liu, Ziwei and Albanie, Samuel and Ni, Dong},
  booktitle={2024 IEEE/CVF Conference on Computer Vision and Pattern Recognition (CVPR)},
  pages={6463--6474},
  year={2024},
  organization={IEEE}
}

@inproceedings{liu2025flowdpo,
  title={Improving video generation with human feedback},
  author={Liu, Jie and Liu, Gongye and Liang, Jiajun and Yuan, Ziyang and Liu, Xiaokun and Zheng, Mingwu and Wu, Xiele and Wang, Qiulin and Xia, Menghan and Wang, Xintao and others},
  booktitle={Advances in Neural Information Processing Systems},
  volume={38},
  pages={82155--82192},
  year={2026}
}
}

\clearpage
\appendix
\section{Experimental Setup}
\label{appendix:experimental-details}

\subsection{Task Prompts}
The prompts specify only the object to insert, without describing the person's actions or the object's motion:
{\raggedright
\begin{itemize}
  \item Ball interaction: ``\texttt{Add a $\langle$ball description$\rangle$ to the person.}''
  \item Cat following: ``\texttt{Add a $\langle$cat description$\rangle$ following the person.}''
  \item Punching-bag interaction: ``\texttt{Add a $\langle$bag description$\rangle$ $\langle$location description$\rangle$.}''
  \item Garment zipping: ``\texttt{Substitute the outfit with $\langle$garment description$\rangle$.}''
\end{itemize}
}

\subsection{Training Configuration}
The recovery stage updates all teacher weights and transfers the task vector with $\alpha=1$ in Eq.~\eqref{eq:transfer}. The reinforcement stage trains a rank-256 LoRA adapter for 600 steps, using groups of $G=16$ rollouts and a window of $W=8$ chunks. We set $\gamma=0.5$, $\omega=1$, $(\delta_1,\delta_2)=(0.005,0.003)$, $A_{\max}=6$, and $\beta=100$, and optimize the adapter with AdamW at learning rate $10^{-5}$.

\subsection{Reward Design}
\label{appendix:reward}

Here we use ball interaction to illustrate the reward design. We define the rewards for the other tasks similarly, using the interaction state of each task.

DAVPO uses $K=2$ components: a ball-trajectory reward based on SAM~3 tracks of presence, location, size, and velocity, and a background reward based on masked L1 error outside the ball regions. The components are combined with $(\lambda_1,\lambda_2)=(0.65,0.35)$ after per-component normalization as in Eq.~\eqref{eq:combined-advantage}.

For the trajectory component, we run SAM~3 offline on each training target to obtain a reference ball track. Reference frames are labeled \emph{present}, \emph{absent}, or \emph{unknown} (e.g., due to motion blur), with unknown frames assigned zero weight. On present frames, missed detections score 0; otherwise, the score is $p(0.2+0.8k_{\mathrm{loc}}\bar q)$, where $p\in[0,1]$ is the detection confidence and $k_{\mathrm{loc}}=1/(1+(d/\tau)^2)$ measures localization accuracy using center distance $d$ and $\tau=\max(2r^\star,24\,\mathrm{px})$ for reference radius $r^\star$. The term $\bar q$ is a weighted mean of a constant (0.35), size agreement $1-\min(|\log_2(r/r^\star)|,1)$ (0.15), and velocity agreement $1/(1+(\Delta v/6\,\mathrm{px})^2)$ (0.15). Here $r$ is the detected radius and $\Delta v$ the per-frame velocity error. Absent frames score 1 unless a ball is detected, and extra detections are penalized to discourage duplicates. For the background component, we compute the masked L1 distance to the conditioning video outside dilated disks around reference and detected balls, then squash it using $\tanh(\cdot/0.12)$.

\FloatBarrier

\section{Ablations and Training Dynamics}
\label{appendix:ablations}

\subsection{Teacher Fine-Tuning}
\label{appendix:teacher-ft}
We ask whether fine-tuning the teacher with LoRA yields the same recovery
gains as full fine-tuning. We compare full fine-tuning with two rank-256 LoRA
variants, one applied to attention and one applied to all modules
(Table~\ref{tab:transfer}). After transfer, trajectory error is 0.203 with
attention-only LoRA, 0.167 with all-module LoRA, and 0.146 with full
fine-tuning. After reinforcement, the full fine-tuning variant still has
lower trajectory error than the all-module LoRA variant (0.111 \vs 0.133).
These results suggest that full rank fine-tuning is needed to achieve the
strongest recovery gains in our setting.

\begin{table}[t]
\centering
\caption{Teacher fine-tuning and task-vector transfer. Columns
report trajectory error before transfer ($\theta_{\mathrm{SFT}}$), after
transfer ($\theta_0$), and after both RTR stages. The results show that LoRA cannot replace full rank fine-tuning without quality loss in the recovery stage.}
\small
\setlength{\tabcolsep}{4pt}
\begin{tabular}{@{}lccc@{}}
\toprule
& \multicolumn{3}{c}{Traj.\ err.\,$\downarrow$} \\
\cmidrule(l){2-4}
Fine-tuning & $\theta_{\mathrm{SFT}}$ & $\theta_0$ & RTR \\
\midrule
LoRA, attention & 0.381 & 0.203 & -- \\
LoRA, all modules & 0.267 & 0.167 & 0.133 \\
\oursrow
\textbf{Full fine-tuning} & \textbf{0.204} & \textbf{0.146} & \textbf{0.111} \\
\bottomrule
\end{tabular}
\label{tab:transfer}
\end{table}

\subsection{Task-Vector Scale}
\label{appendix:alpha}
\begin{figure}[t]
  \centering
  \includegraphics[width=0.55\linewidth]{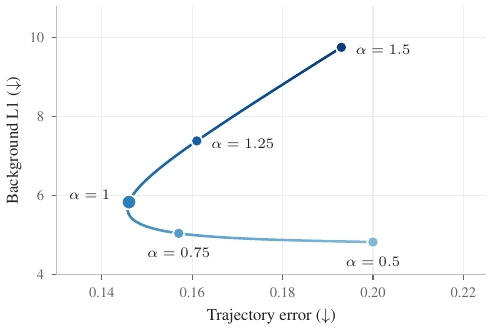}
  \caption{Task-vector scale. Trajectory error against background L1 for
  Recovery only with the task vector scaled by $\alpha$, before
  reinforcement. The
  curve connects the points in order of $\alpha$.}
  \label{fig:alpha}
\end{figure}

We ask how the task-vector scale $\alpha$ affects interaction accuracy and
background fidelity before reinforcement.
We evaluate $\alpha\in\{0.5,0.75,1,1.25,1.5\}$ in Figure~\ref{fig:alpha}.
The unscaled task vector ($\alpha=1$) achieves the lowest trajectory error
of 0.146. The other scales give significantly higher errors (0.200, 0.157,
0.161, and 0.193, respectively). Background L1 increases monotonically
with $\alpha$, from 4.83 at $\alpha=0.5$ to 9.76 at $\alpha=1.5$.
We therefore use the unscaled task vector to initialize reinforcement
as it gives the most accurate trajectories.

\subsection{Reward Normalization}
\label{appendix:reward-normalization}

Does normalizing each reward component separately improve interaction accuracy
and background fidelity? Starting from the recovered checkpoint $\theta_0$,
we train both variants for 1000 steps with episode-level credit. We compare
GDPO-style per-component normalization~\citep{liu2026gdpo} with GRPO-style
normalization of the weighted sum~\citep{shao2024deepseekmath}. Our experiment shows that per-component normalization reduces trajectory error
from 0.124 to 0.115 and background L1 from 5.13 to 3.76 compared to weighted-sum normalization. For this reason, in
DAVPO we use Eq.~\eqref{eq:gated-z} to normalize returns for each reward
component before combining their advantages in Eq.~\eqref{eq:combined-advantage}.

\subsection{Training Dynamics}
\label{appendix:dynamics}

\begin{figure}[t]
  \centering
  \includegraphics[width=0.55\linewidth]{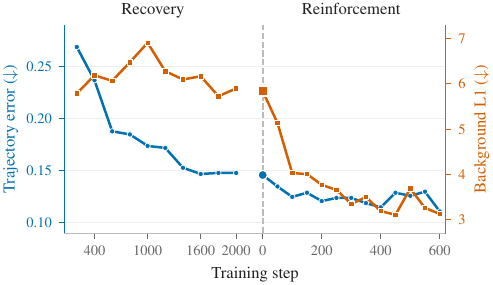}
  \caption{Ball interaction training dynamics across RTR stages. The dashed line marks reinforcement step 0 right after task-vector transfer.}
  \label{fig:dynamics}
\end{figure}

Figure~\ref{fig:dynamics} tracks both RTR stages on ball interaction across
training.

\FloatBarrier

\section{Method Comparisons}

\subsection{Interaction Gains Through Task-Vector Transfer}
We want to understand how much of the improvement in interaction capability is preserved by the weight-space task-vector transfer approach described in Section~\ref{sec:task-vector}.
Although the many-step teacher $\theta_T$ is not capable of real-time inference and thus cannot be deployed, we evaluate it before and after fine-tuning to assess how interaction capability improves through recovery and how effectively these gains transfer to the distilled model.
Our experimental results show that, after fine-tuning, $\theta_{\mathrm{SFT}}$ achieves a trajectory error of 0.204, a 64.8\% reduction from 0.579 with $\theta_T$.
This is close to the 65.3\% reduction obtained by transferring the task vector to the distilled model, from 0.421 to 0.146, suggesting that weight-space transfer retains almost the full relative gain from teacher fine-tuning.

\subsection{LoRA Transfer Methods}

\paragraph{CASA transfer.}
CASA~\citep{wang2026casa} uses weight spectra to transfer LoRA adapters
between video diffusion models without data.
We test whether CASA can match full teacher fine-tuning followed by
task-vector transfer. Attention-only and all-module CASA achieve trajectory
errors of 0.189 and 0.157 and background L1 values of 5.73 and 5.42,
respectively. Both trajectory errors exceed our approach's 0.146, showing worse performance in our setting.

\paragraph{DART transfer.}
DART~\citep{li2026dart} reparameterizes a base model's LoRA adapter for
reuse in its few-step distilled student without retraining.
We test our reimplementation of DART on the same two LoRAs. The attention-only
and all-module variants achieve trajectory errors of 0.370 and 0.374 and
background L1 values of 4.68 and 5.02, respectively. Both trajectory errors
remain substantially above the 0.146 achieved by full fine-tuning followed
by task-vector transfer.

\subsection{AR-CoPO Beyond 100 Iterations}
\label{appendix:arcopo-steps}
Can training AR-CoPO beyond the 100 steps reported in Table~\ref{tab:framework}
close the gap to DAVPO? We compare checkpoints from both methods starting
from the same recovered checkpoint $\theta_0$ (Table~\ref{tab:arcopo-steps}).

With $\kappa=1$, AR-CoPO deteriorates by step 150, with trajectory error
rising from 0.160 to 0.757 and background L1 from 11.64 to 50.97. Setting
$\kappa$ to the median pairwise distance delays the deterioration, with the
two errors reaching 0.287 and 22.08 by step 350. The experiment shows that additional training widens DAVPO's advantage over both AR-CoPO variants.

\begin{table}[t]
\centering
\caption{AR-CoPO and DAVPO checkpoints from the same recovered
initialization $\theta_0$. Additional training widens DAVPO's advantage over both AR-CoPO variants.}
\small
\setlength{\tabcolsep}{4pt}
\begin{tabular}{@{}lccc@{}}
\toprule
Method & Step & Traj.\ err.\,$\downarrow$ & BG L1\,$\downarrow$ \\
\midrule
AR-CoPO ($\kappa=1$) & 100 & 0.160 & 11.64 \\
 & 150 & 0.757 & 50.97 \\
 & 200 & 0.914 & 57.58 \\
\midrule
AR-CoPO ($\kappa=$ median) & 100 & 0.147 & 6.05 \\
 & 150 & 0.149 & 6.80 \\
 & 200 & 0.152 & 7.57 \\
 & 300 & 0.209 & 19.18 \\
 & 350 & 0.287 & 22.08 \\
\midrule
\textbf{DAVPO (Ours)} & 100 & 0.125 & 4.03 \\
 & 150 & 0.129 & 4.01 \\
 & 200 & 0.121 & 3.77 \\
 & 250 & 0.124 & 3.66 \\
 & 300 & 0.124 & 3.35 \\
 & 350 & 0.119 & 3.50 \\
 & 400 & 0.115 & 3.19 \\
\oursrow
 & \textbf{600} & \textbf{0.111} & \textbf{3.13} \\
\bottomrule
\end{tabular}
\label{tab:arcopo-steps}
\end{table}

\FloatBarrier

\section{Results Across Tasks}
\label{appendix:per-task}

Table~\ref{tab:per-task} extends the cat-following and punching-bag comparison
in Table~\ref{tab:generalization} to include the Recovery only results.

\begin{table}[!ht]
\centering
\caption{Both RTR stages on cat following and punching-bag
interaction. Trajectory errors
are task-specific and are not comparable across tasks.}
\small
\setlength{\tabcolsep}{4pt}
\begin{tabular}{@{}llcc@{}}
\toprule
Task & Stage & Traj.\ err.\,$\downarrow$ & BG L1\,$\downarrow$ \\
\midrule
Cat following & Baseline ($\theta_D$) & 0.709 & 7.83 \\
 & Recovery only ($\theta_0$) & 0.243 & 7.13 \\
\oursrow
 & \textbf{RTR (Ours)} & \textbf{0.228} & \textbf{3.57} \\
\midrule
Punching bag & Baseline ($\theta_D$) & 0.784 & 5.03 \\
 & Recovery only ($\theta_0$) & 0.625 & 8.02 \\
\oursrow
 & \textbf{RTR (Ours)} & \textbf{0.617} & \textbf{4.21} \\
\bottomrule
\end{tabular}
\label{tab:per-task}
\end{table}

\FloatBarrier

\section{Additional Qualitative Results}
\label{appendix:qualitative}

\begin{figure*}[t]
  \centering
  \qualgrid{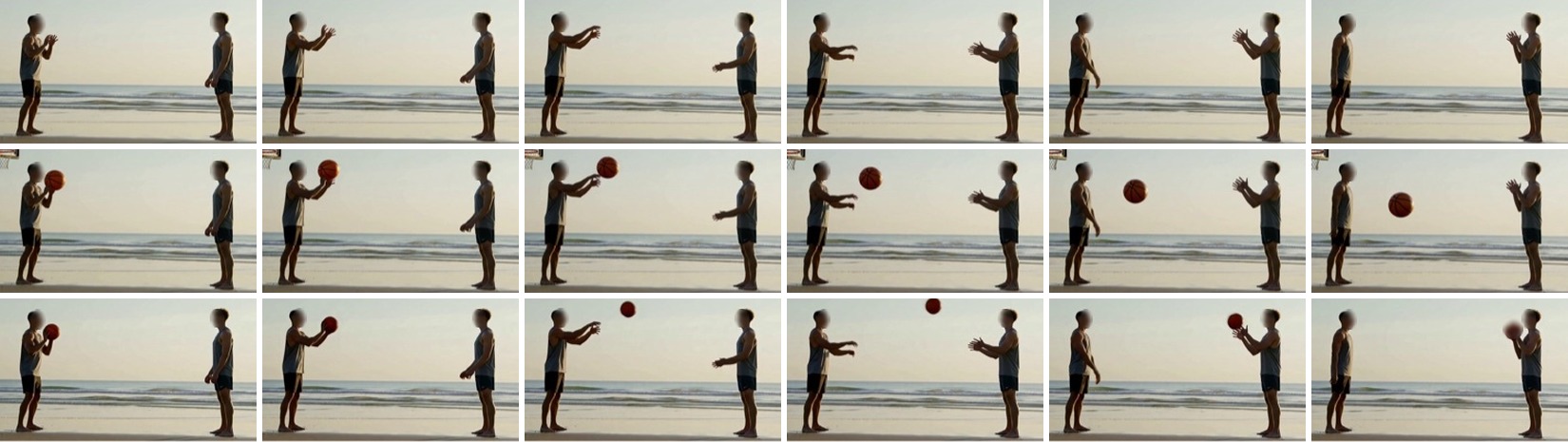}{0.0, 0.5, 1.0, 1.6, 2.1, 2.6}
  \caption{Ball interaction. The base model renders an oversized ball that drifts in
  mid-air and never reaches the catcher; in ours, the ball arcs into
  the catcher's hands.}
  \label{fig:qual-ball-01}
\end{figure*}

\begin{figure*}[tp]
  \centering
  \qualgrid{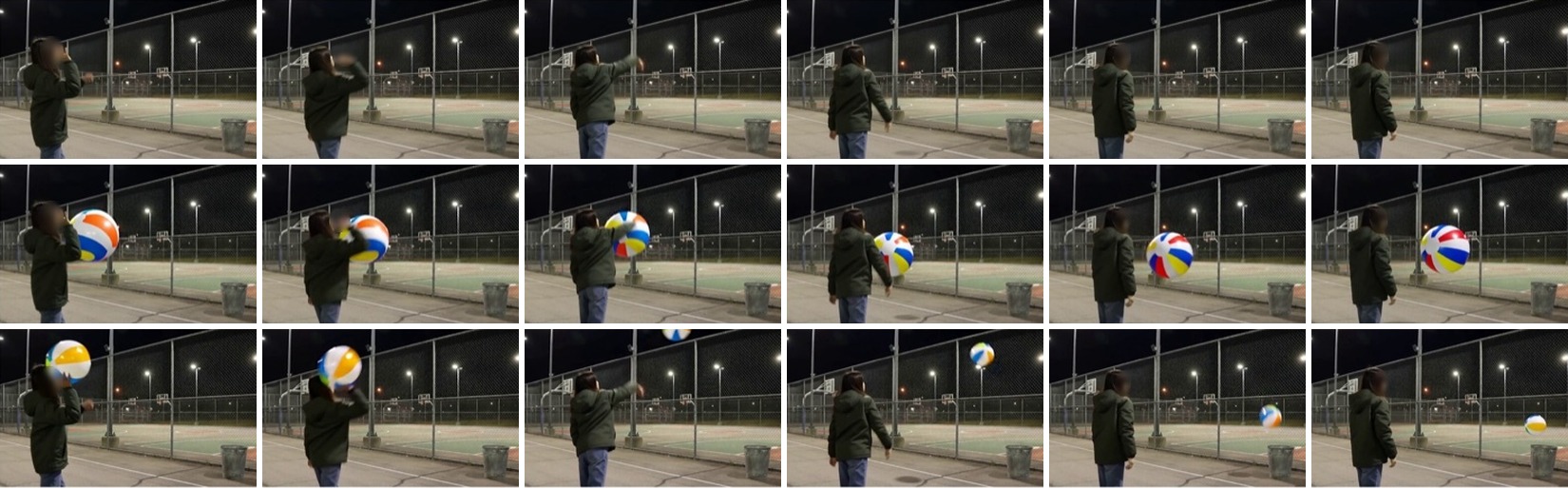}{0.0, 0.4, 0.8, 1.2, 1.6, 2.0}
  \caption{Ball interaction. The base model keeps an oversized beach ball beside the
  thrower's hand after the throw; in ours, the hand releases it, and the ball flies
  across the court.}
  \label{fig:qual-ball-02}
\end{figure*}

\begin{figure*}[tp]
  \centering
  \qualgrid{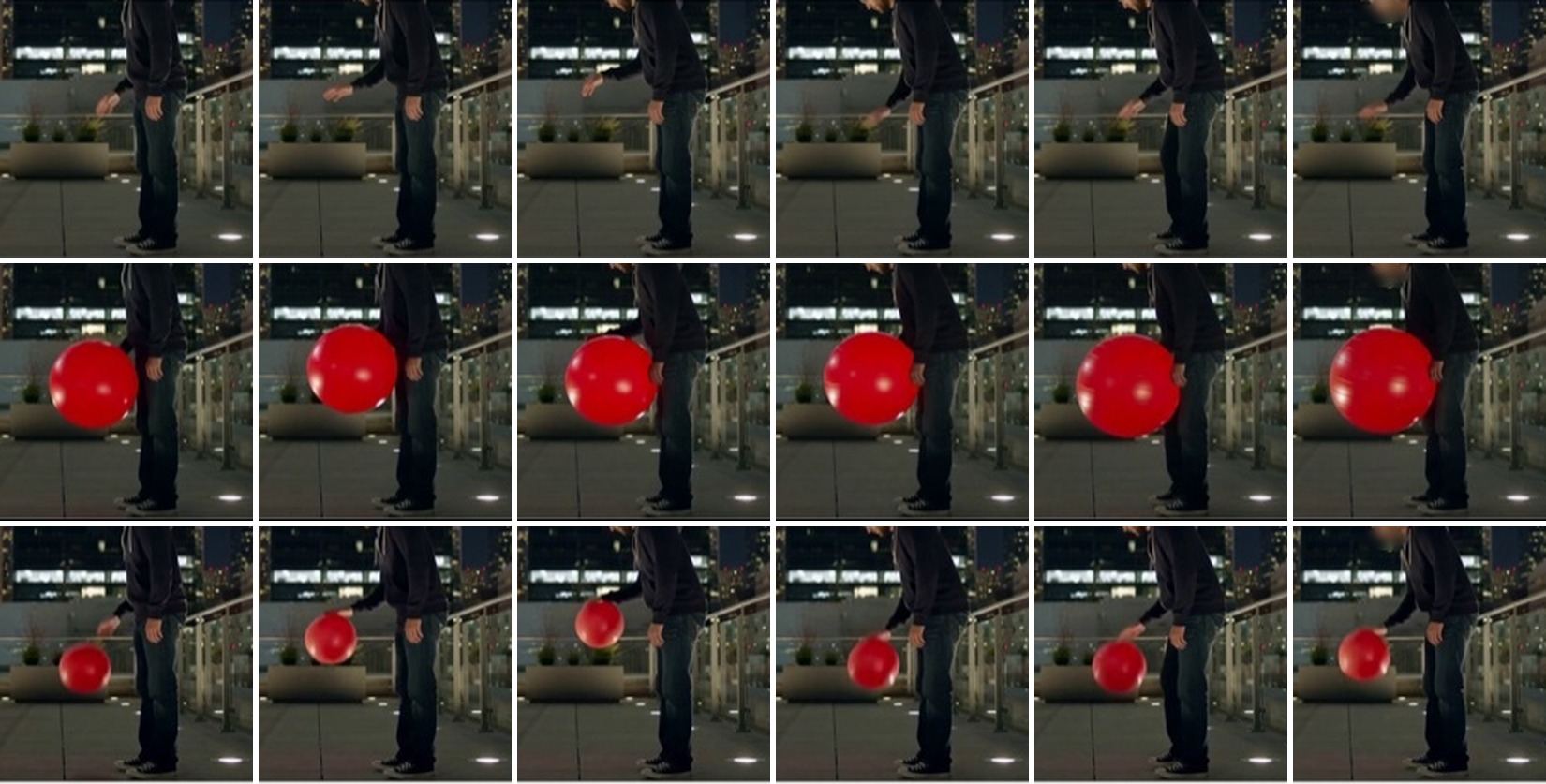}{0.0, 1.0, 2.0, 2.9, 3.9, 4.9}
  \caption{Ball interaction. The base model renders an oversized ball that hovers at
  waist height while the hand moves; in ours, the ball is dribbled in time with the
  hand.}
  \label{fig:qual-ball-03}
\end{figure*}

\begin{figure*}[tp]
  \centering
  \qualgrid{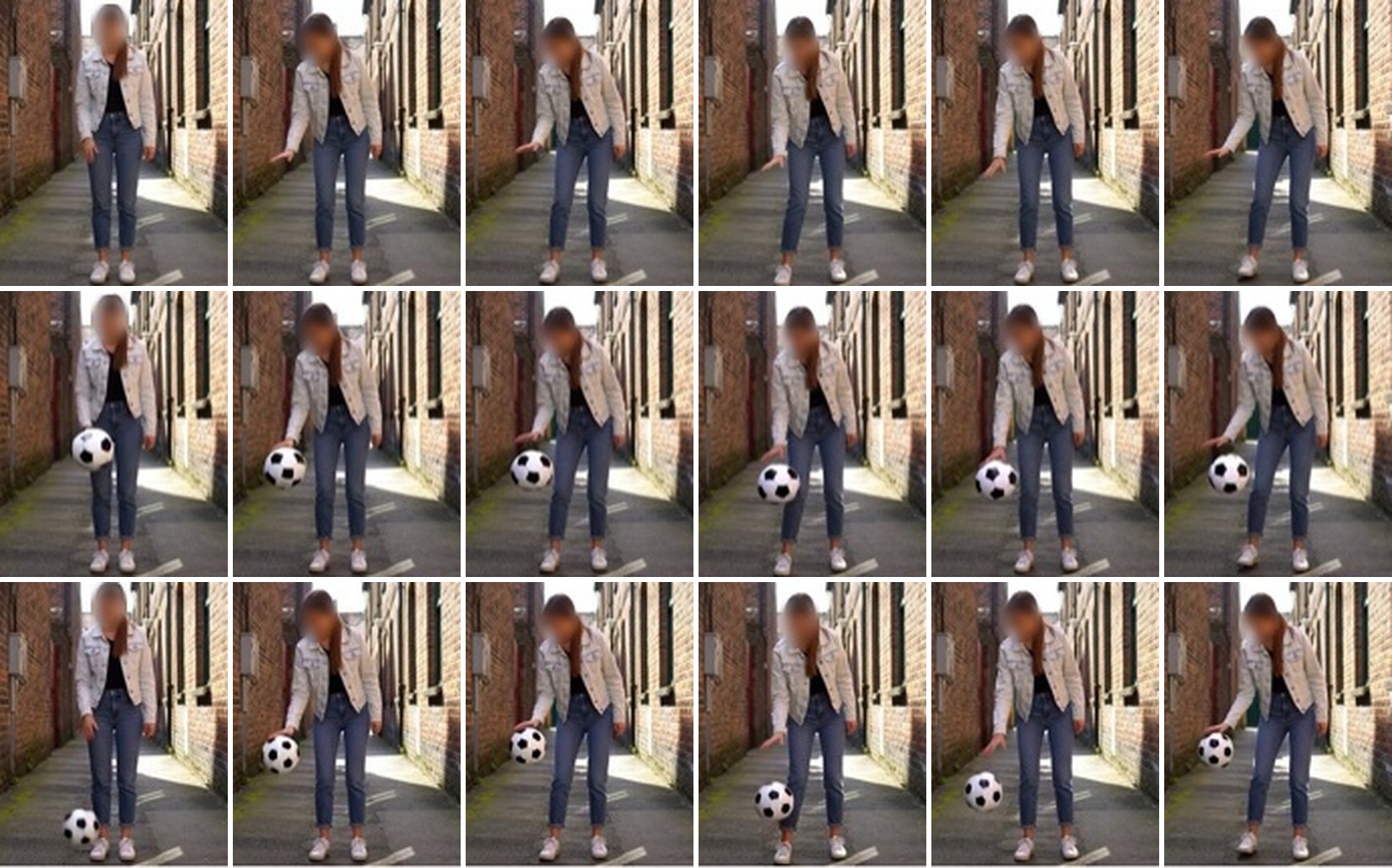}{0.0, 1.0, 2.0, 2.9, 3.9, 4.9}
  \caption{Ball interaction. The base model holds the ball at a fixed height beside the
  hand; in ours, it drops to the ground and bounces back up to the hand.}
  \label{fig:qual-ball-04}
\end{figure*}

\begin{figure*}[tp]
  \centering
  \qualgrid{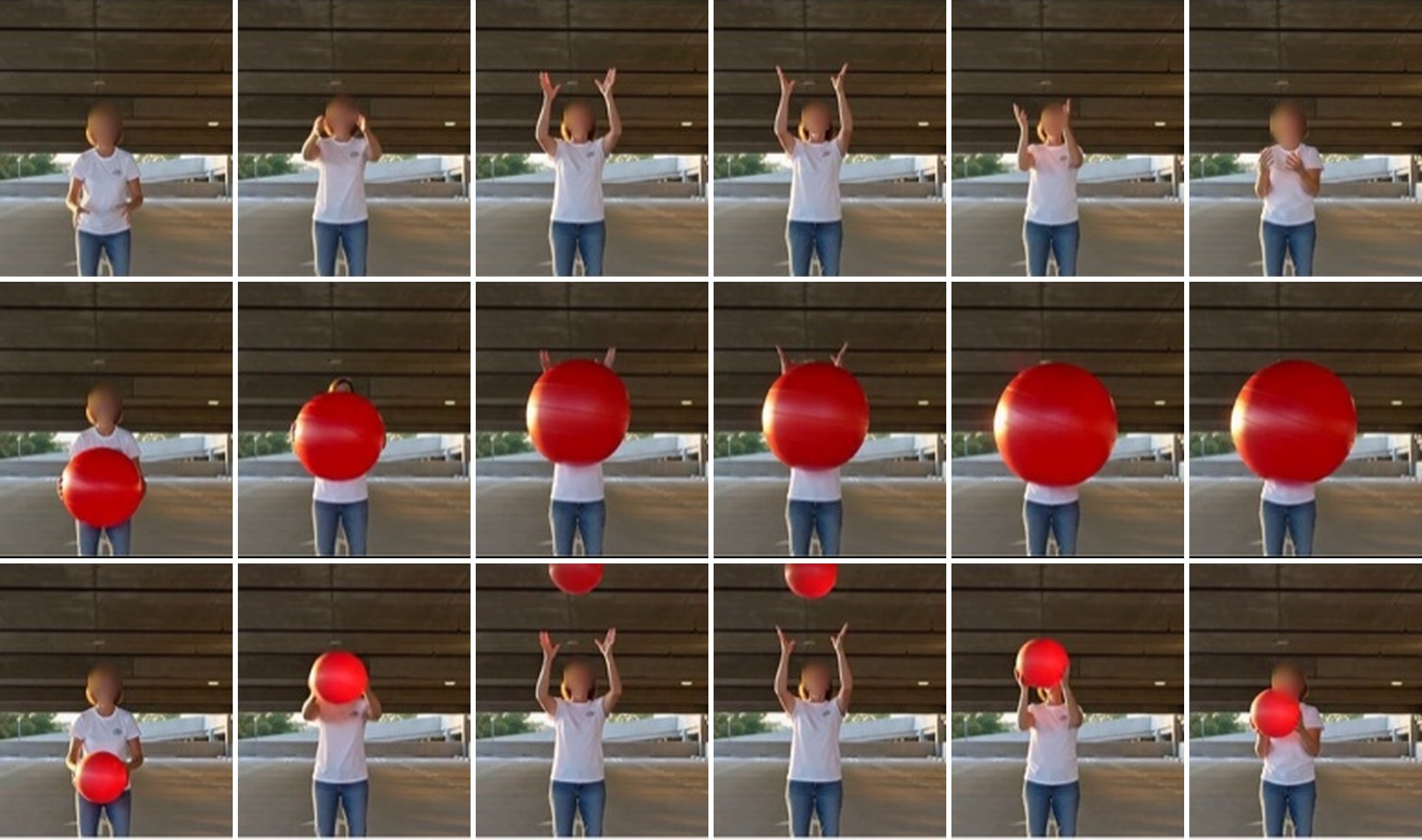}{0.0, 0.9, 1.8, 2.6, 3.5, 4.4}
  \caption{Ball interaction. The base model renders an oversized ball that covers the
  person's face and body; in ours, the ball is tossed above the head and back into
  the hands as the arms rise and fall.}
  \label{fig:qual-ball-05}
\end{figure*}

\begin{figure*}[tp]
  \centering
  \qualgrid{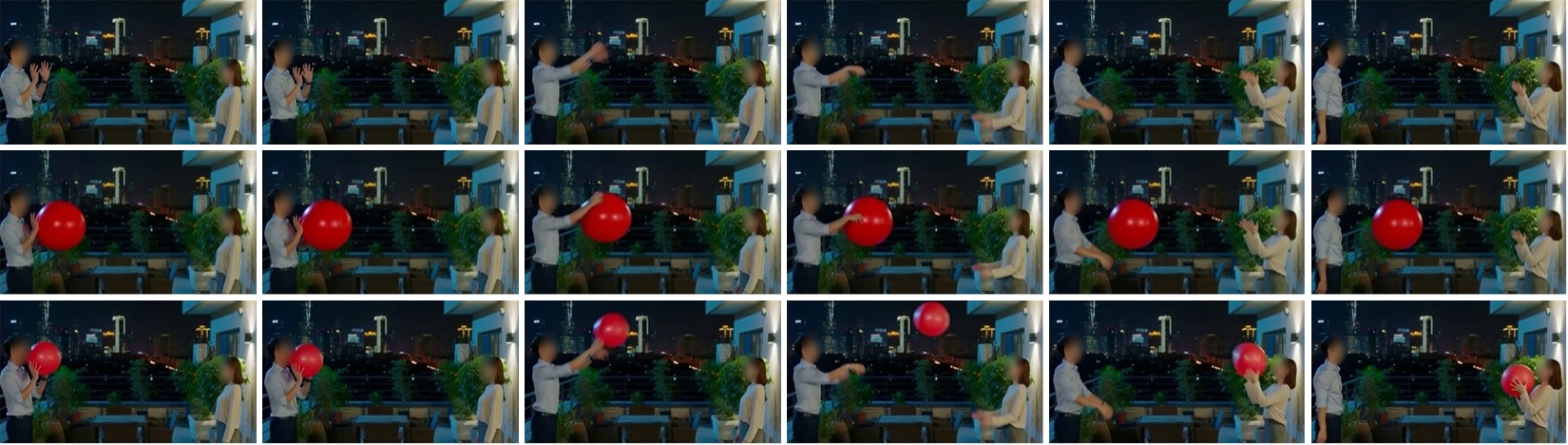}{0.0, 0.3, 0.7, 1.0, 1.3, 1.6}
  \caption{Ball interaction. The base model keeps an oversized ball hovering in front of
  the thrower; in ours, the ball is passed in an arc to the woman, who catches it.}
  \label{fig:qual-ball-06}
\end{figure*}

\begin{figure*}[tp]
  \centering
  \qualgrid{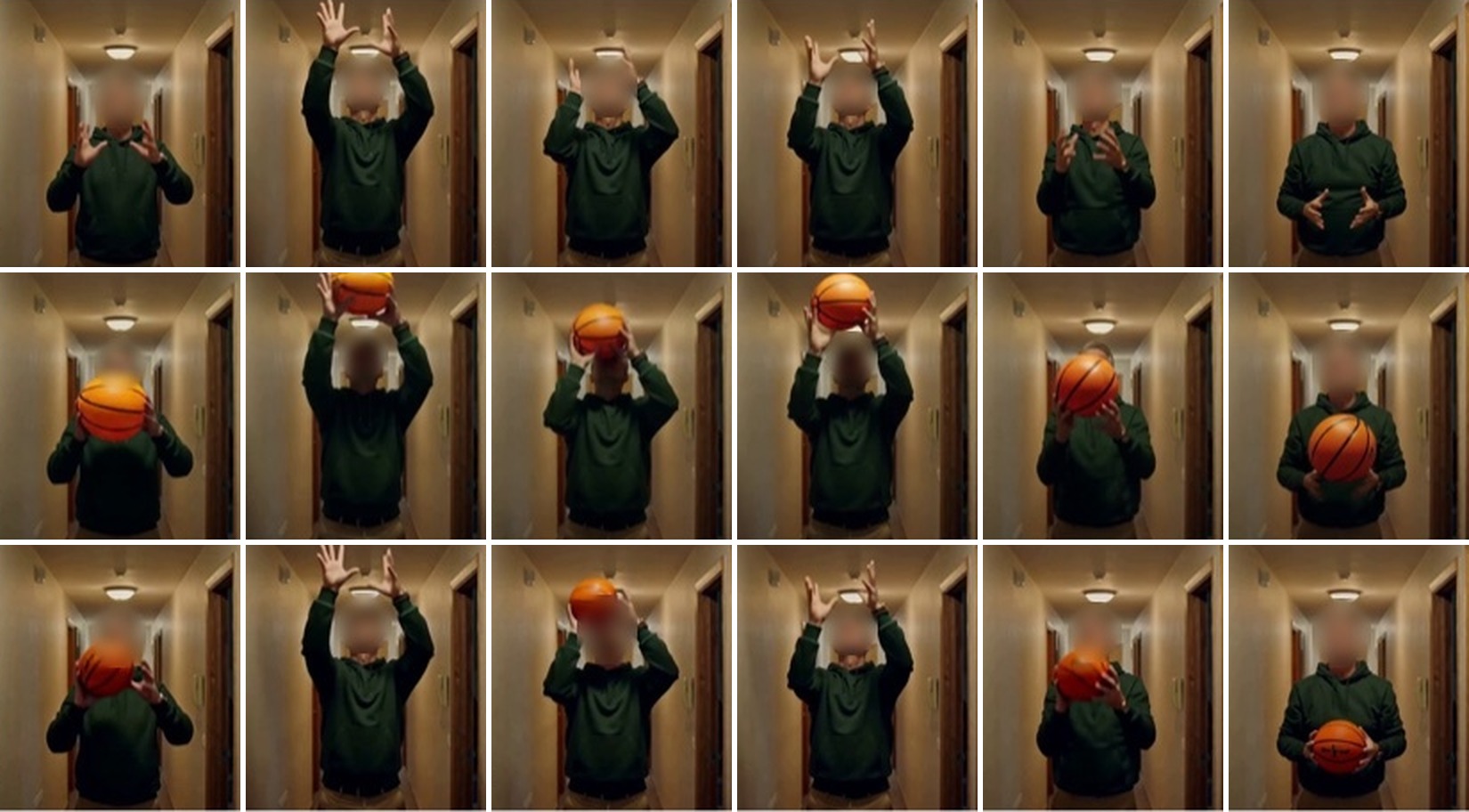}{0.0, 0.7, 1.3, 2.0, 2.7, 3.4}
  \caption{Ball interaction. The base model keeps the ball attached to the raised hands;
  in ours, it is tossed above the frame and caught as the hands come together.}
  \label{fig:qual-ball-07}
\end{figure*}

\begin{figure*}[tp]
  \centering
  \qualgrid{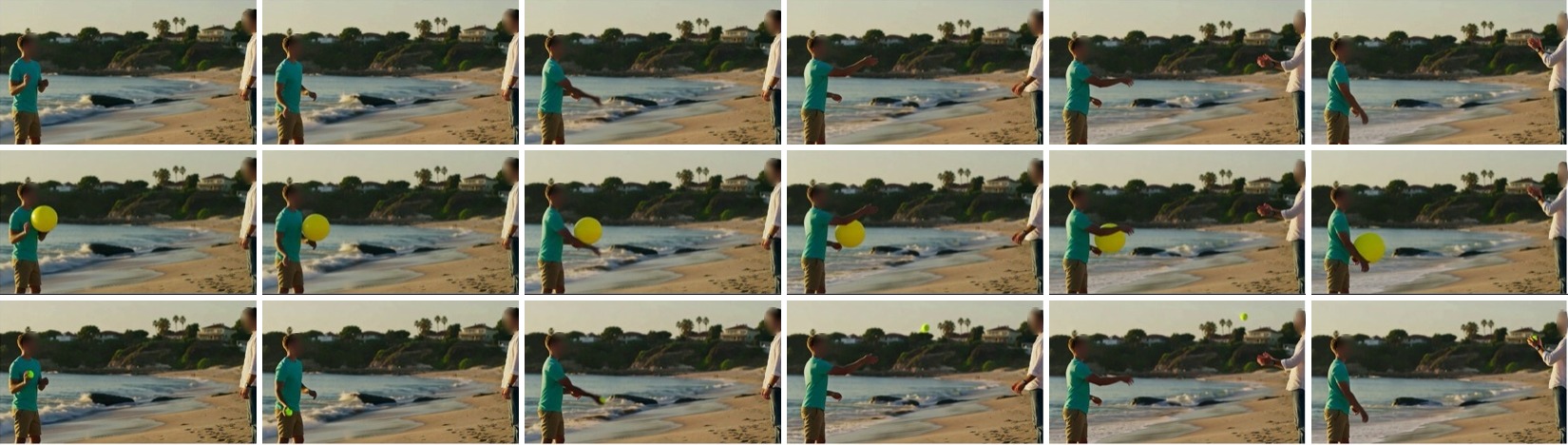}{0.0, 0.5, 1.0, 1.5, 2.0, 2.5}
  \caption{Ball interaction. The base model renders an oversized ball that stays in
  front of the thrower; in ours, a small ball is thrown across to the catcher.}
  \label{fig:qual-ball-08}
\end{figure*}

\begin{figure*}[tp]
  \centering
  \qualgrid{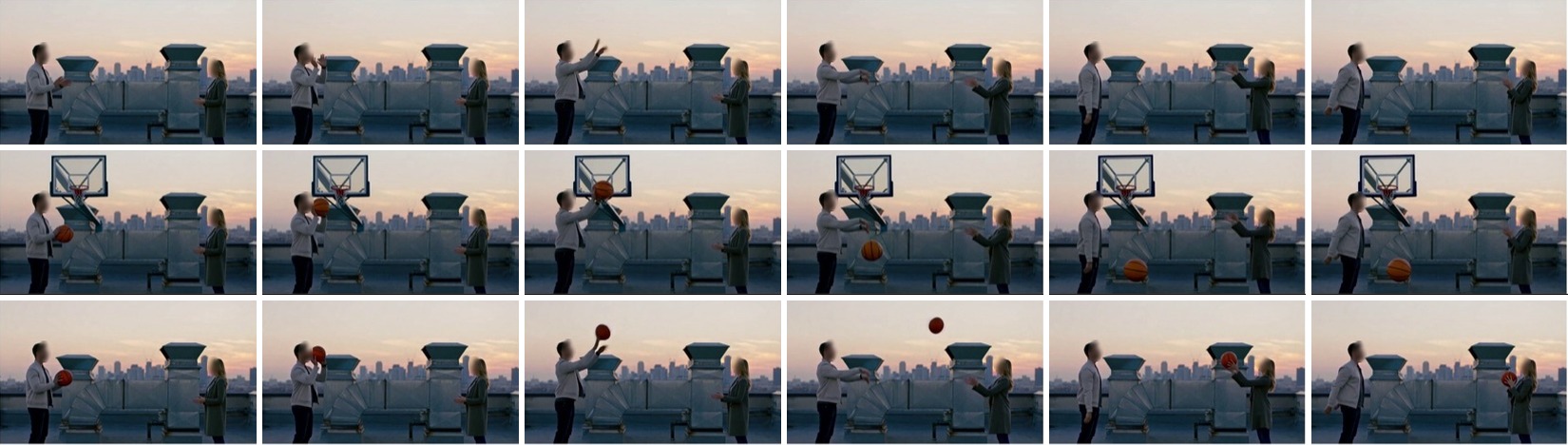}{0.0, 0.7, 1.3, 2.0, 2.6, 3.3}
  \caption{Ball interaction. The base model adds a basketball hoop to the scene and
  drops the ball to the ground; in ours, the ball is passed in an arc to the woman.}
  \label{fig:qual-ball-09}
\end{figure*}

\begin{figure*}[tp]
  \centering
  \qualgrid{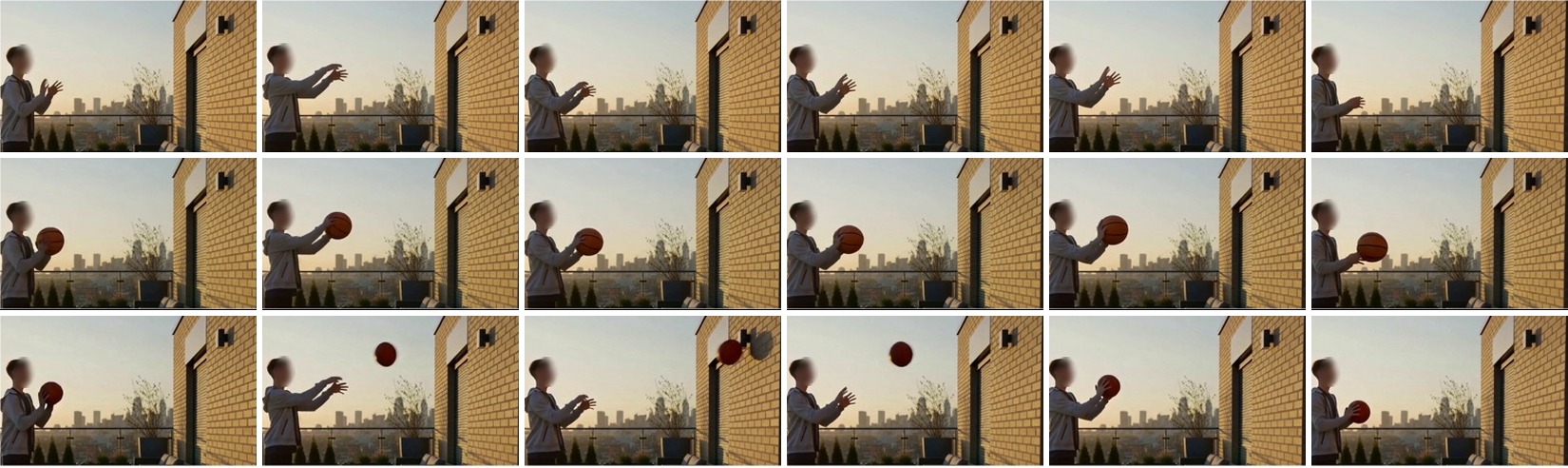}{0.0, 0.5, 1.1, 1.7, 2.2, 2.8}
  \caption{Ball interaction. The base model keeps the ball in the hands throughout; in ours,
  it is thrown against the wall and rebounds into the hands.}
  \label{fig:qual-ball-10}
\end{figure*}

\begin{figure*}[tp]
  \centering
  \qualgrid{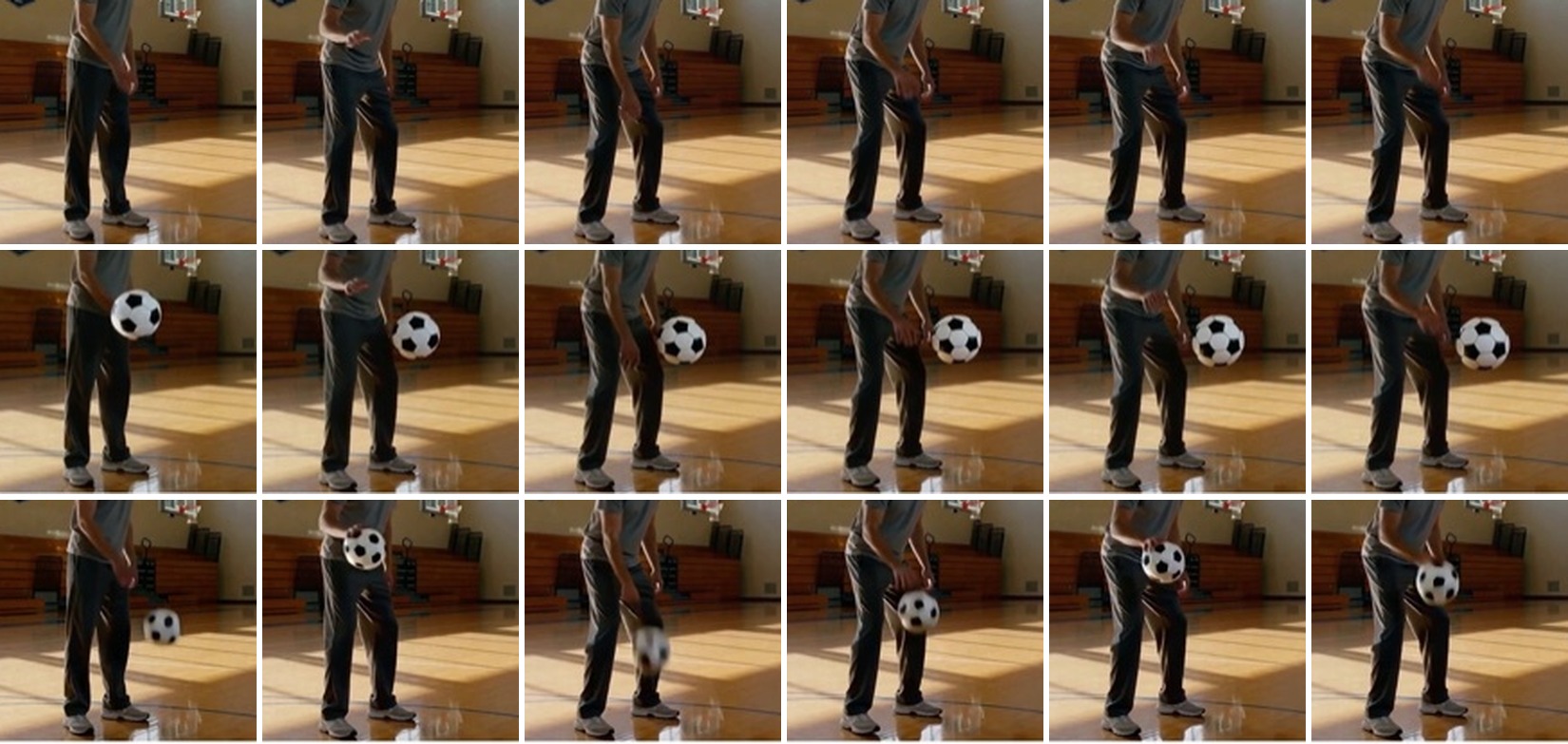}{0.0, 1.0, 2.0, 2.9, 3.9, 4.9}
  \caption{Ball interaction. The base model keeps the ball floating at thigh height
  regardless of the leg motion; in ours, the ball bounces off the foot and knee
  in step with the kicks.}
  \label{fig:qual-ball-11}
\end{figure*}

\begin{figure*}[tp]
  \centering
  \qualgrid{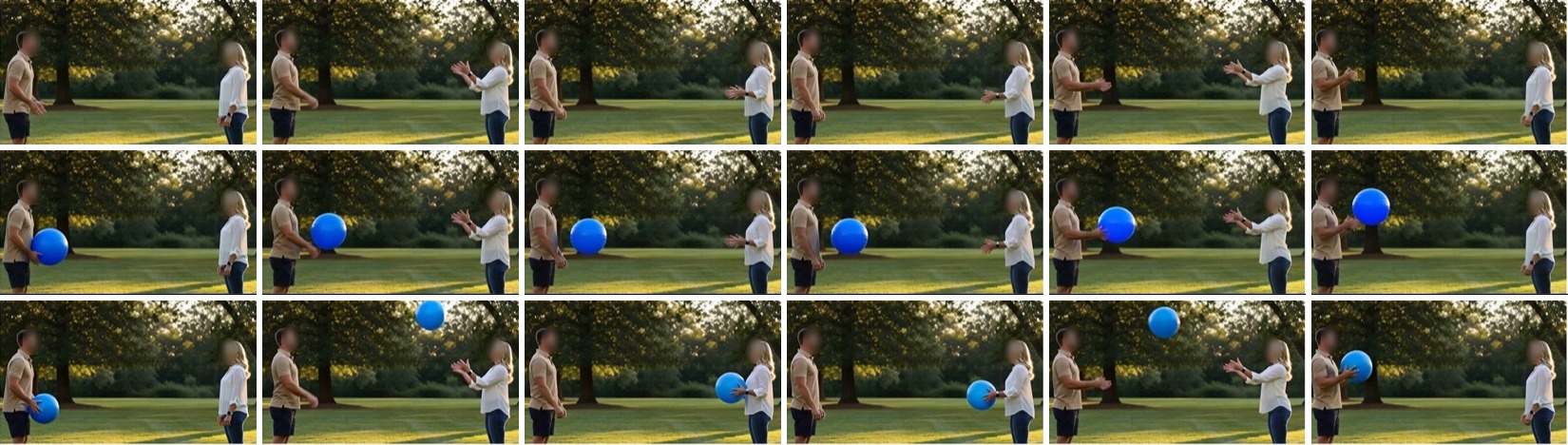}{0.0, 1.0, 2.0, 2.9, 3.9, 4.9}
  \caption{Ball interaction. The base model keeps the ball in the man's hands
  throughout; in ours, the ball is thrown back and forth between the two people in
  arcs.}
  \label{fig:qual-ball-12}
\end{figure*}

\begin{figure*}[tp]
  \centering
  \qualgrid{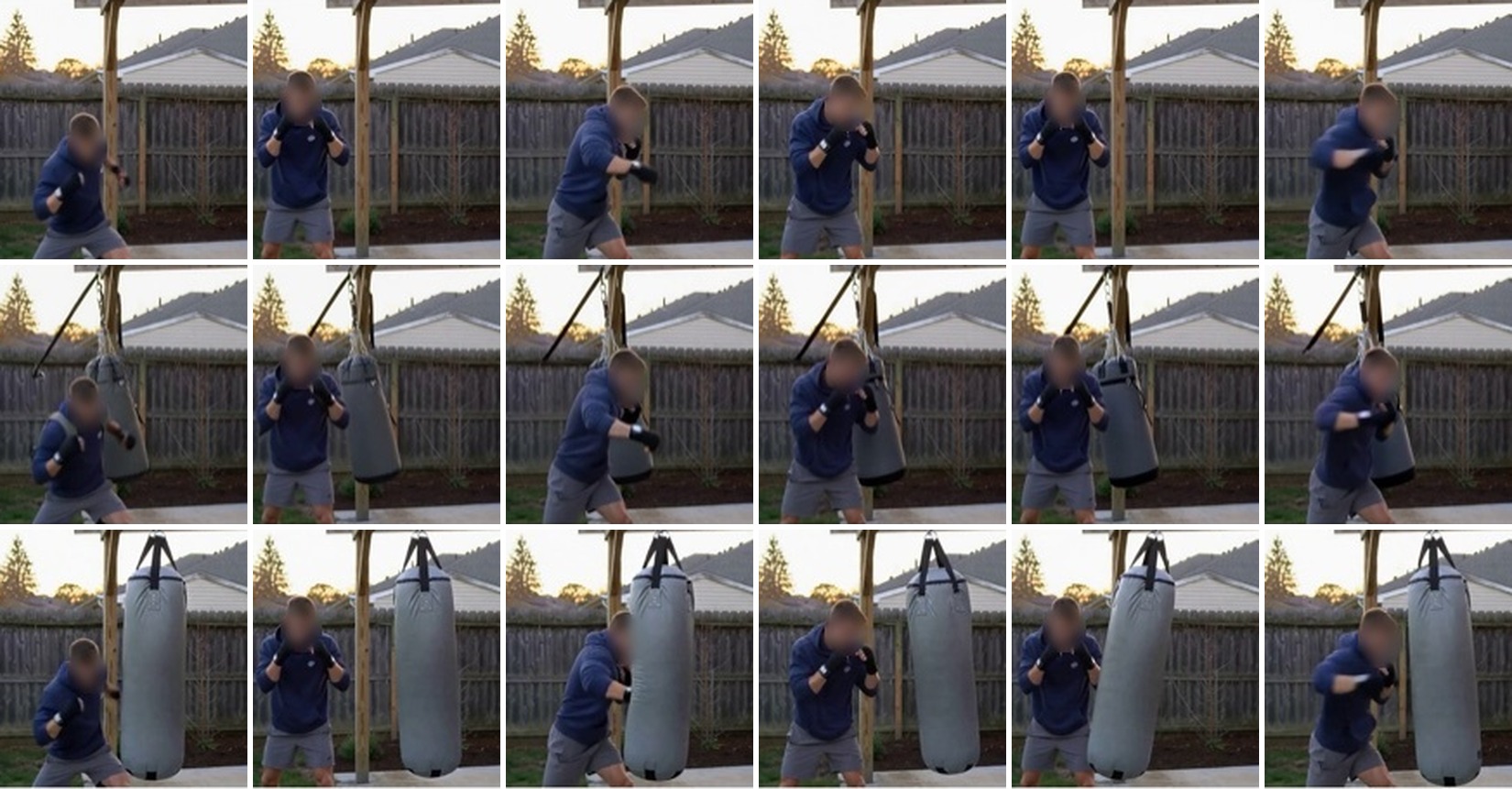}{0.0, 1.0, 2.0, 2.9, 3.9, 4.9}
  \caption{Punching bag interaction. The base model suspends the bag from a diagonal strap
  and lets it overlap the boxer's body; ours hangs the bag from the overhead
  beam beside the boxer.}
  \label{fig:qual-bag-01}
\end{figure*}

\begin{figure*}[tp]
  \centering
  \qualgrid{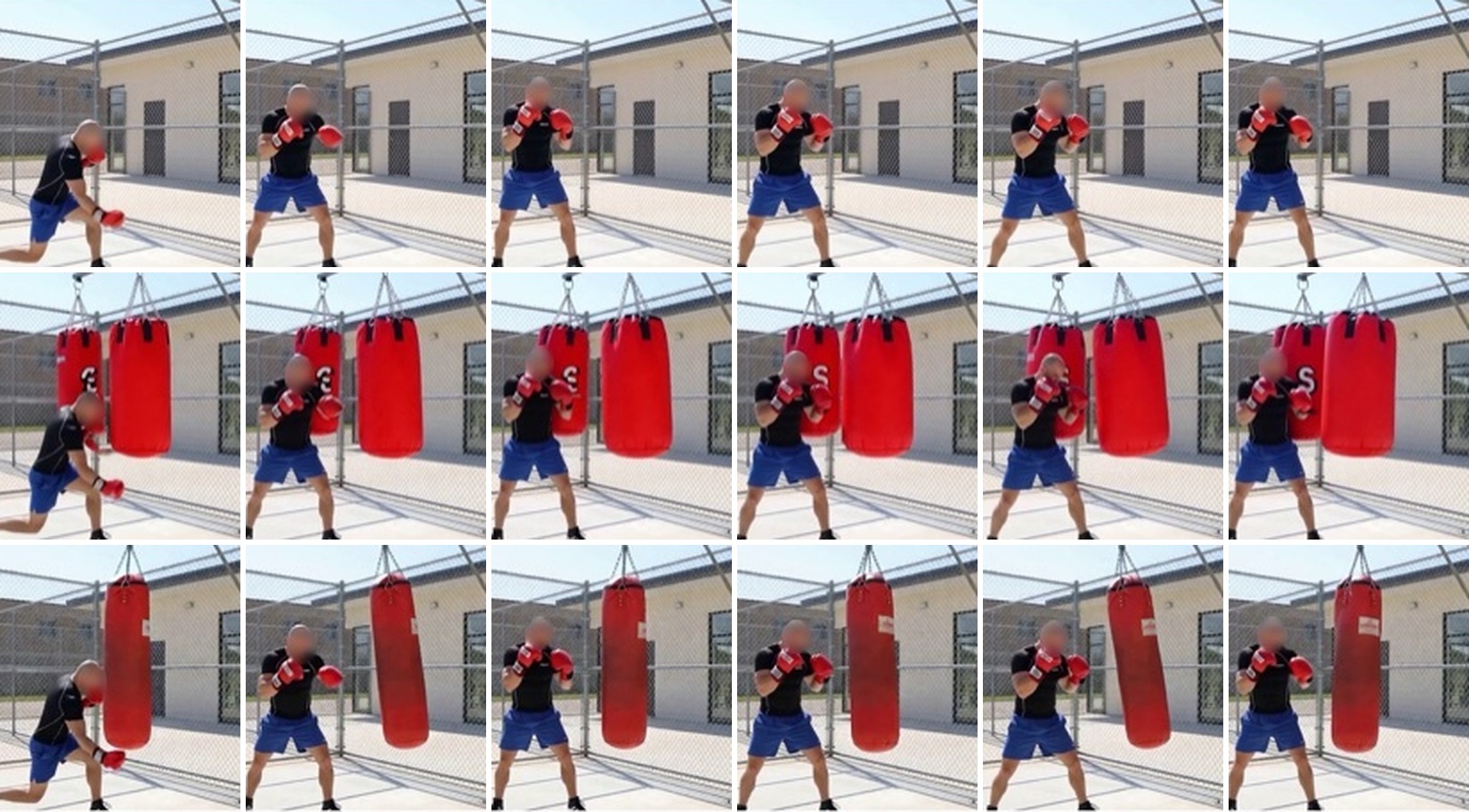}{0.0, 1.0, 2.0, 2.9, 3.9, 4.9}
  \caption{Punching bag interaction. The base model inserts two bags side by side, both
  static; ours inserts a single bag that swings after each punch.}
  \label{fig:qual-bag-02}
\end{figure*}

\begin{figure*}[tp]
  \centering
  \qualgrid{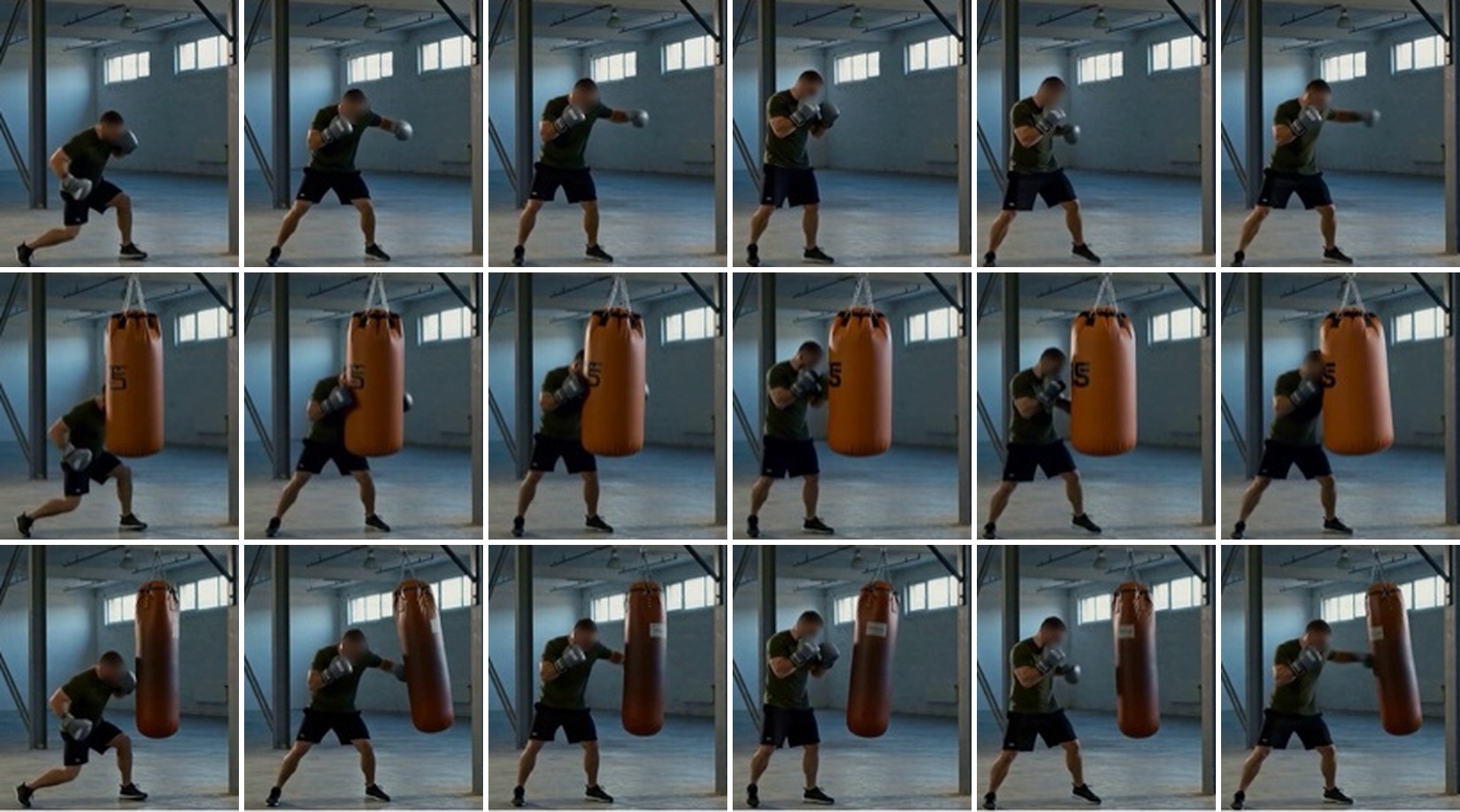}{0.0, 0.9, 1.8, 2.8, 3.7, 4.6}
  \caption{Punching bag interaction. The base model places the bag where it overlaps the
  boxer's body; ours hangs it at arm's length, and the bag swings when
  struck.}
  \label{fig:qual-bag-03}
\end{figure*}

\begin{figure*}[tp]
  \centering
  \qualgrid{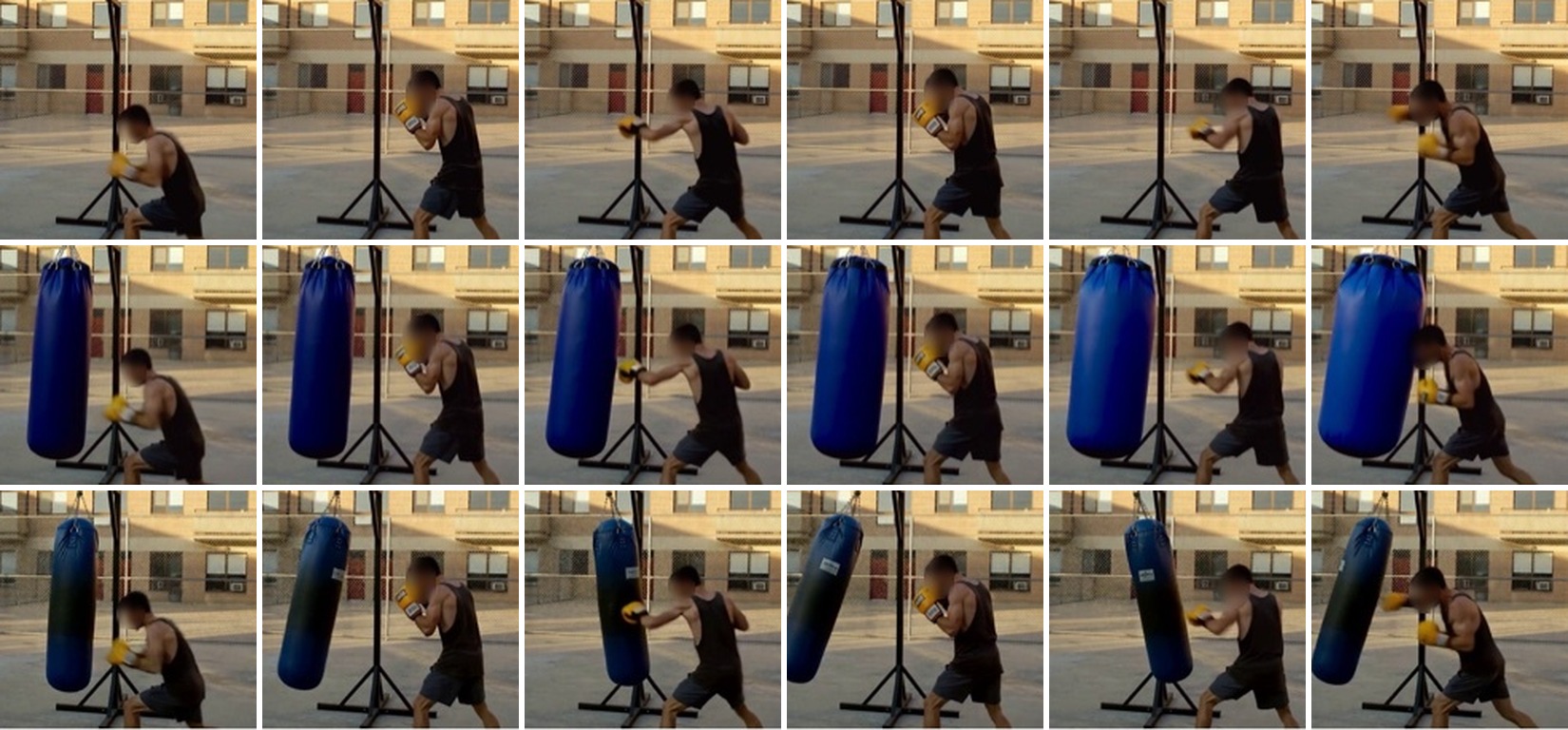}{0.0, 1.0, 2.0, 2.9, 3.9, 4.9}
  \caption{Punching bag interaction. The base model renders a bag that grows across frames
  and stays upright; ours keeps the bag at a fixed size, and it swings away
  from the punches.}
  \label{fig:qual-bag-04}
\end{figure*}

\begin{figure*}[tp]
  \centering
  \qualgrid{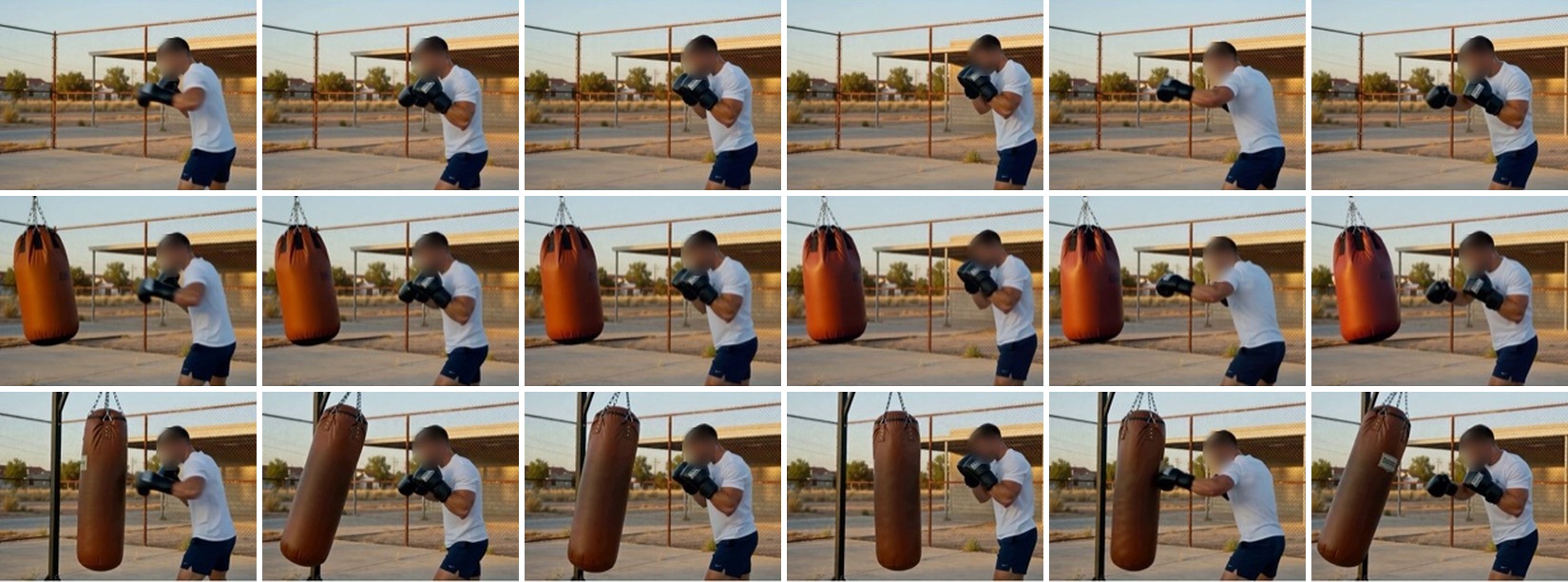}{0.0, 1.0, 2.0, 2.9, 3.9, 4.9}
  \caption{Punching bag interaction. The base model hangs the bag out of the boxer's
  reach, and the bag never moves; ours hangs it from a post within reach, where
  it swings in response to the punches.}
  \label{fig:qual-bag-05}
\end{figure*}

\begin{figure*}[tp]
  \centering
  \qualgrid{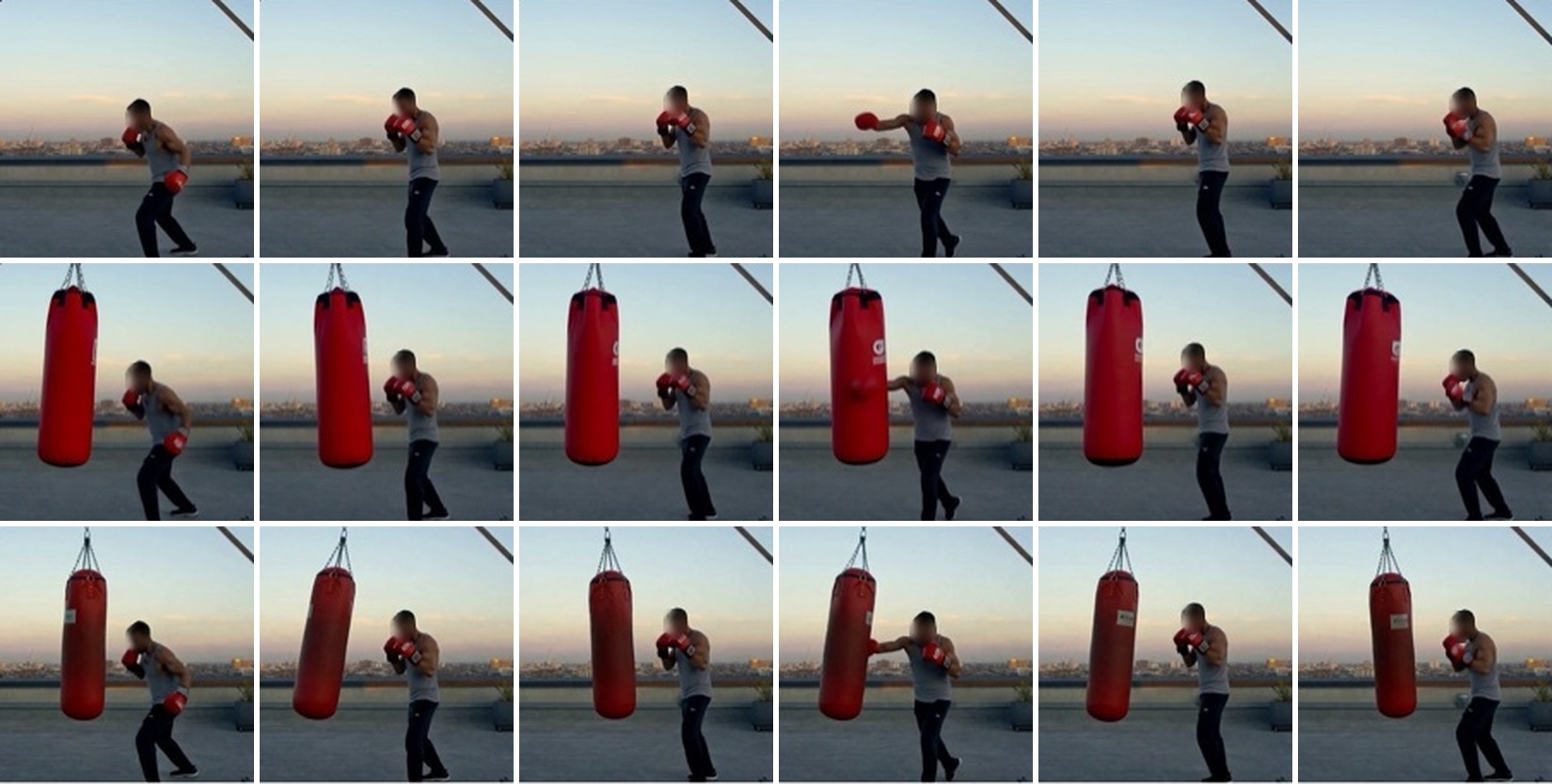}{0.0, 1.0, 2.0, 2.9, 3.9, 4.9}
  \caption{Punching bag interaction. The base model keeps the bag upright when the jab
  lands; ours displaces the bag on impact.}
  \label{fig:qual-bag-06}
\end{figure*}

\begin{figure*}[tp]
  \centering
  \qualgrid{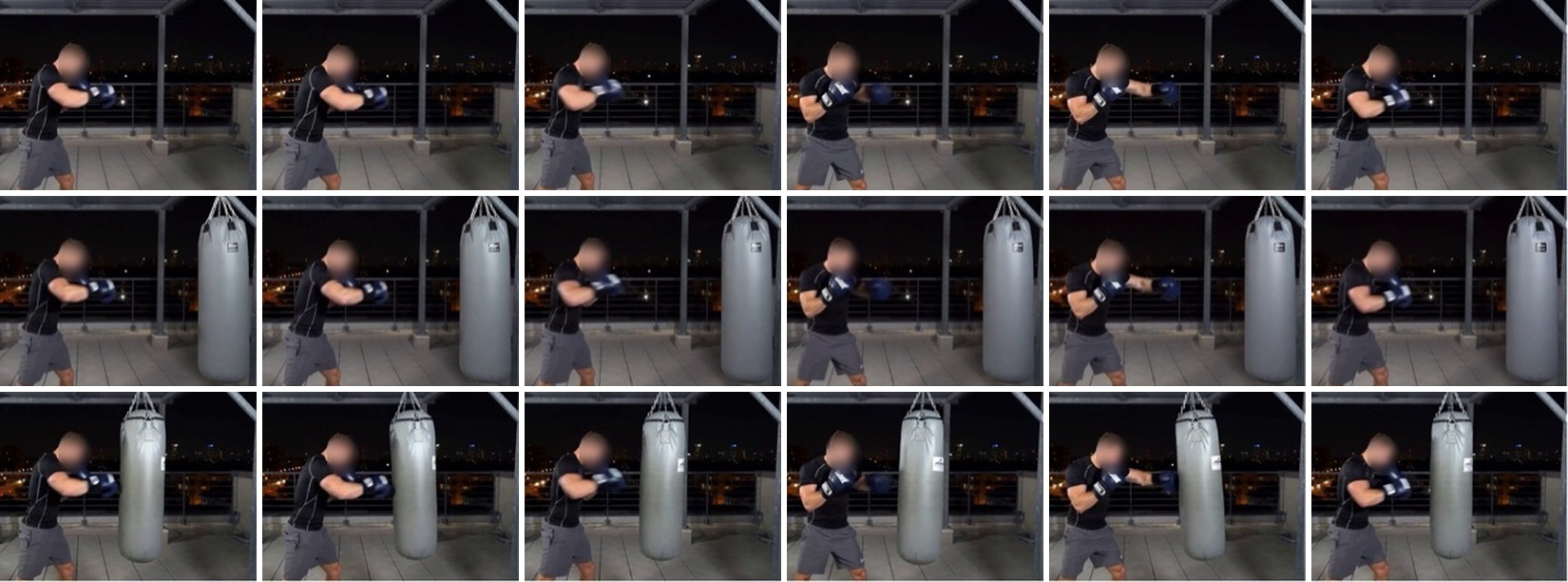}{0.0, 0.8, 1.7, 2.5, 3.3, 4.2}
  \caption{Punching bag interaction. The base model hangs the bag at the right edge of the
  frame, beyond the boxer's reach; ours hangs it at punching distance.}
  \label{fig:qual-bag-07}
\end{figure*}

\begin{figure*}[tp]
  \centering
  \qualgrid{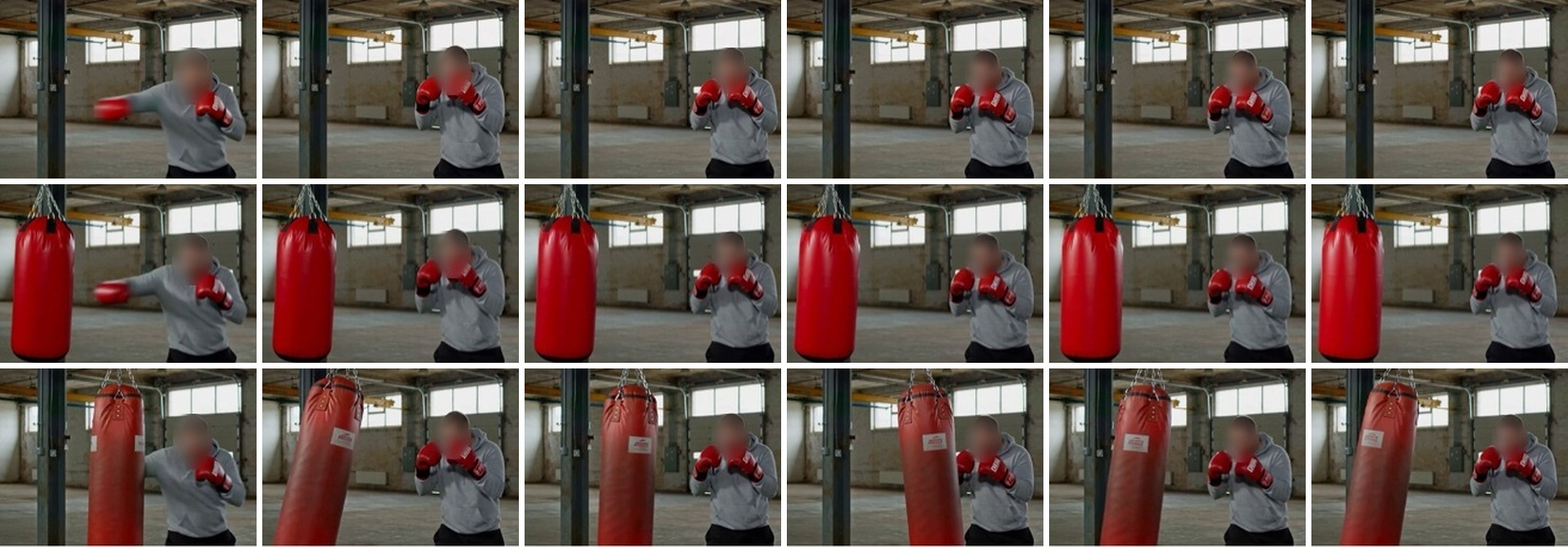}{0.0, 1.0, 2.0, 2.9, 3.9, 4.9}
  \caption{Punching bag interaction. The base model keeps the bag upright throughout the
  combination; in ours, the bag swings after each punch.}
  \label{fig:qual-bag-08}
\end{figure*}

\begin{figure*}[tp]
  \centering
  \qualgrid{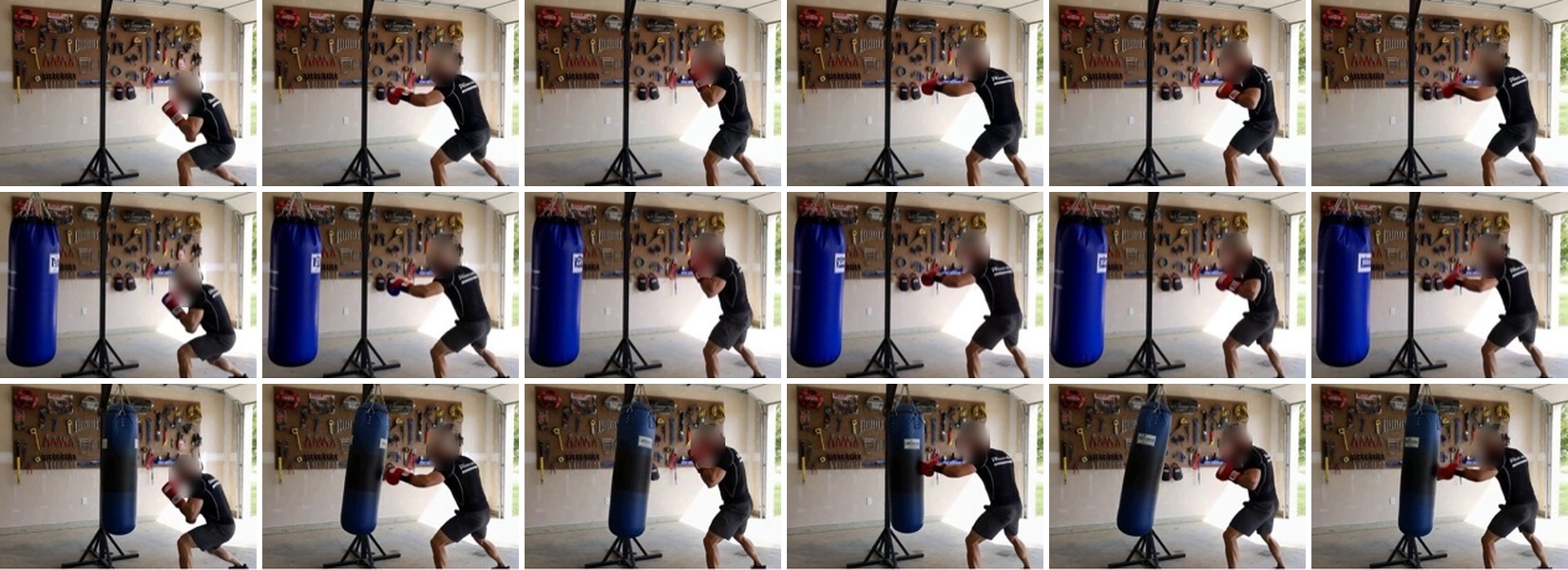}{0.0, 1.0, 2.0, 2.9, 3.9, 4.9}
  \caption{Punching bag interaction. The base model places the bag at the left edge, away
  from the stand and the boxer; ours hangs it from the stand, where the
  punches land and set it swinging.}
  \label{fig:qual-bag-09}
\end{figure*}

\begin{figure*}[tp]
  \centering
  \qualgrid{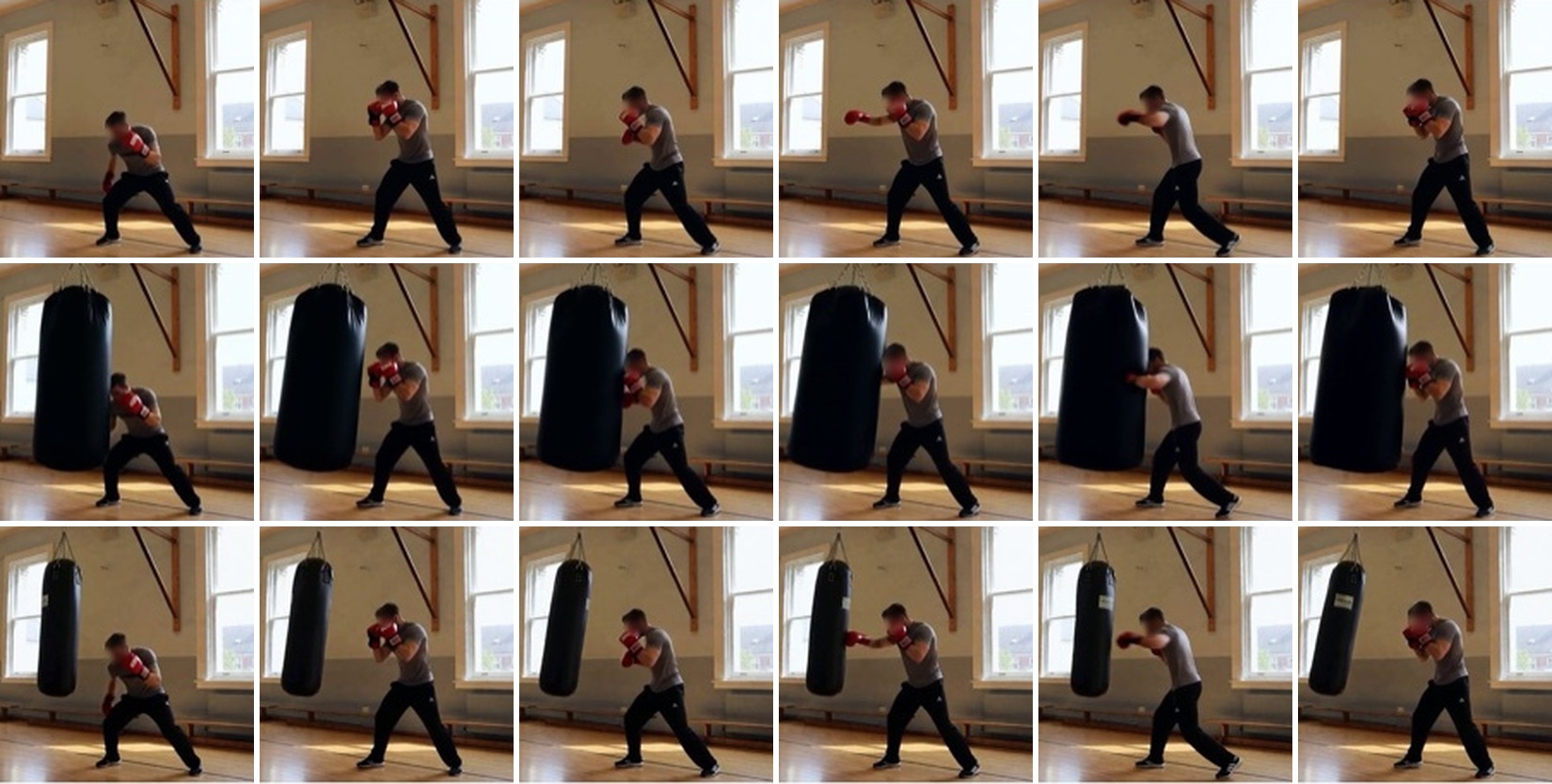}{0.0, 0.8, 1.5, 2.2, 2.9, 3.7}
  \caption{Punching bag interaction. The base model renders an oversized bag that overlaps
  the boxer; ours renders a smaller bag at punching distance that swings
  when struck.}
  \label{fig:qual-bag-10}
\end{figure*}

\begin{figure*}[tp]
  \centering
  \qualgrid{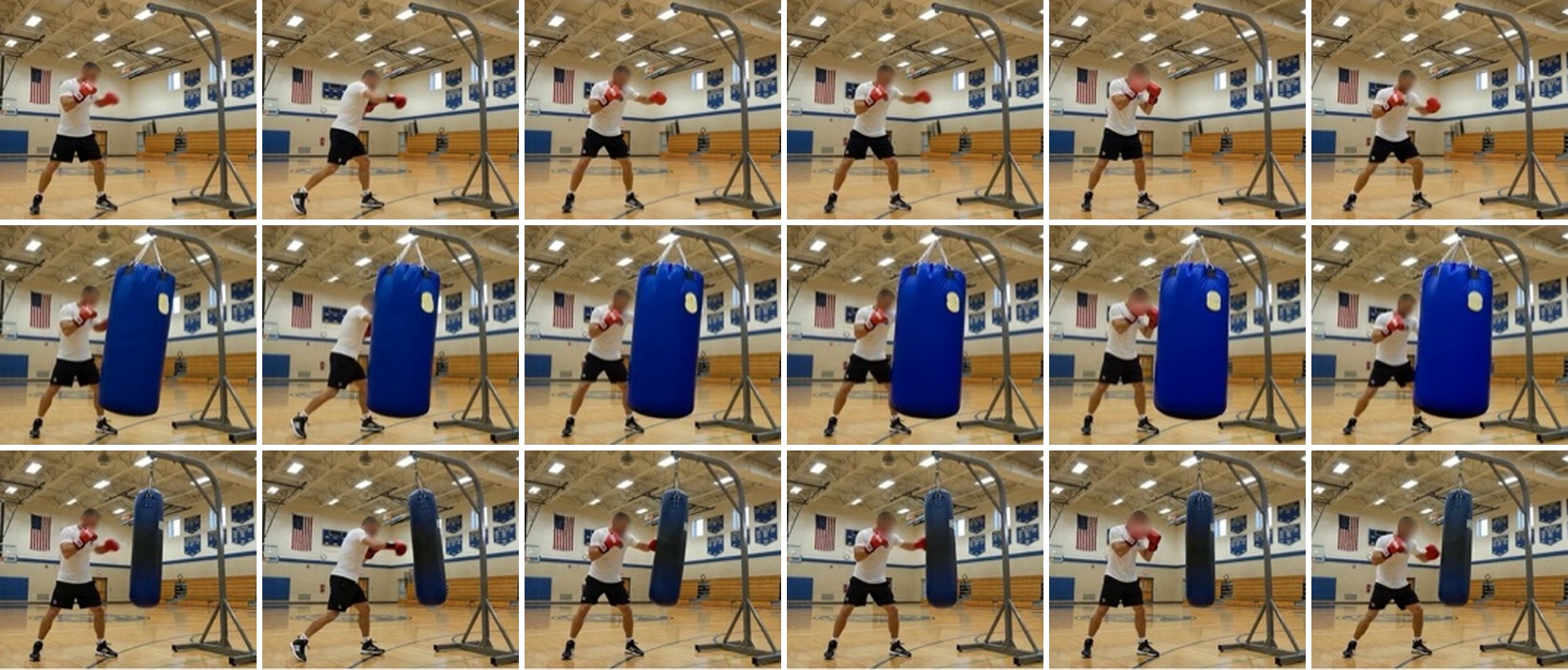}{0.0, 1.0, 2.0, 2.9, 3.9, 4.9}
  \caption{Punching bag interaction. The base model renders an oversized bag that stays
  rigid; ours renders a slimmer bag on the stand that swings after the
  punches.}
  \label{fig:qual-bag-11}
\end{figure*}

\begin{figure*}[tp]
  \centering
  \qualgrid{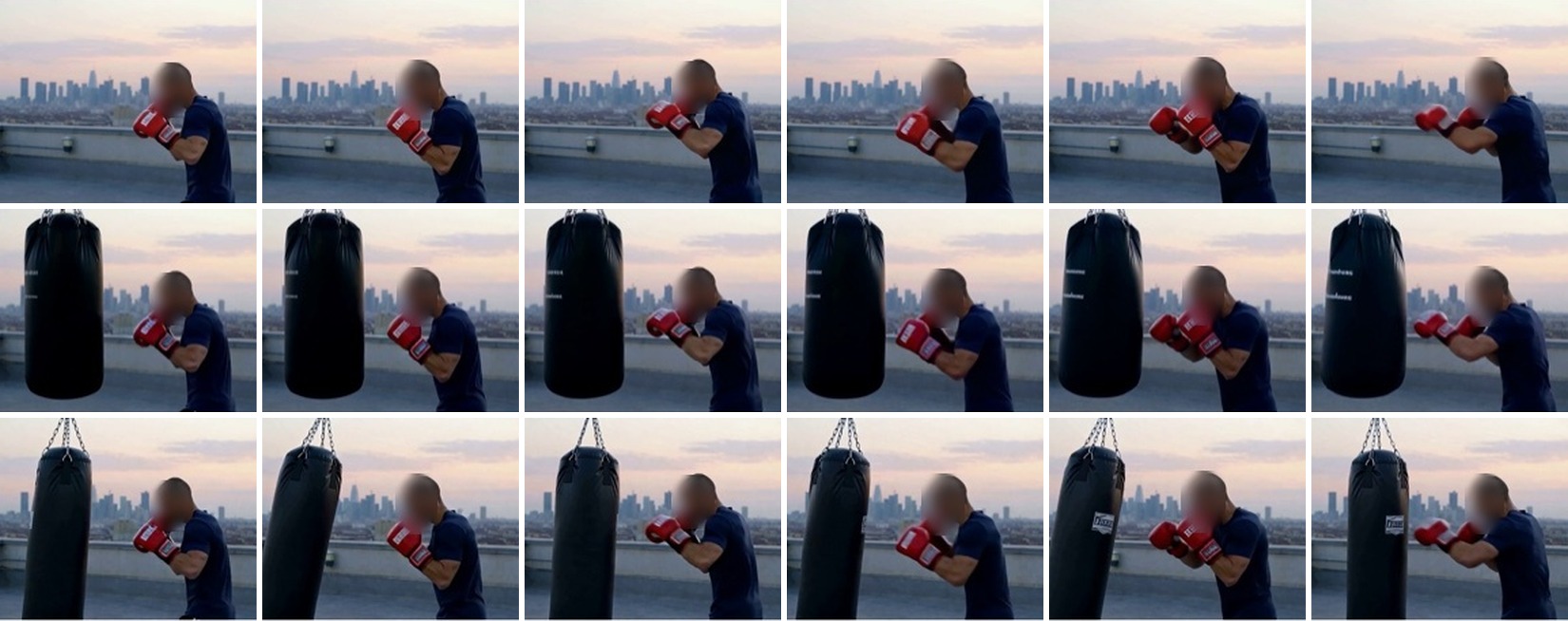}{0.0, 1.0, 2.0, 2.9, 3.9, 4.9}
  \caption{Punching bag interaction. The base model keeps the bag still as the punches
  land; in ours, it swings back on impact.}
  \label{fig:qual-bag-12}
\end{figure*}

\begin{figure*}[tp]
  \centering
  \qualgrid{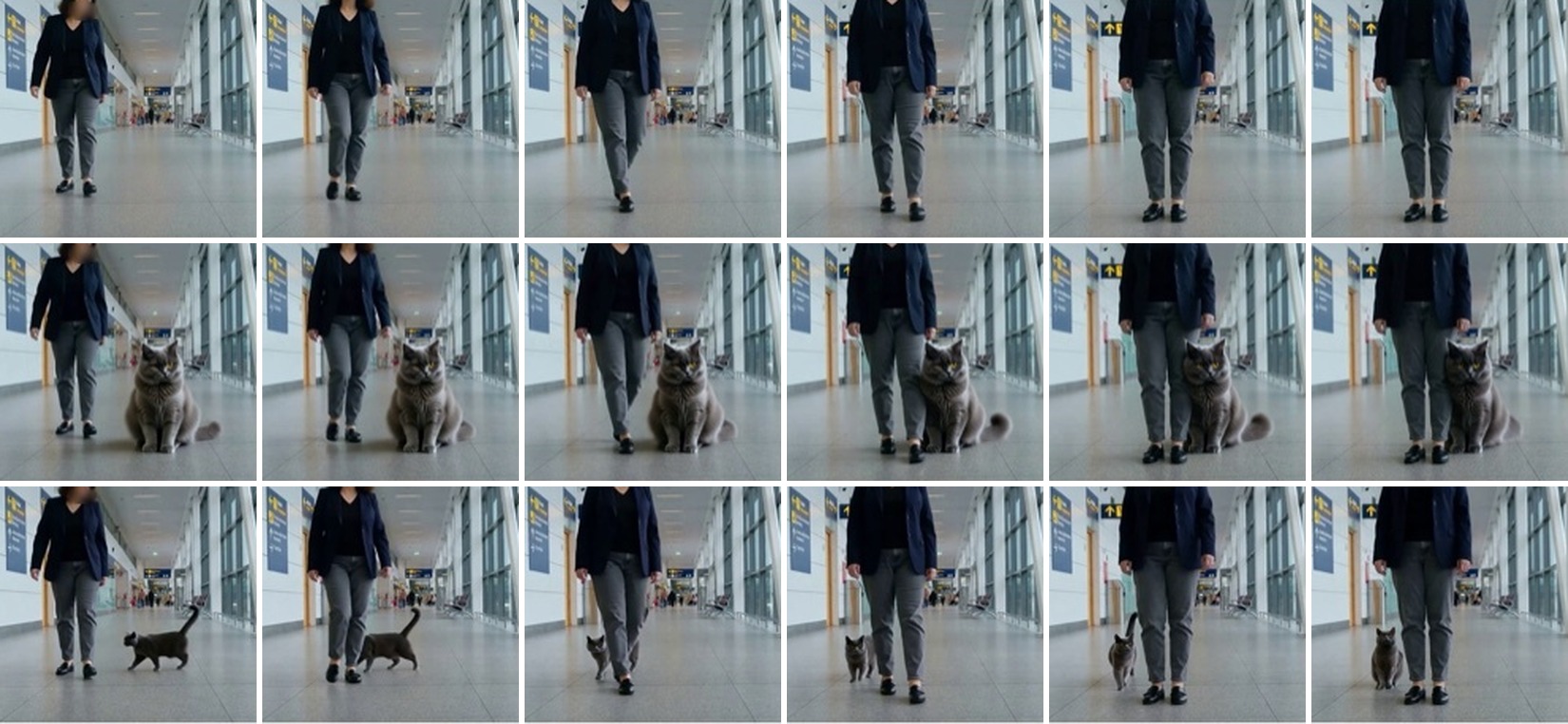}{0.0, 0.5, 1.1, 1.6, 2.1, 2.7}
  \caption{Cat following. The base model renders an oversized cat that sits in
  place; ours renders a cat at a plausible scale that walks alongside the
  woman's feet.}
  \label{fig:qual-cat-01}
\end{figure*}

\begin{figure*}[tp]
  \centering
  \qualgrid{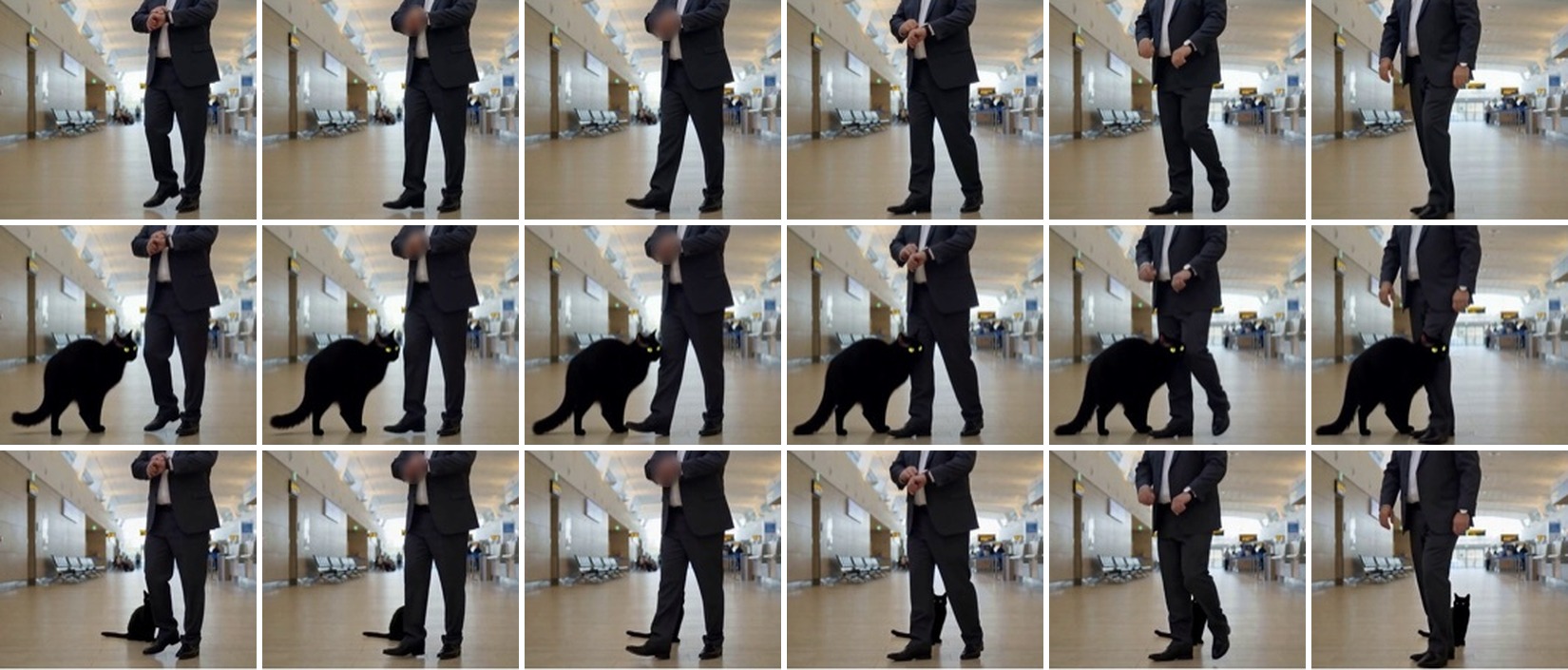}{0.0, 0.4, 0.8, 1.2, 1.5, 1.9}
  \caption{Cat following. The base model renders an oversized cat
  beside the man's legs; ours renders a small cat that stays at his
  feet as he walks.}
  \label{fig:qual-cat-02}
\end{figure*}

\begin{figure*}[tp]
  \centering
  \qualgrid{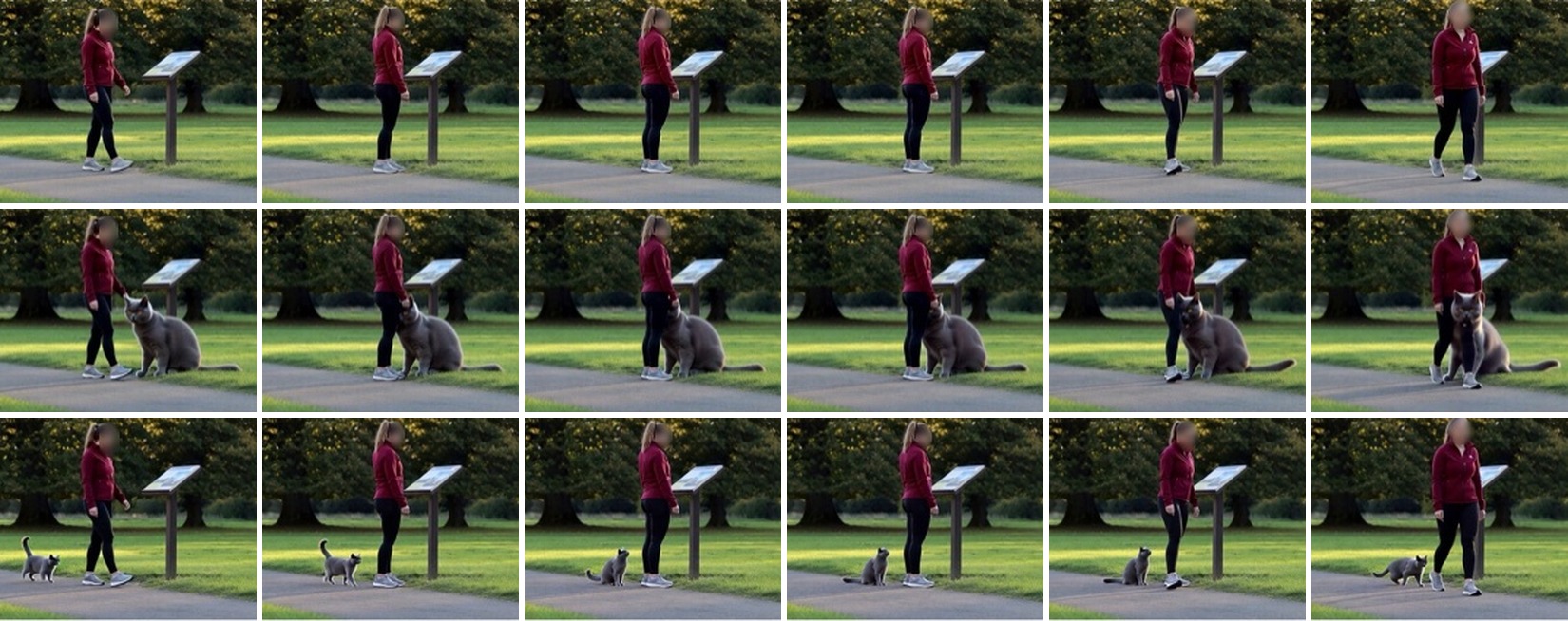}{0.0, 1.0, 2.0, 2.9, 3.9, 4.9}
  \caption{Cat following. The base model renders a cat about as tall as the
  woman's hip that sits still; ours renders a small cat that walks up to her
  and stays beside her.}
  \label{fig:qual-cat-03}
\end{figure*}

\begin{figure*}[tp]
  \centering
  \qualgrid{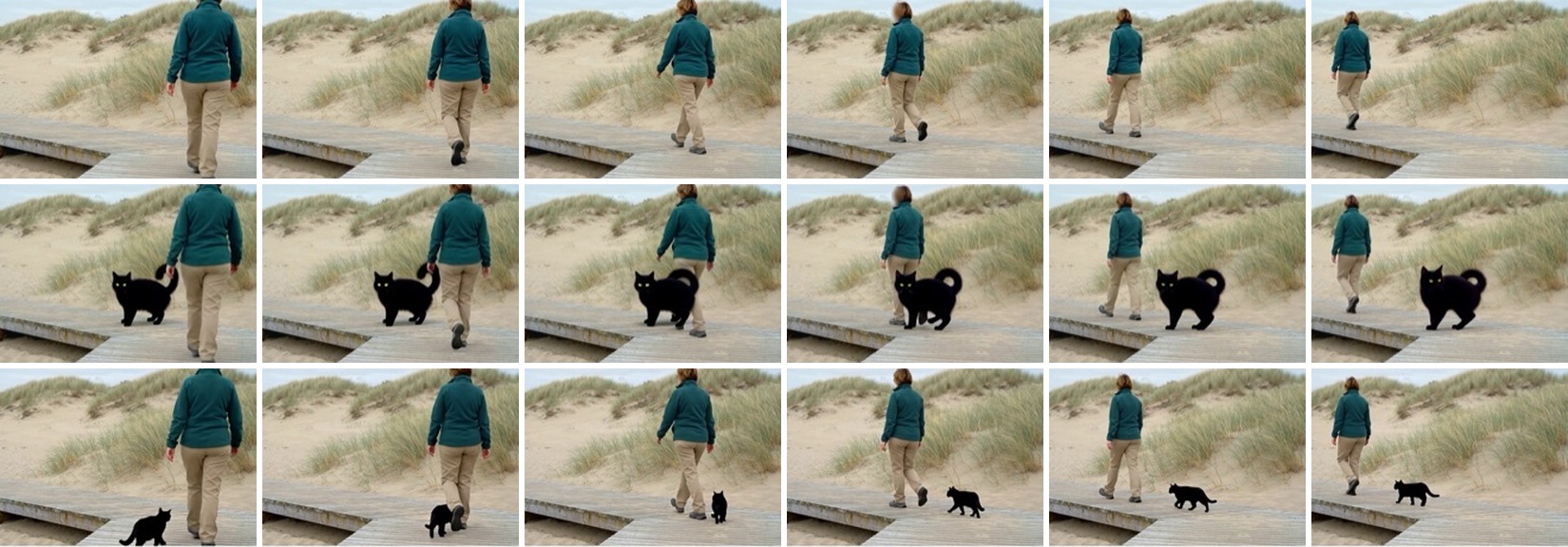}{0.0, 1.0, 2.0, 2.9, 3.9, 4.9}
  \caption{Cat following. The base model renders an oversized cat that stays in
  the foreground as the woman walks away; ours renders a cat that follows
  her along the boardwalk.}
  \label{fig:qual-cat-04}
\end{figure*}

\begin{figure*}[tp]
  \centering
  \qualgrid{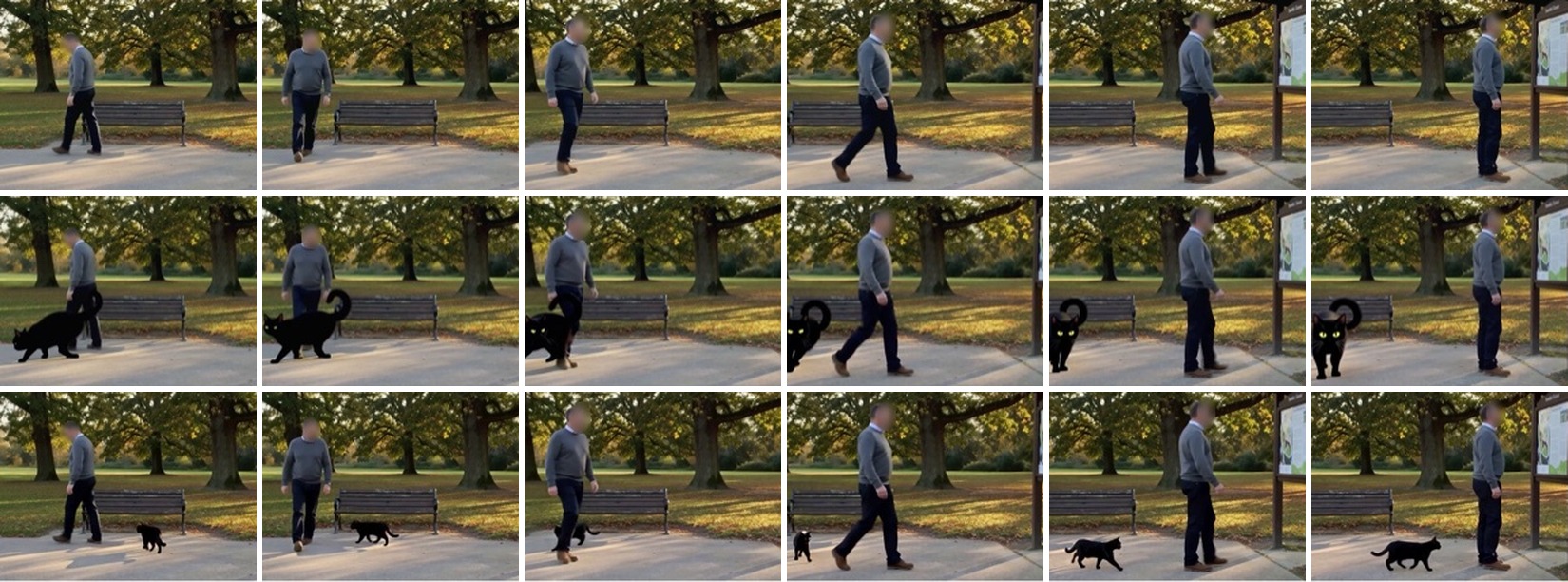}{0.0, 1.0, 2.0, 2.9, 3.9, 4.9}
  \caption{Cat following. The base model renders an oversized cat that stays
  near the bench while the man walks to the sign; ours renders a cat that
  follows him to the sign.}
  \label{fig:qual-cat-05}
\end{figure*}

\begin{figure*}[tp]
  \centering
  \qualgrid{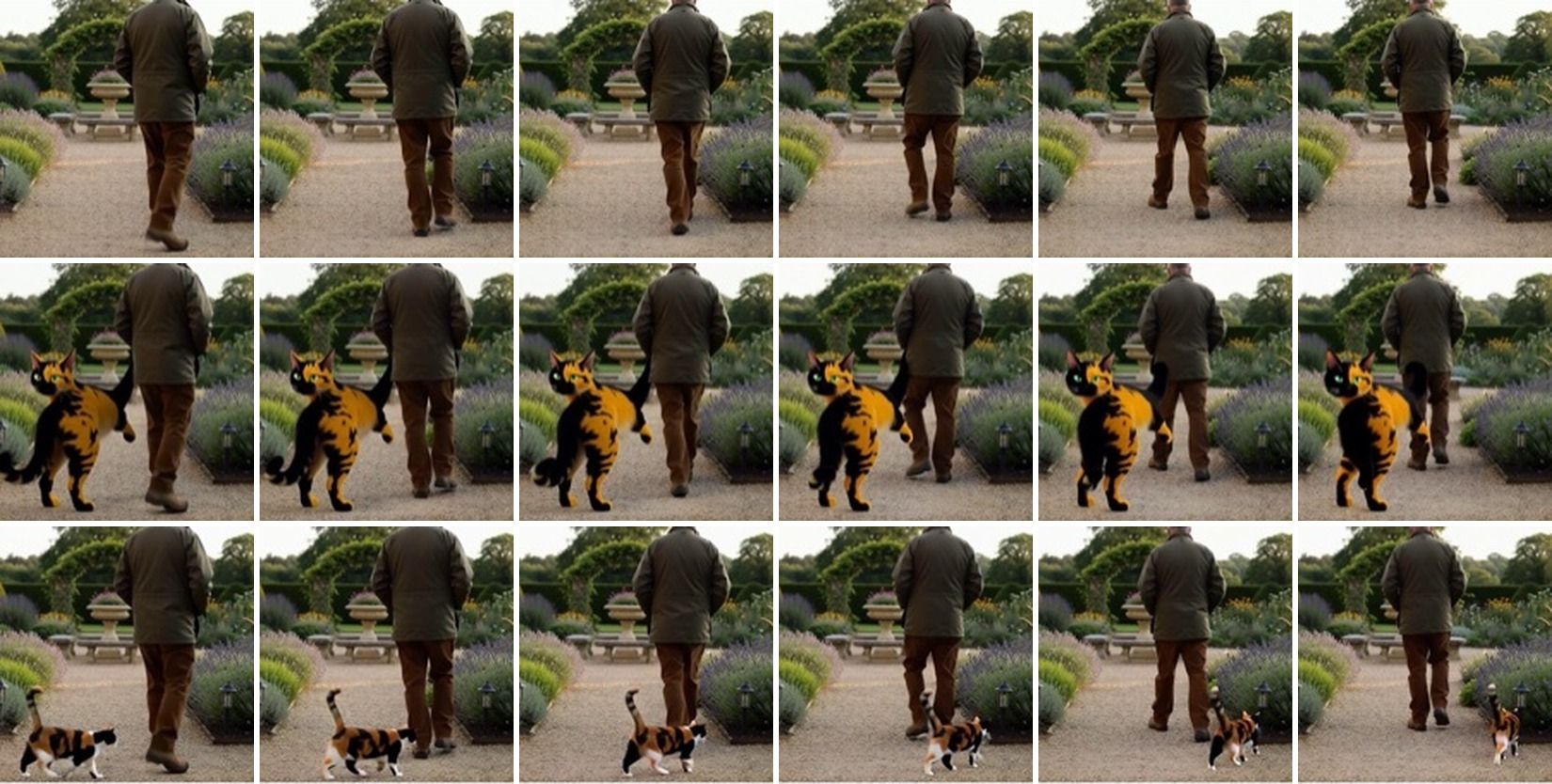}{0.0, 0.4, 0.8, 1.2, 1.5, 1.9}
  \caption{Cat following. The base model renders an oversized cat that stands on
  its hind legs and does not walk; ours renders a cat that walks behind
  the man along the path.}
  \label{fig:qual-cat-06}
\end{figure*}

\begin{figure*}[tp]
  \centering
  \qualgrid{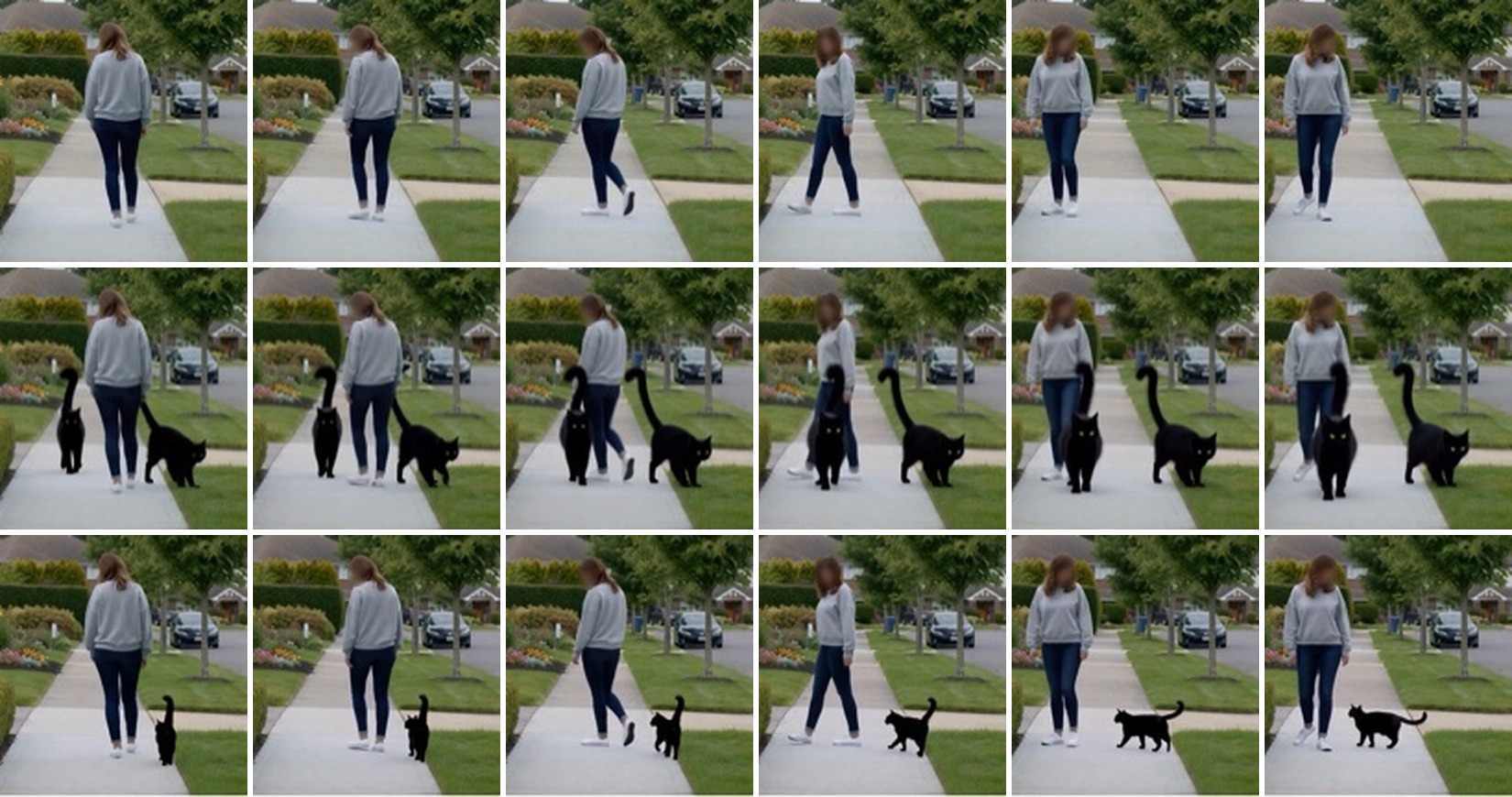}{0.0, 0.6, 1.2, 1.8, 2.4, 3.0}
  \caption{Cat following. The base model renders two cats; ours renders a single
  cat that walks beside the woman along the path.}
  \label{fig:qual-cat-07}
\end{figure*}

\begin{figure*}[tp]
  \centering
  \qualgrid{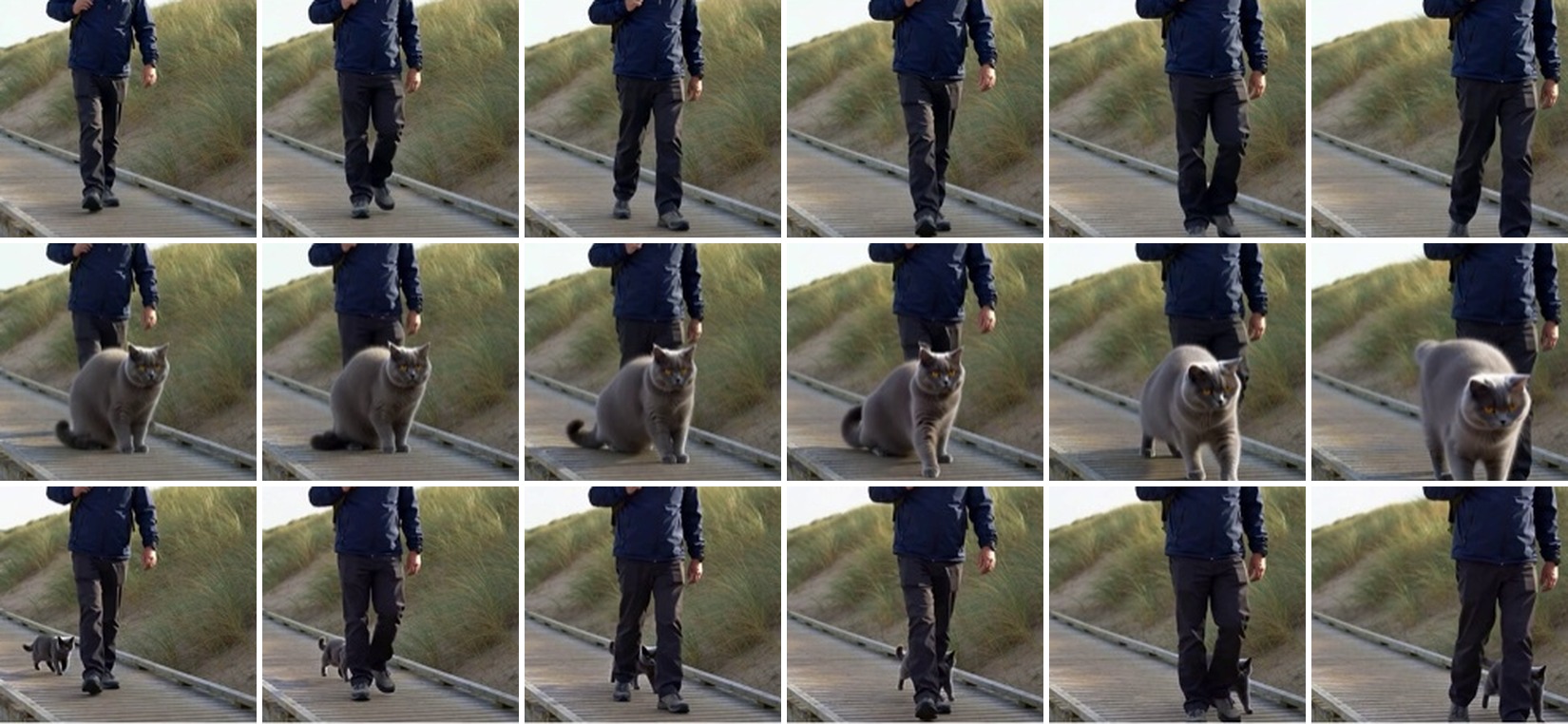}{0.0, 1.0, 2.0, 2.9, 3.9, 4.9}
  \caption{Cat following. The base model renders an oversized cat in the man's
  path; ours renders a small cat that trots at his feet along the
  boardwalk.}
  \label{fig:qual-cat-08}
\end{figure*}

\begin{figure*}[tp]
  \centering
  \qualgrid{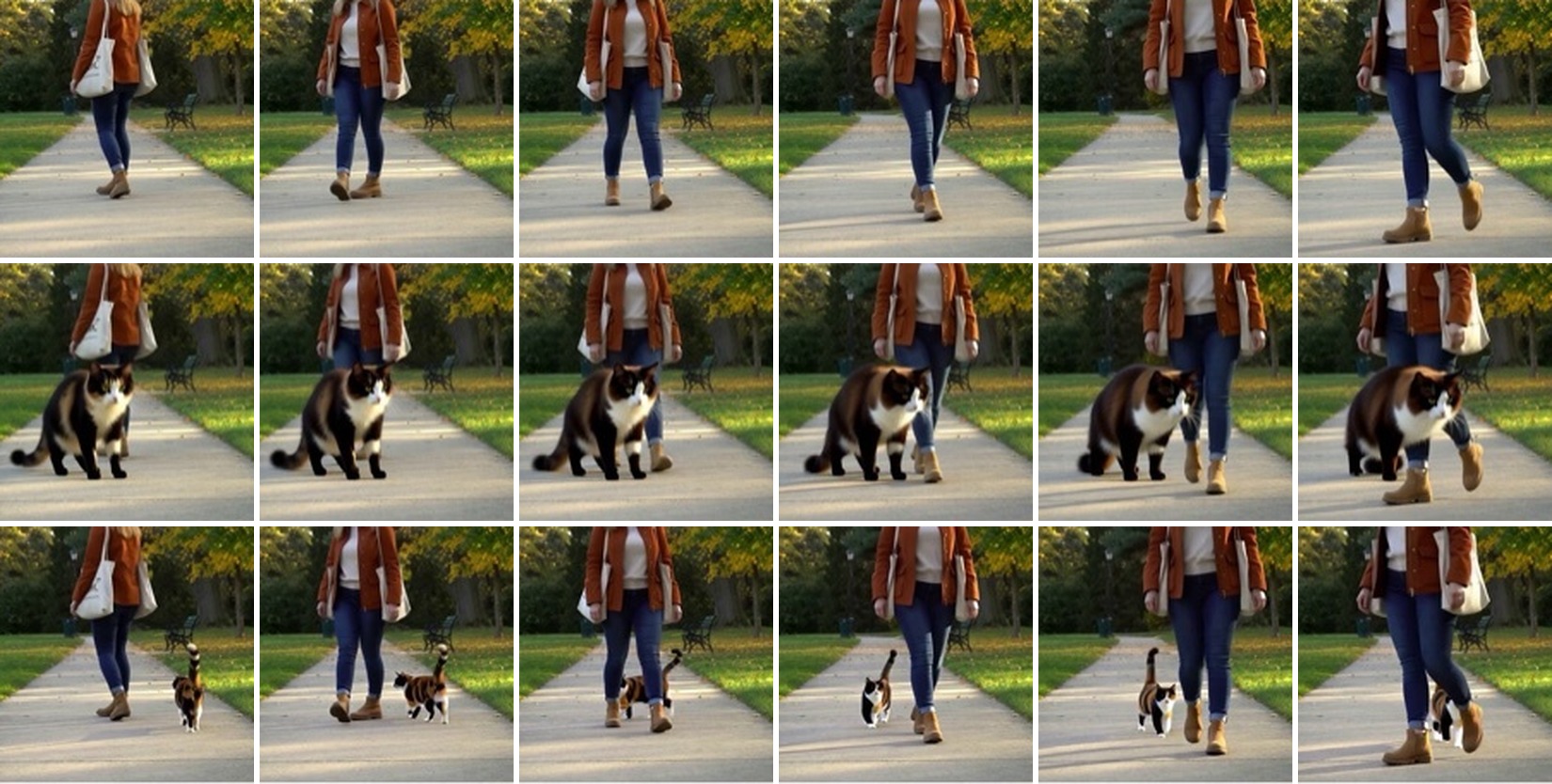}{0.0, 0.9, 1.8, 2.6, 3.5, 4.4}
  \caption{Cat following. The base model renders an oversized cat that covers
  the woman's legs; ours renders a small cat that walks at her side.}
  \label{fig:qual-cat-09}
\end{figure*}

\begin{figure*}[tp]
  \centering
  \qualgrid{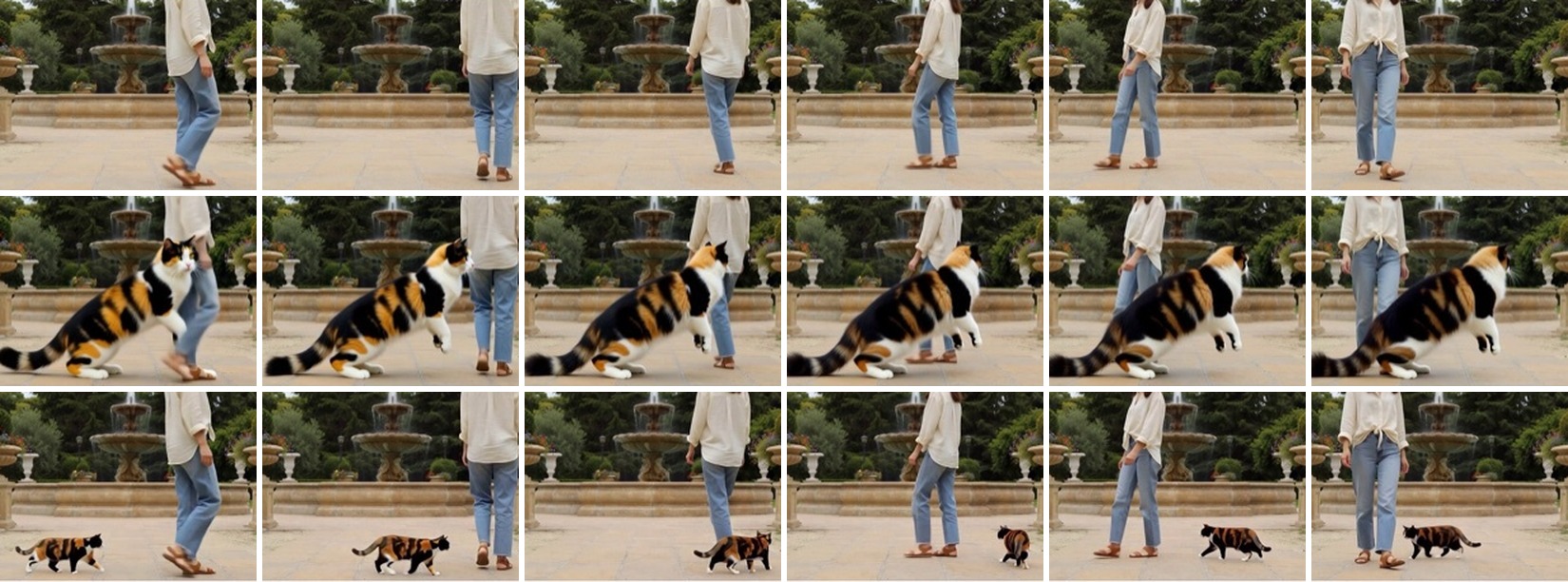}{0.0, 1.0, 2.0, 2.9, 3.9, 4.9}
  \caption{Cat following. The base model renders a distorted cat larger than the
  woman that stretches across the frame; ours renders a realistically sized cat
  that walks along with her.}
  \label{fig:qual-cat-10}
\end{figure*}

\begin{figure*}[tp]
  \centering
  \qualgrid{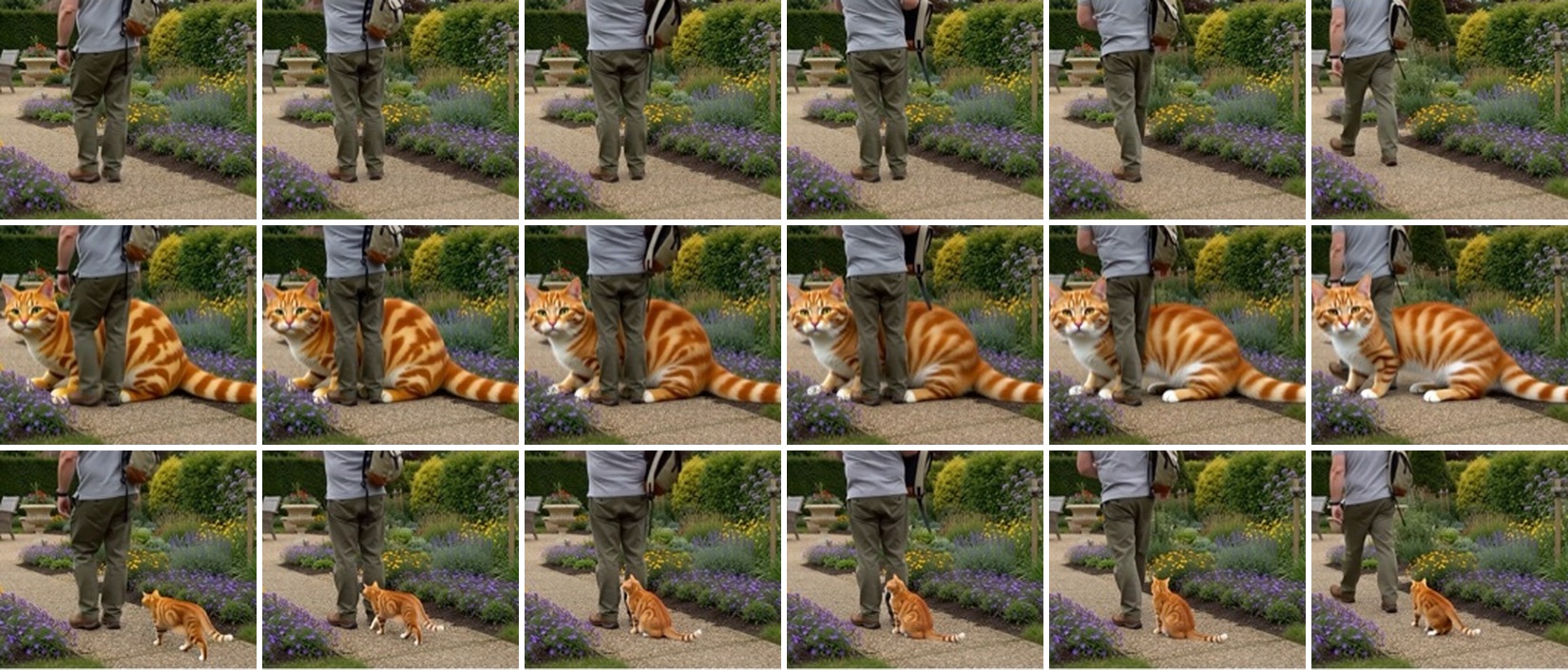}{0.0, 1.0, 2.0, 2.9, 3.9, 4.9}
  \caption{Cat following. The base model renders an oversized cat curled around the
  man's legs; ours renders a small cat that follows him as he walks away.}
  \label{fig:qual-cat-11}
\end{figure*}

\begin{figure*}[tp]
  \centering
  \qualgrid{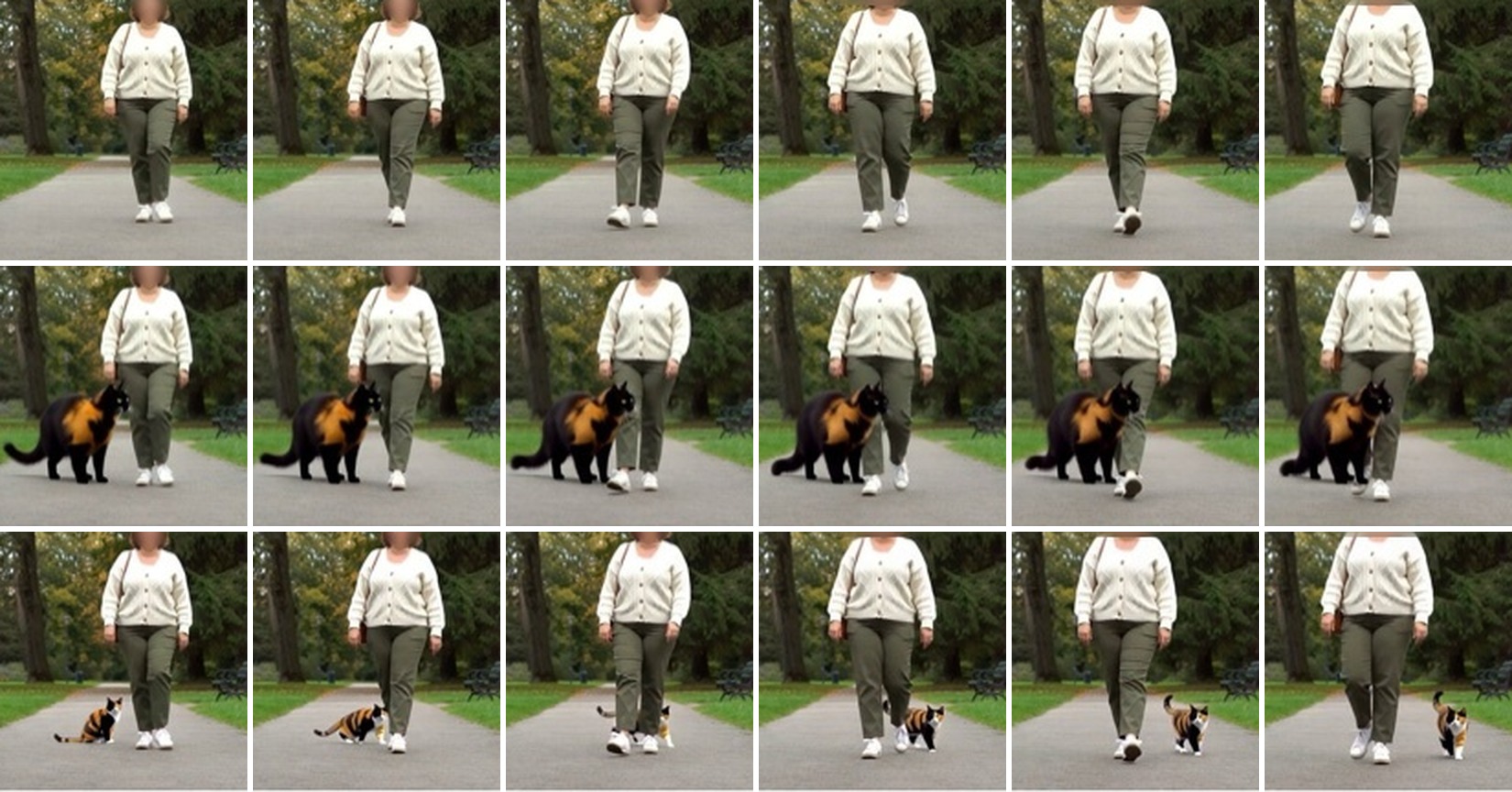}{0.0, 0.5, 1.0, 1.4, 1.9, 2.4}
  \caption{Cat following. The base model renders an oversized cat with patchy
  coloring beside the woman; ours renders a small cat that trots at her
  feet as she approaches.}
  \label{fig:qual-cat-12}
\end{figure*}

\begin{figure*}[tp]
  \centering
  \qualgrid{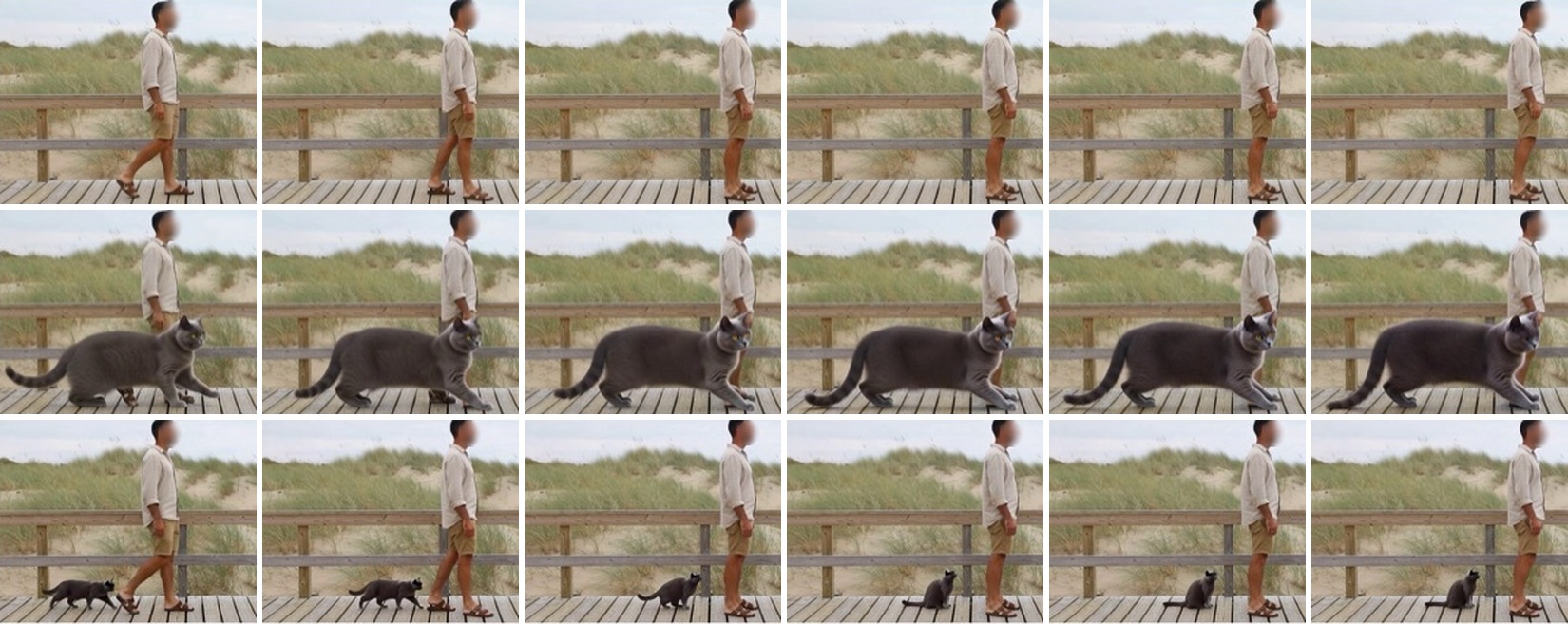}{0.0, 1.0, 2.0, 2.9, 3.9, 4.9}
  \caption{Cat following. The base model renders a cat nearly as long as the man
  is tall; ours renders a cat that walks with him and sits when he stops.}
  \label{fig:qual-cat-13}
\end{figure*}

\begin{figure*}[tp]
  \centering
  \qualgrid{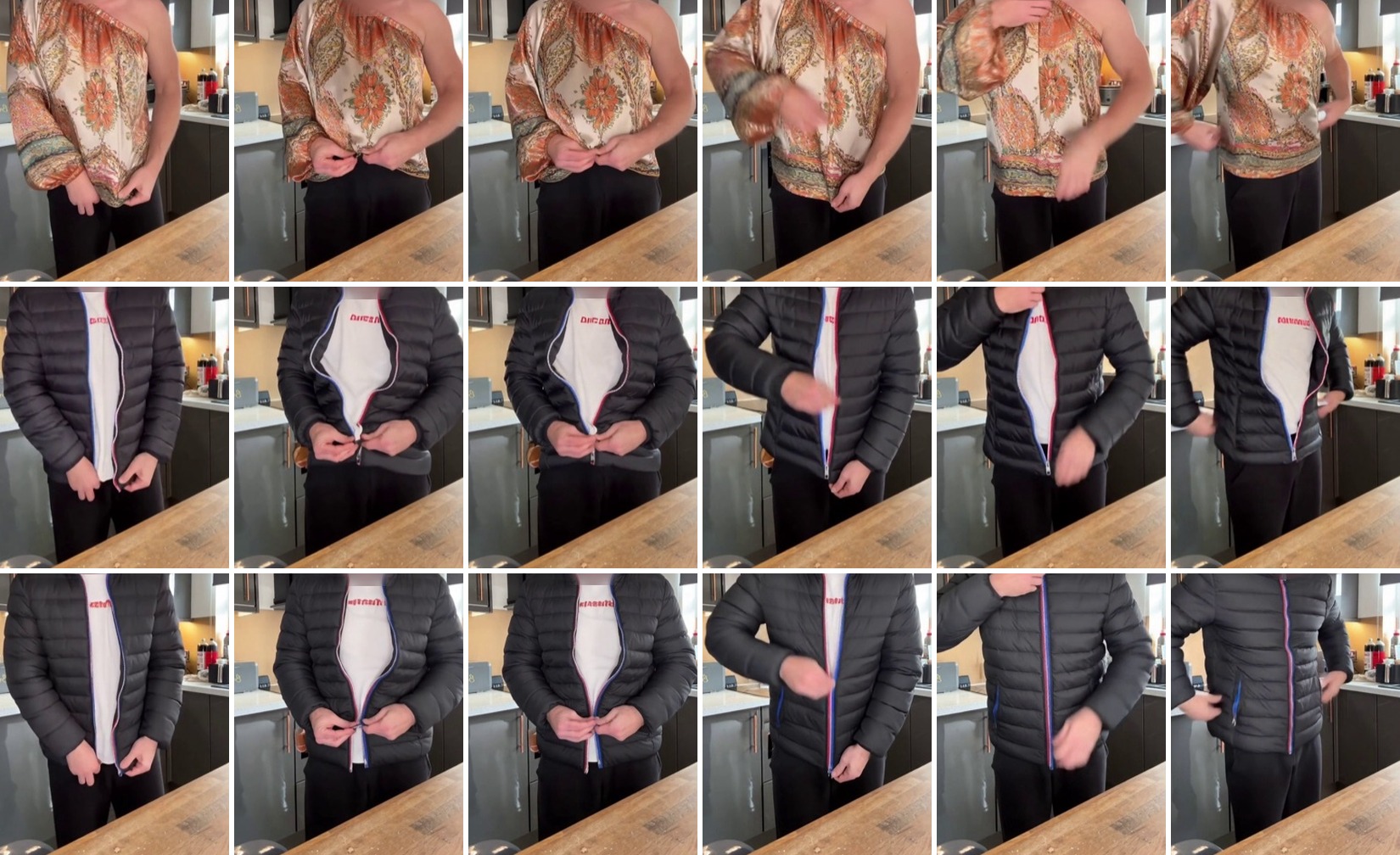}{0.0, 0.8, 1.6, 2.4, 3.2, 4.0}
  \caption{Garment zipping. The base model closes the jacket partway and reopens it
  in later frames; ours closes it progressively with the hand and keeps it
  closed.}
  \label{fig:qual-zip-01}
\end{figure*}

\begin{figure*}[tp]
  \centering
  \qualgrid{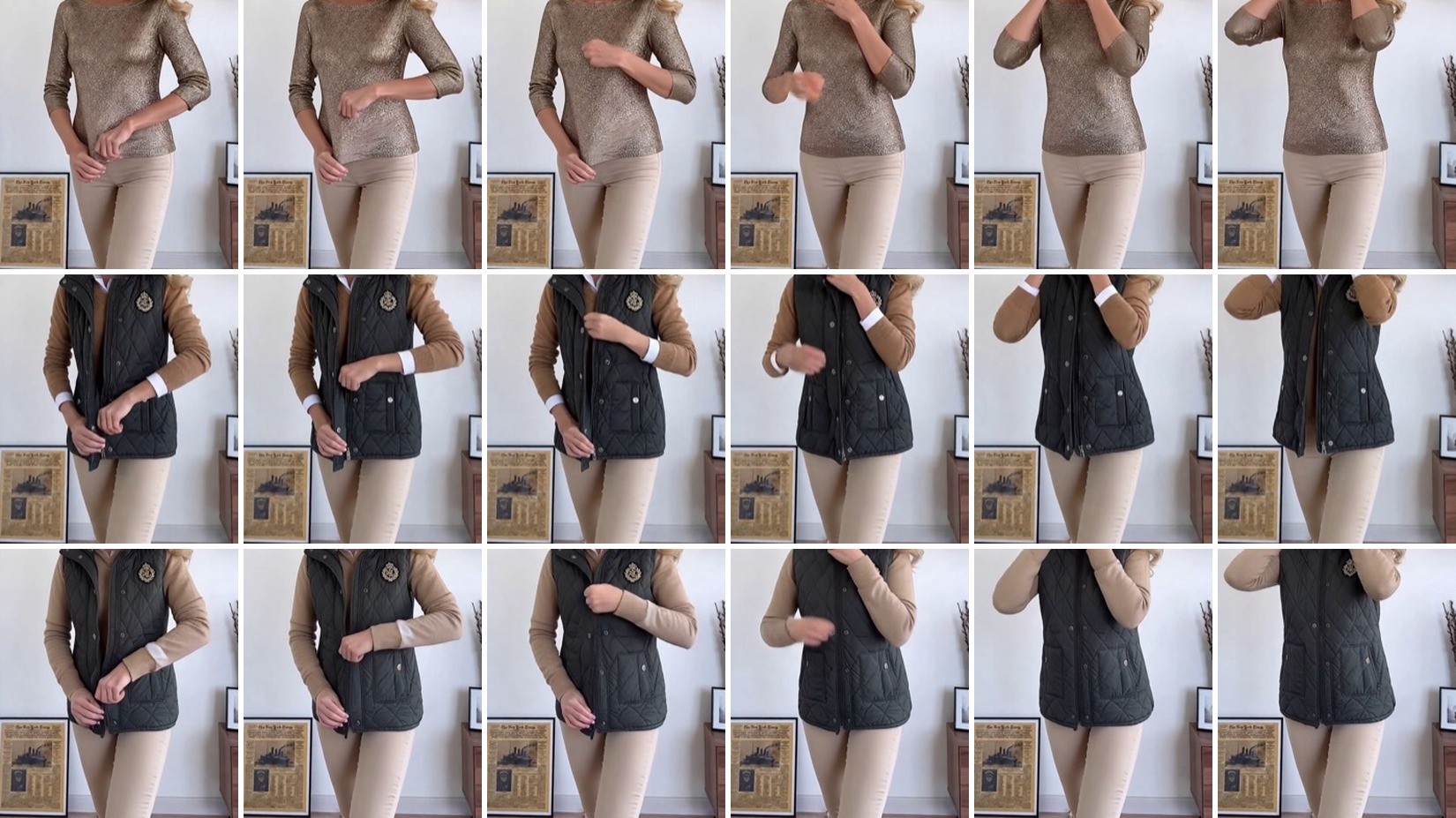}{0.0, 0.4, 0.7, 1.1, 1.4, 1.8}
  \caption{Garment zipping. The base model leaves the vest open at the neck as the
  hands reach the collar; in ours, the vest zips up to the collar.}
  \label{fig:qual-zip-02}
\end{figure*}

\begin{figure*}[tp]
  \centering
  \qualgrid{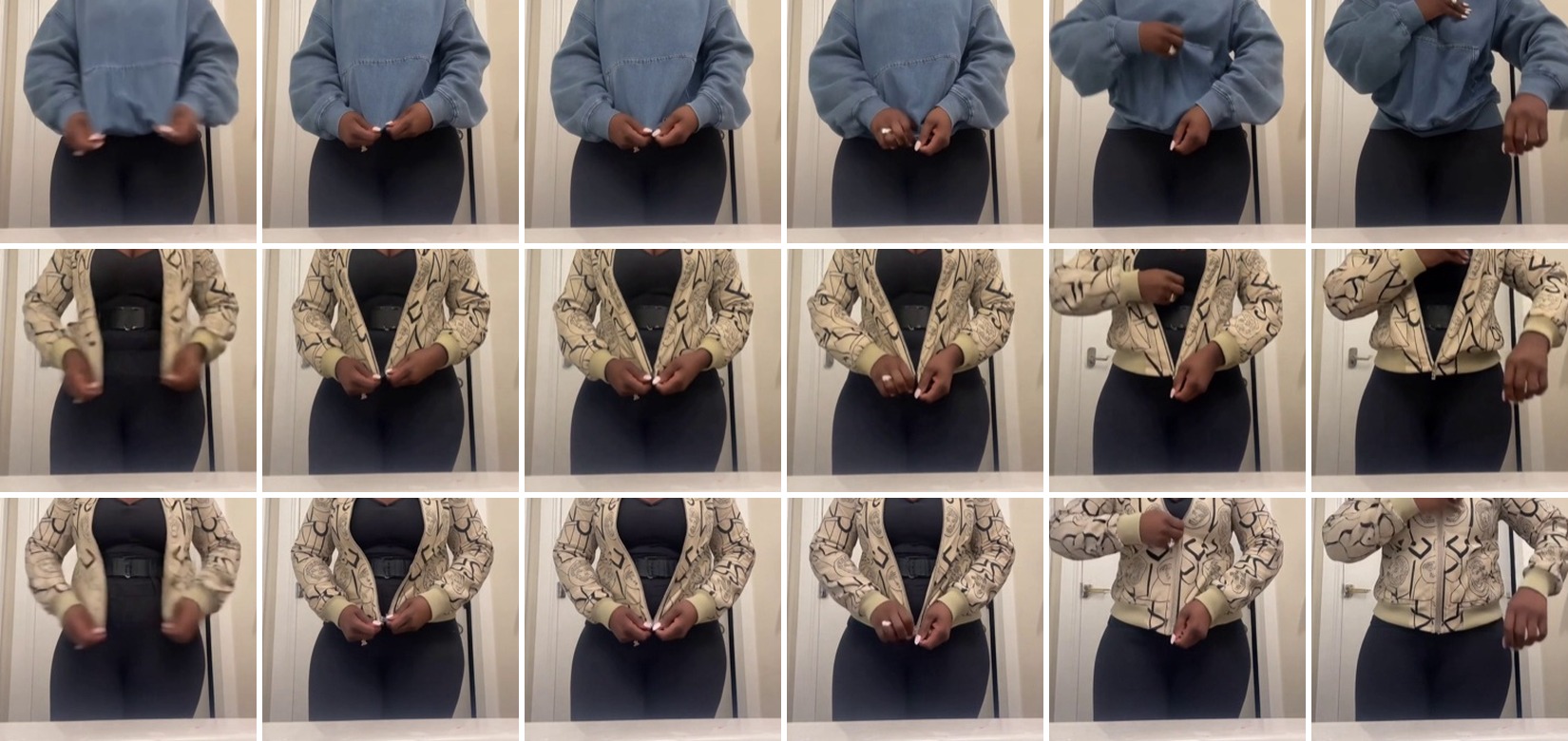}{0.0, 0.8, 1.6, 2.4, 3.2, 4.0}
  \caption{Garment zipping. The base model keeps the jacket open over the top
  throughout; ours closes the jacket once the hand pulls the zipper up.}
  \label{fig:qual-zip-03}
\end{figure*}

\begin{figure*}[tp]
  \centering
  \qualgrid{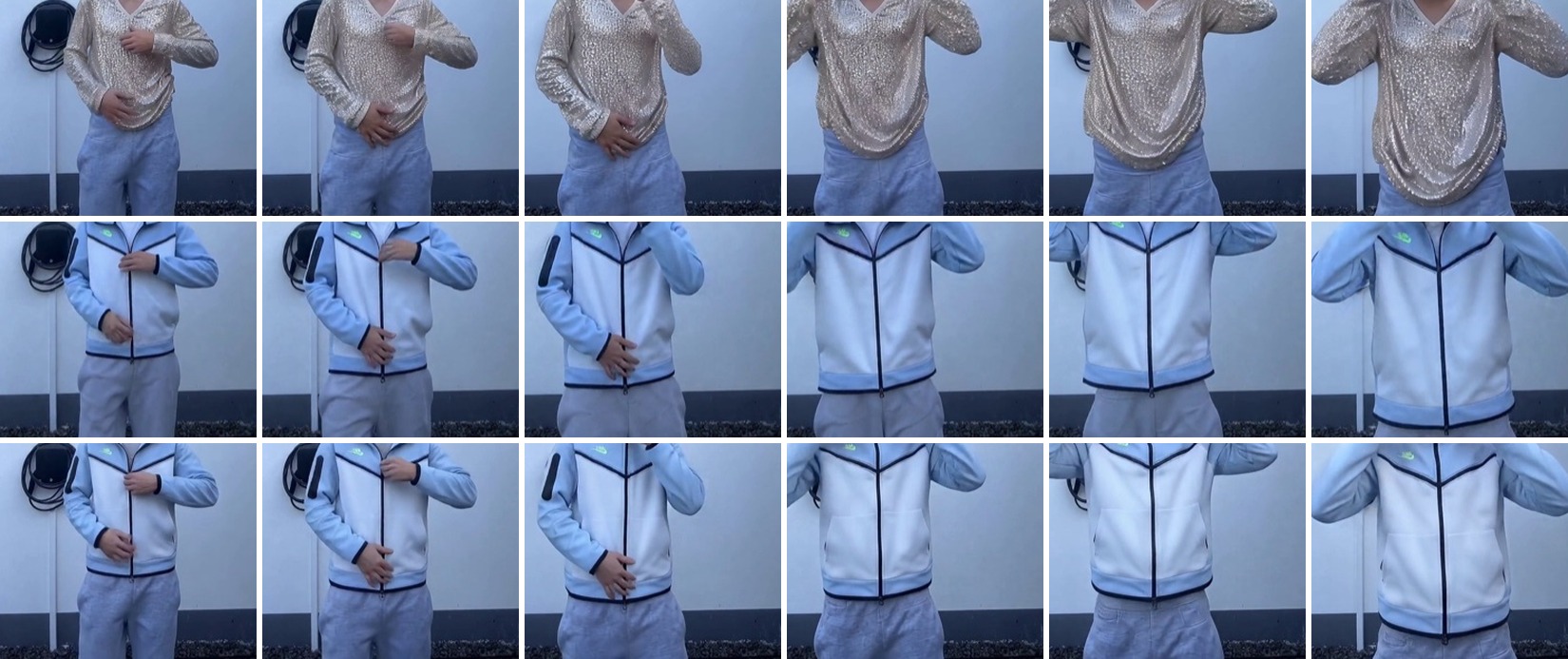}{0.0, 0.4, 0.7, 1.1, 1.4, 1.8}
  \caption{Garment zipping. The base model leaves the collar open as the hands reach
  the chin; in ours, the jacket zips up through the collar.}
  \label{fig:qual-zip-04}
\end{figure*}

\begin{figure*}[tp]
  \centering
  \qualgrid{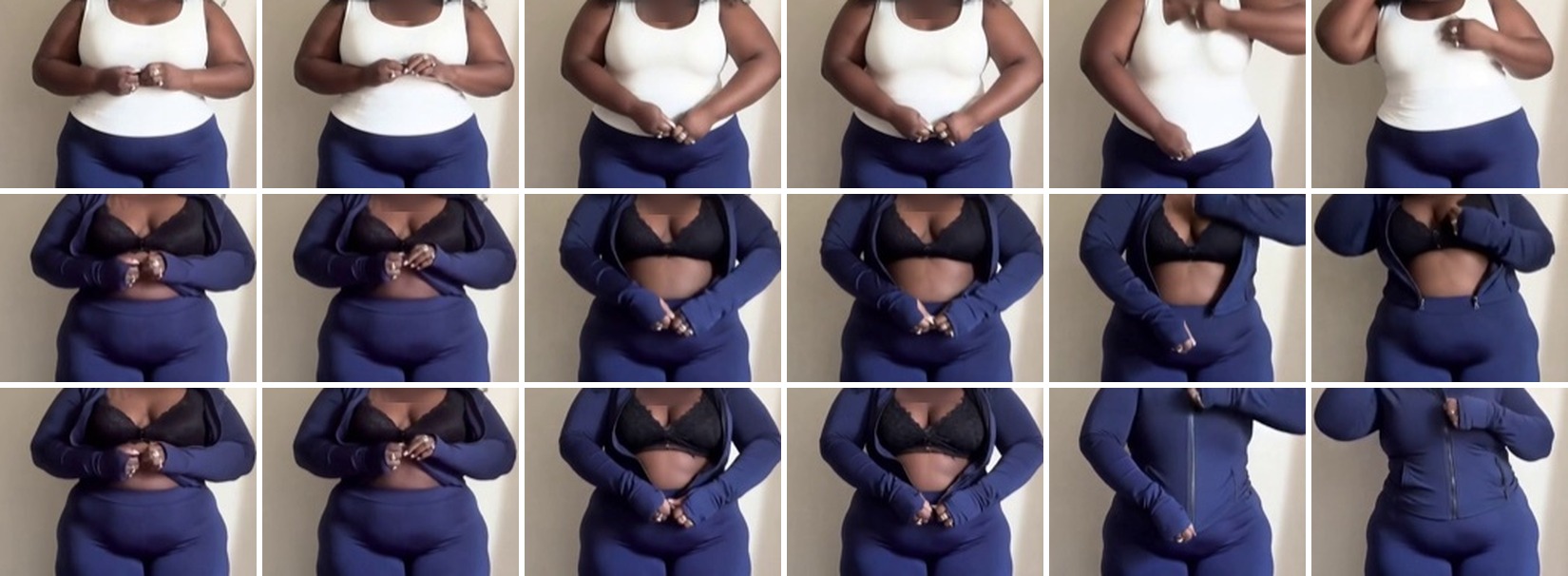}{0.0, 0.8, 1.6, 2.4, 3.2, 4.0}
  \caption{Garment zipping. The base model keeps the jacket open; ours closes it following the zipping motion.}
  \label{fig:qual-zip-05}
\end{figure*}

\begin{figure*}[tp]
  \centering
  \qualgrid{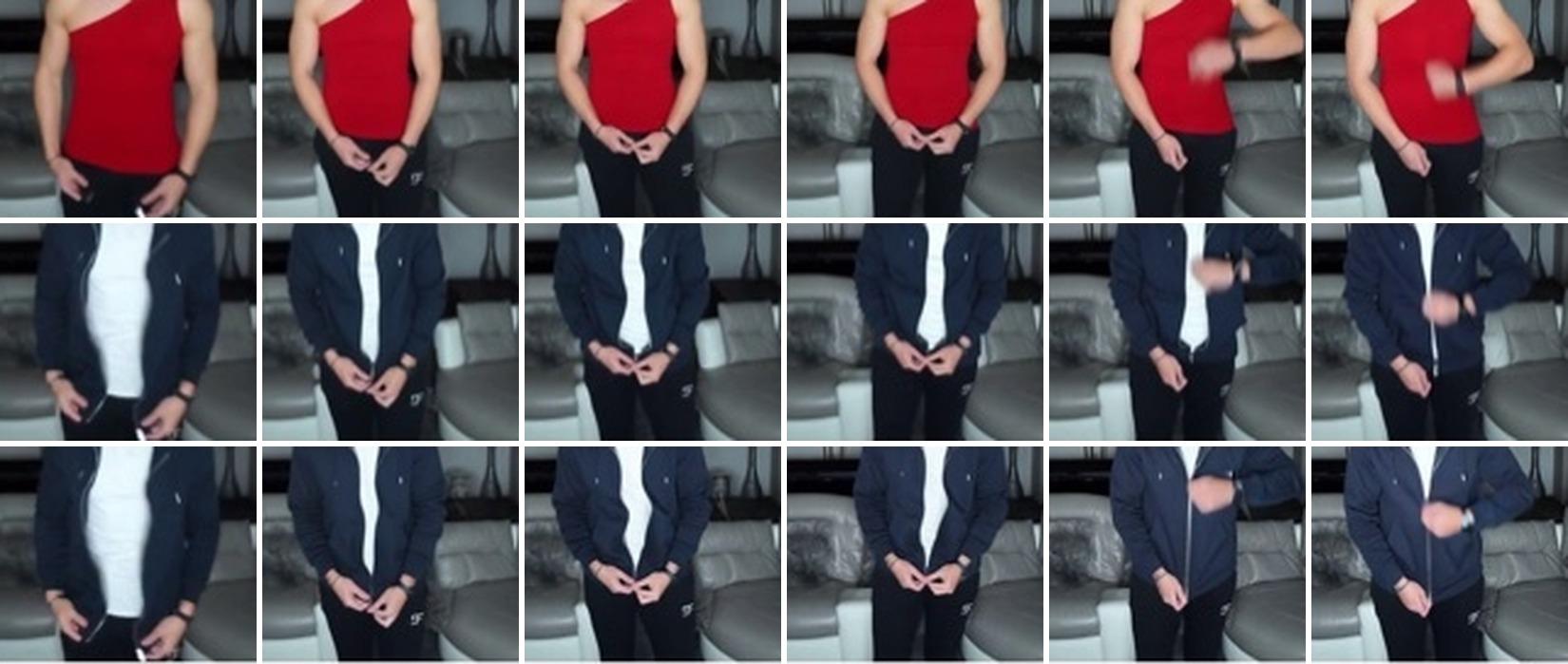}{0.0, 0.8, 1.6, 2.4, 3.2, 4.0}
  \caption{Garment zipping. The base model keeps the jacket open over the white
  shirt; ours closes it as the hand moves up.}
  \label{fig:qual-zip-06}
\end{figure*}

\begin{figure*}[tp]
  \centering
  \qualgrid{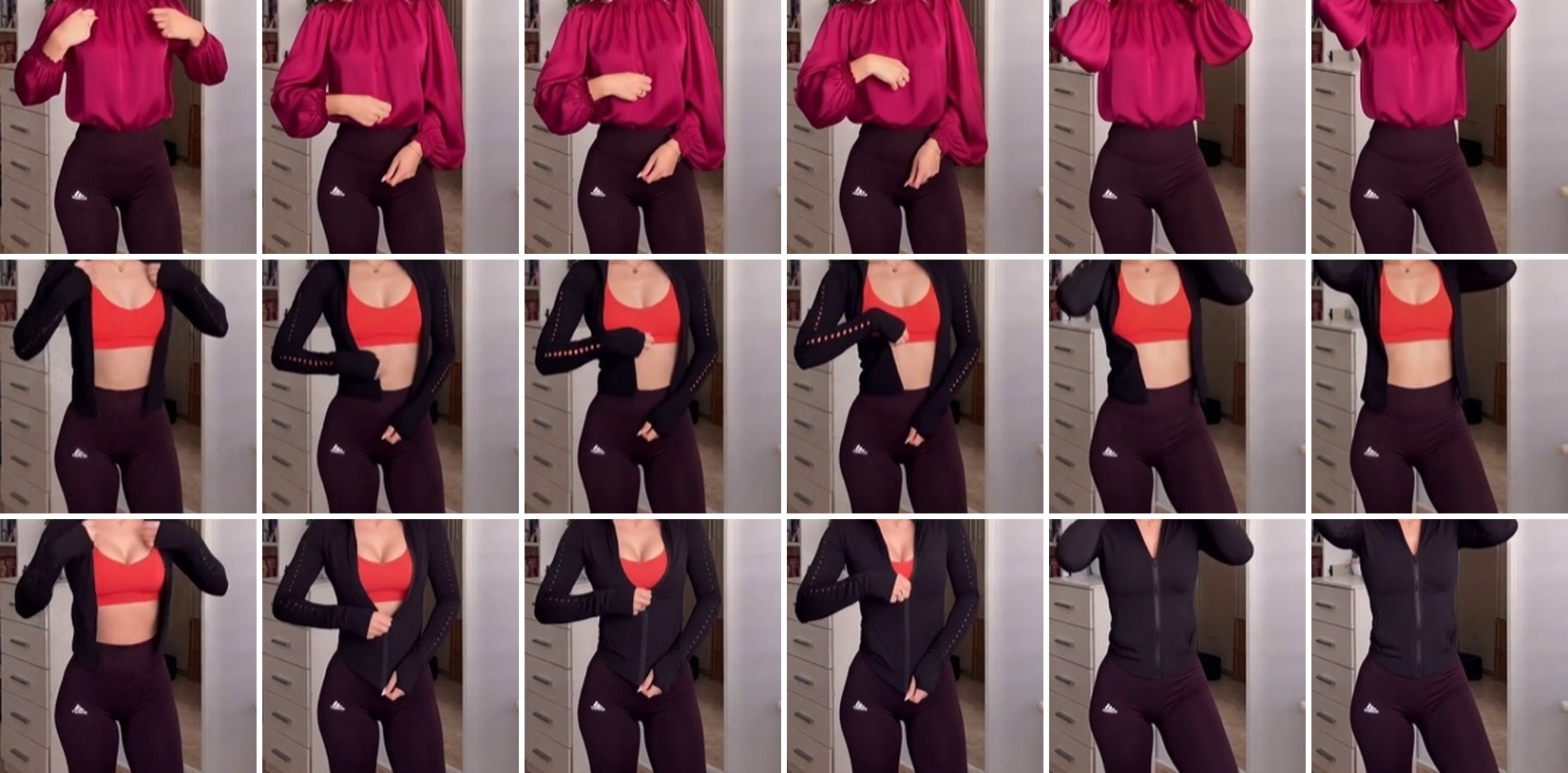}{0.0, 0.4, 0.7, 1.1, 1.4, 1.8}
  \caption{Garment zipping. The base model keeps the jacket open; ours closes it progressively and reaches the chest.}
  \label{fig:qual-zip-07}
\end{figure*}

\begin{figure*}[tp]
  \centering
  \qualgrid{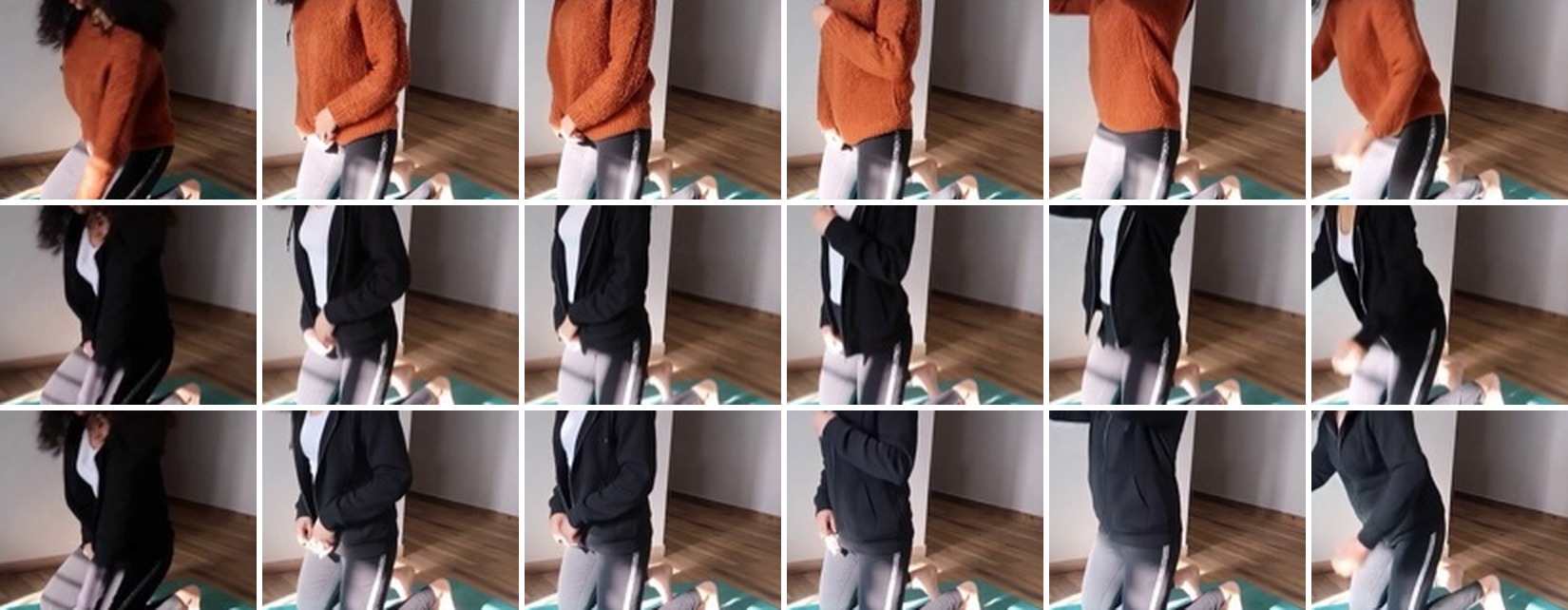}{0.0, 0.8, 1.6, 2.4, 3.2, 4.0}
  \caption{Garment zipping. The base model keeps the white top exposed throughout;
  ours closes the jacket as the hand moves up.}
  \label{fig:qual-zip-08}
\end{figure*}

\begin{figure*}[tp]
  \centering
  \qualgrid{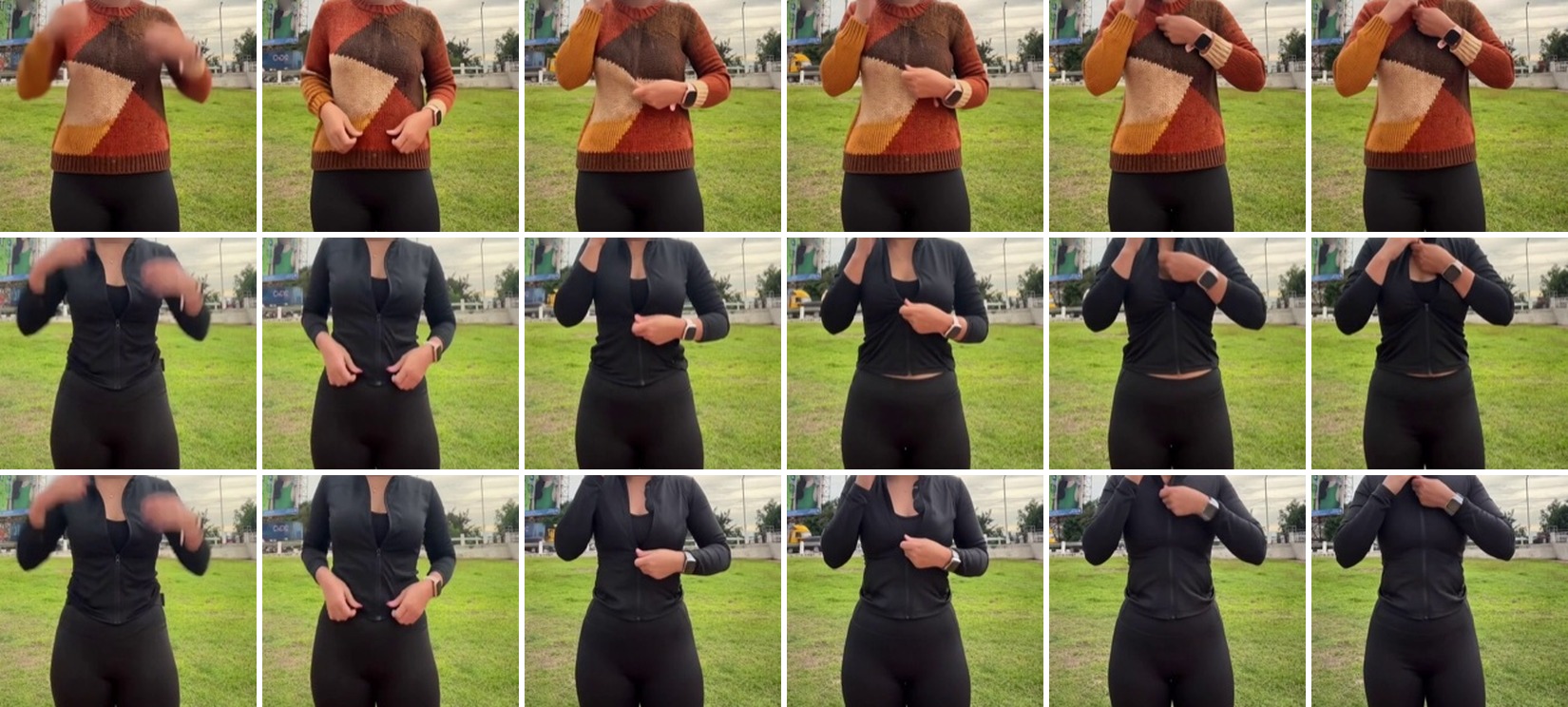}{0.0, 0.5, 1.0, 1.5, 2.0, 2.5}
  \caption{Garment zipping. The base model leaves the chest open as the hands reach
  the collar; ours closes the jacket up to the collar.}
  \label{fig:qual-zip-09}
\end{figure*}

\begin{figure*}[tp]
  \centering
  \qualgrid{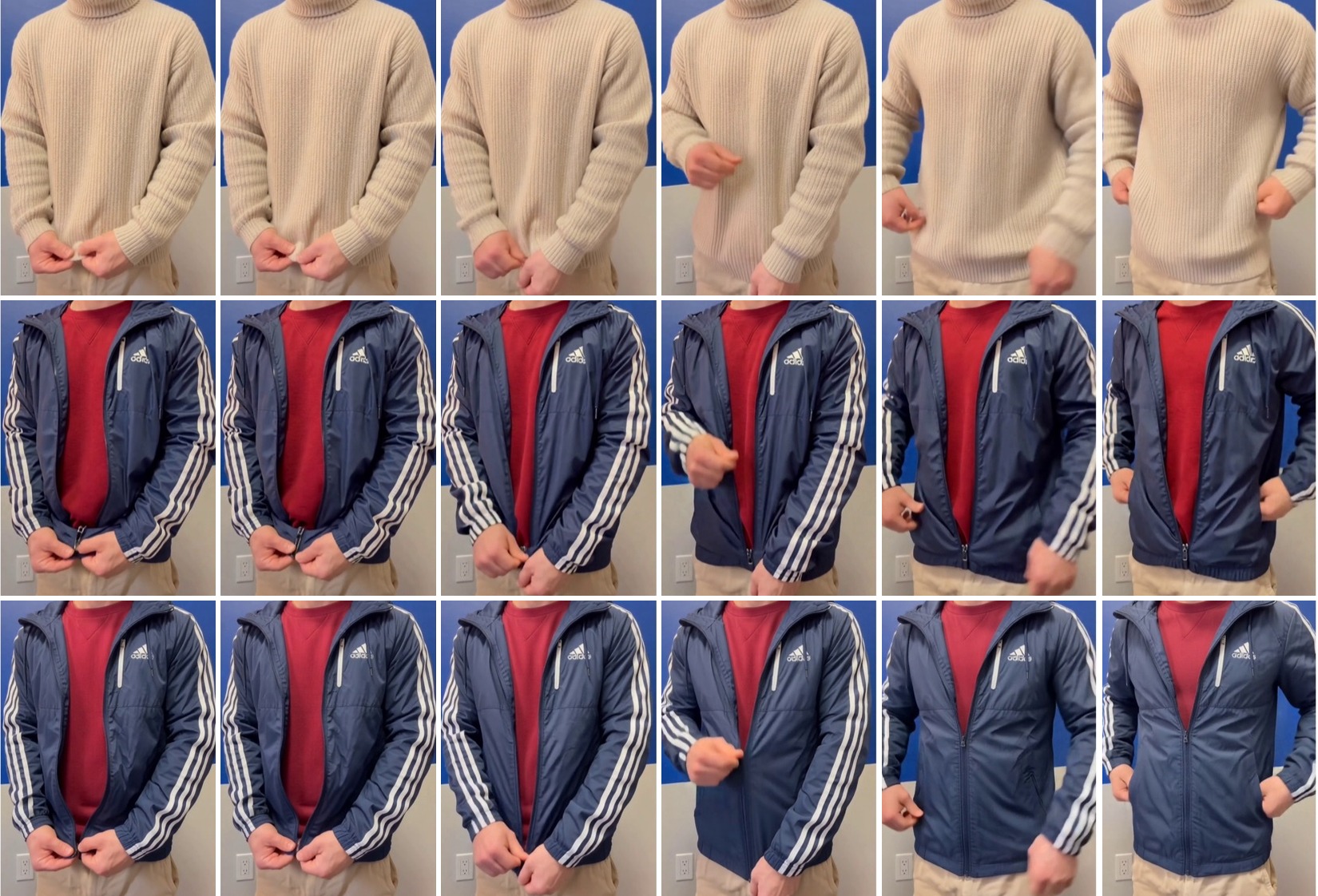}{0.0, 0.4, 0.8, 1.2, 1.6, 2.0}
  \caption{Garment zipping. The base model keeps the jacket open over the red
  sweater; ours closes it from the hem to the chest after the pull.}
  \label{fig:qual-zip-10}
\end{figure*}

\begin{figure*}[tp]
  \centering
  \qualgrid{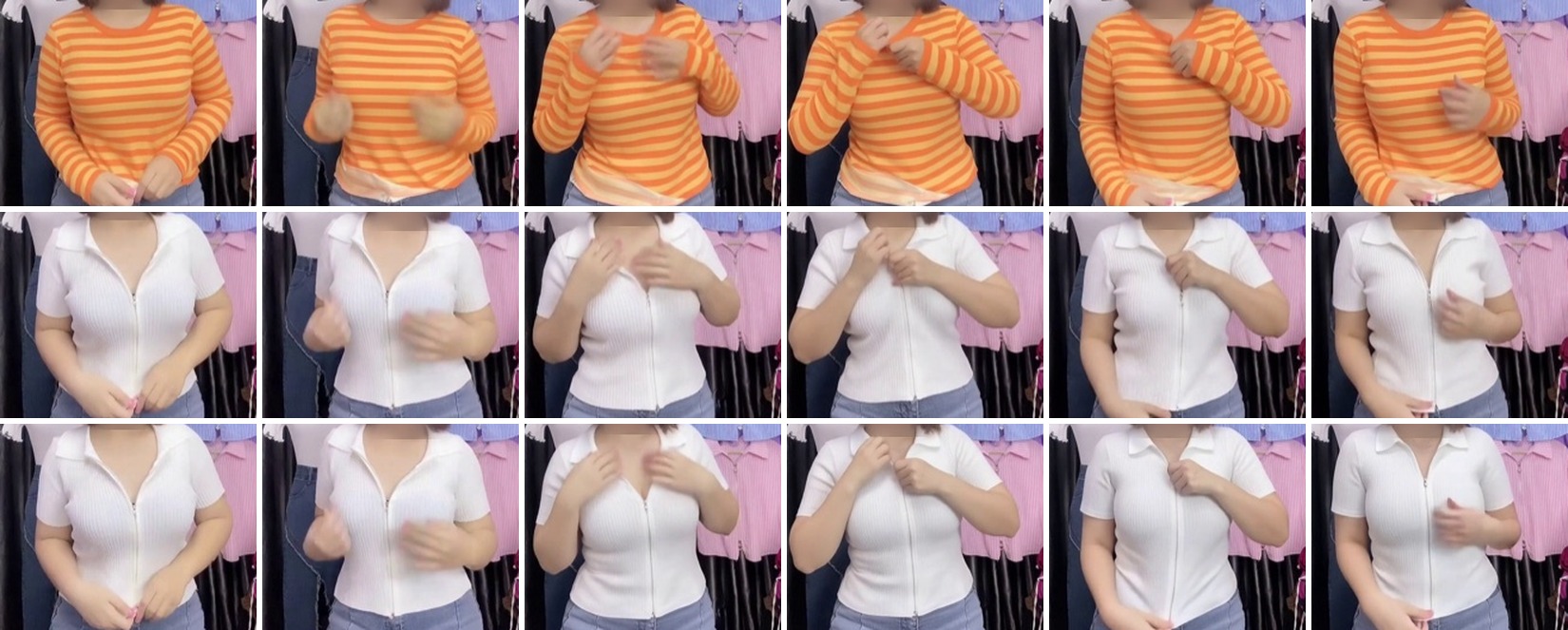}{0.0, 0.8, 1.6, 2.4, 3.2, 4.0}
  \caption{Garment zipping. The base model leaves the top open at the chest; ours
  closes it to the collar as the hands move up.}
  \label{fig:qual-zip-11}
\end{figure*}

\begin{figure*}[tp]
  \centering
  \qualgrid{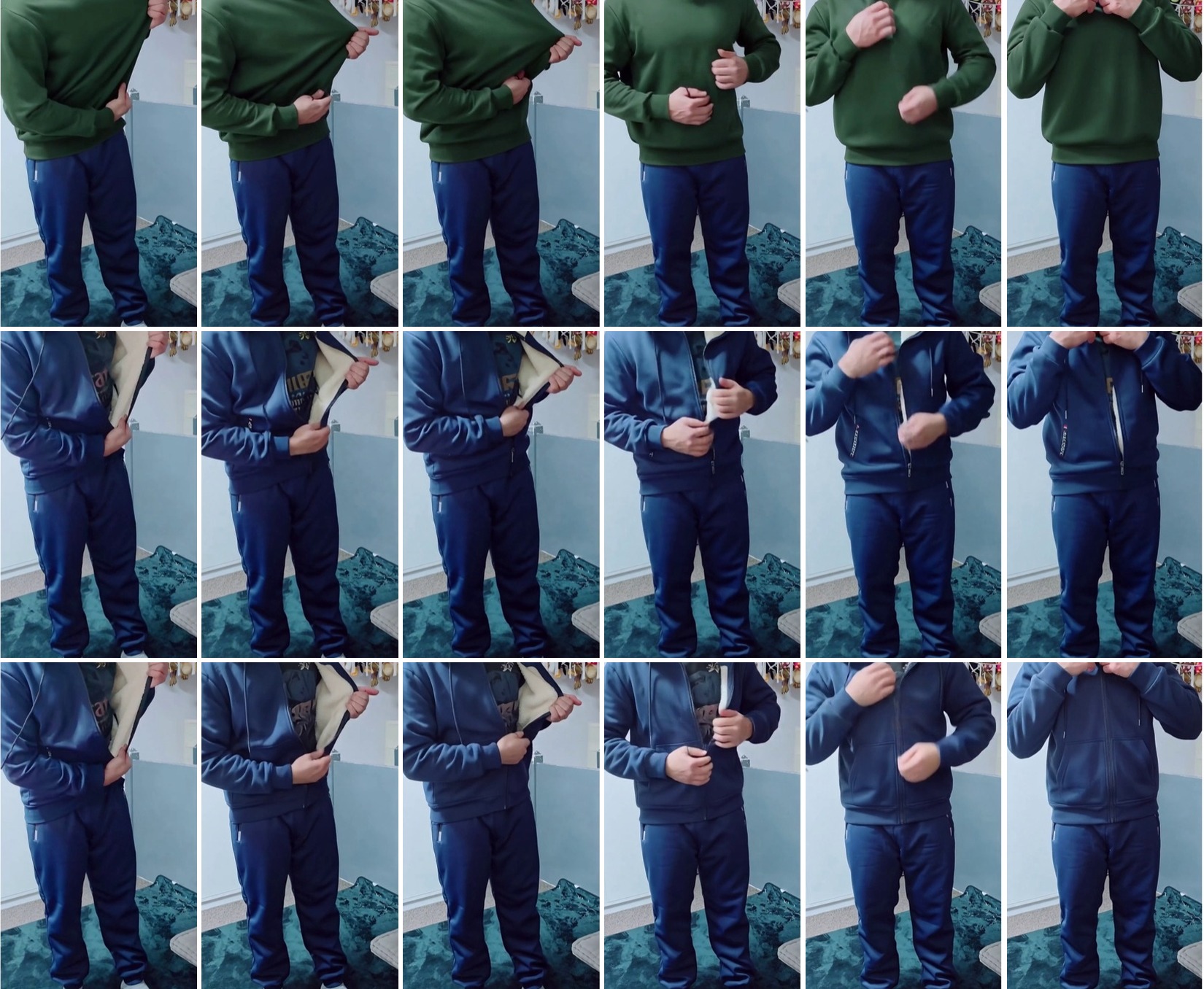}{0.0, 0.5, 1.0, 1.5, 2.0, 2.5}
  \caption{Garment zipping. The base model leaves the fleece lining exposed while
  the hand pulls up; ours closes the jacket with the hand.}
  \label{fig:qual-zip-12}
\end{figure*}

Figures~\ref{fig:qual-ball-01}--\ref{fig:qual-zip-12} show examples
from four interactions, one example per figure. Each figure shows six time
steps in three rows: the input video, the rollout from the distilled base
model $\theta_D$, and the rollout from our model after RTR with DAVPO. Each column shows the input and generated outputs at the same time.

\begin{itemize}
  \item \emph{Ball interaction} (Figures~\ref{fig:qual-ball-01}--\ref{fig:qual-ball-12}):
  the ball interaction tasks of Section~\ref{sec:exp-setup}. The ball has been
  removed from the input video, and the model must restore it in alignment
  with the person's throws, catches, dribbles, and kicks.
  \item \emph{Punching bag interaction}
  (Figures~\ref{fig:qual-bag-01}--\ref{fig:qual-bag-12}):
  the input shows a person punching the air, and the model must add a
  hanging bag within reach that moves when the punches land.
  \item \emph{Cat following}
  (Figures~\ref{fig:qual-cat-01}--\ref{fig:qual-cat-13}): the input
  shows a person walking, and the model must add a cat that walks along
  with the person.
  \item \emph{Garment zipping}
  (Figures~\ref{fig:qual-zip-01}--\ref{fig:qual-zip-12}): the model must
  replace the person's top with a zip-up garment whose closure follows the
  zipping motion of the hands.
\end{itemize}

Across these examples, the base model fails to generate objects that respond appropriately to the user's input motion: a ball remains suspended in air, a bag stays upright when struck, a cat remains seated as the person walks away, and a jacket stays open despite the hands performing a zipping motion. In contrast, our model successfully renders these interactions and maintains their consistency over long horizons.

\section{Live Deployment Results}
\label{appendix:live}

\begin{figure*}[tp]
  \centering
  \livegrid{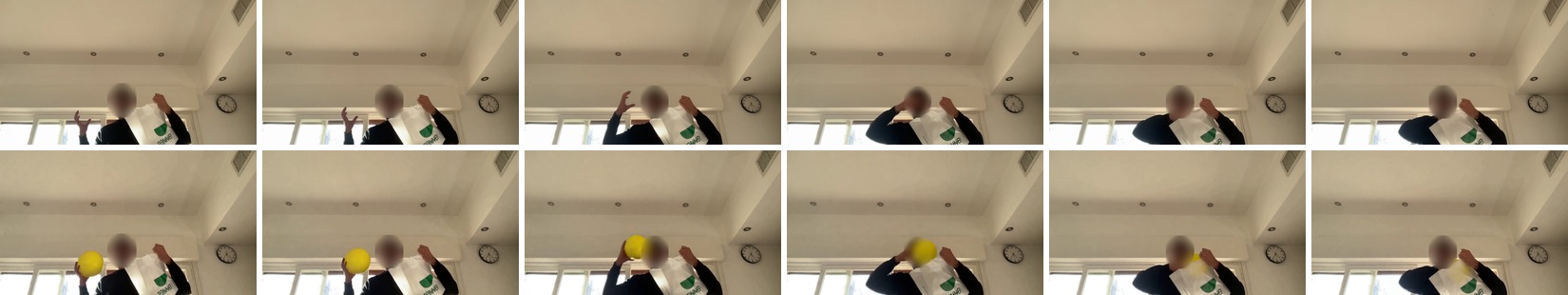}{6.8, 7.1, 7.4, 7.7, 8.0, 8.3}
  \caption{Live session, ball interaction. The person lifts the ball and
  lowers it into the paper bag; the ball disappears into the bag with the
  hand.}
  \label{fig:live-ball-1}
\end{figure*}

\begin{figure*}[tp]
  \centering
  \livegrid{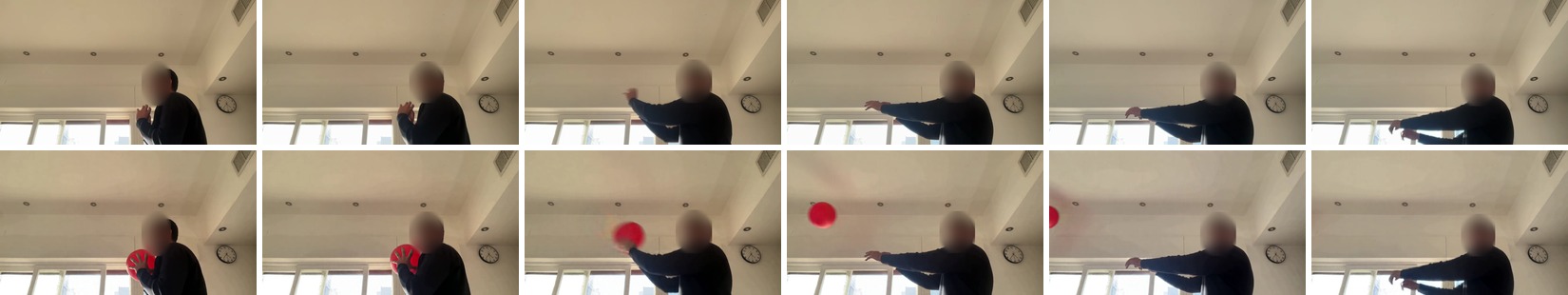}{7.0, 7.2, 7.4, 7.6, 7.8, 8.0}
  \caption{Live session, ball interaction. The ball leaves the hand at the
  release of the throw and flies out of the frame.}
  \label{fig:live-ball-2}
\end{figure*}

\begin{figure*}[tp]
  \centering
  \livegrid{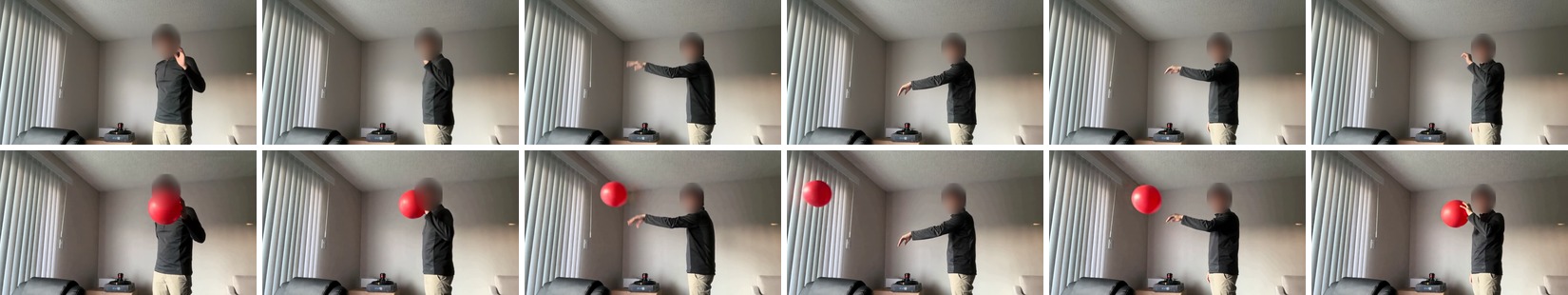}{31.0, 31.4, 31.8, 32.3, 32.7, 33.1}
  \caption{Live session, ball interaction. The person throws the ball
  across the room, and the ball comes back to the hand as it closes for the
  catch.}
  \label{fig:live-ball-3}
\end{figure*}

\begin{figure*}[tp]
  \centering
  \livegrid{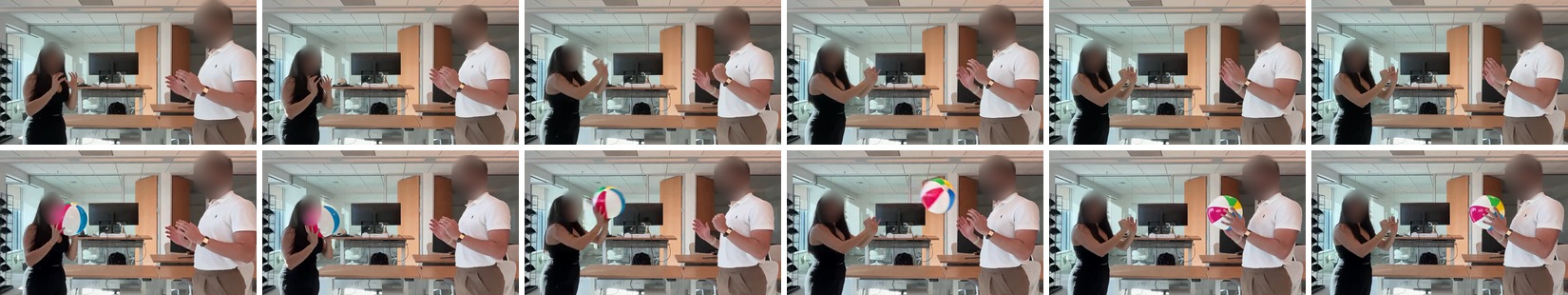}{3.6, 3.9, 4.1, 4.4, 4.6, 4.9}
  \caption{Live session, ball interaction. The woman passes the beach ball
  in an arc to the man, who catches it.}
  \label{fig:live-ball-4}
\end{figure*}

\begin{figure*}[tp]
  \centering
  \livegrid{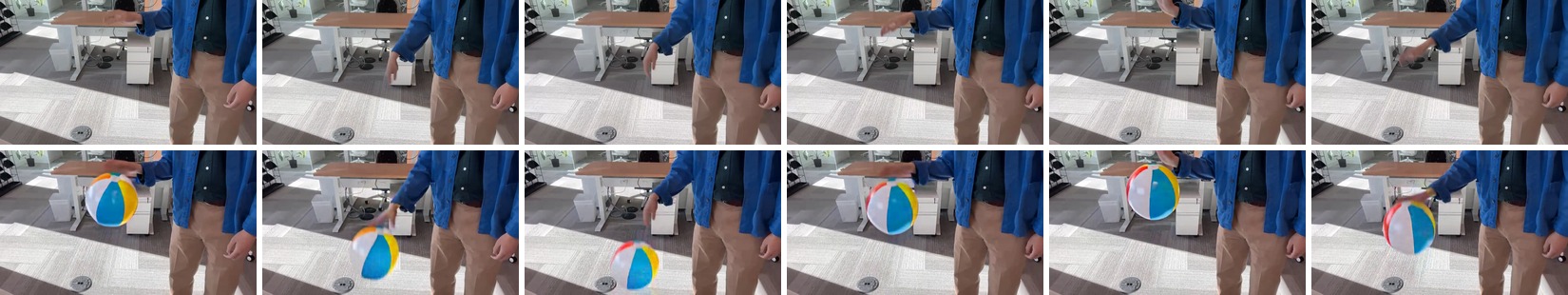}{38.1, 38.3, 38.4, 38.5, 38.6, 38.7}
  \caption{Live session, ball interaction. The hand pats the beach ball
  down; the ball drops toward the floor and bounces back up to the hand.}
  \label{fig:live-ball-5}
\end{figure*}

\begin{figure*}[tp]
  \centering
  \livegrid{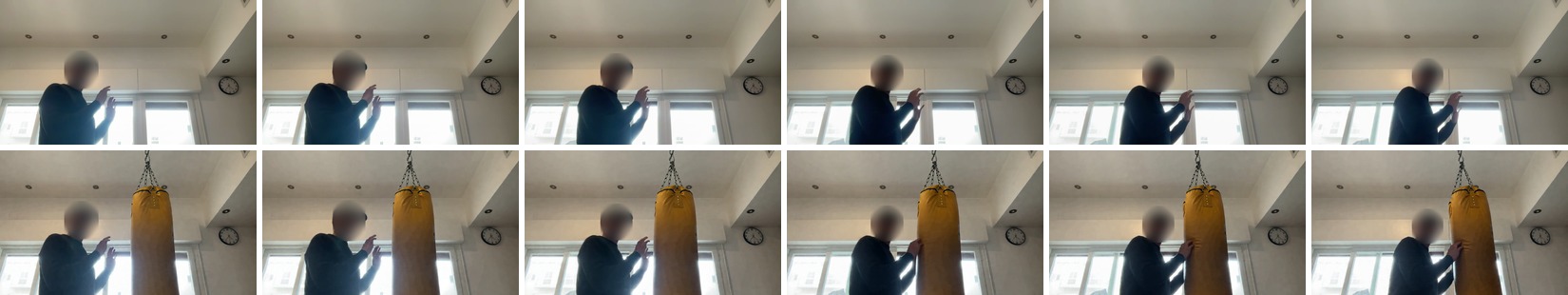}{2.1, 2.3, 2.6, 2.8, 3.1, 3.3}
  \caption{Live session, punching bag interaction. The hand touches
  the bag lightly, and the bag's surface creases under it without swinging.}
  \label{fig:live-bag-1}
\end{figure*}

\begin{figure*}[tp]
  \centering
  \livegrid{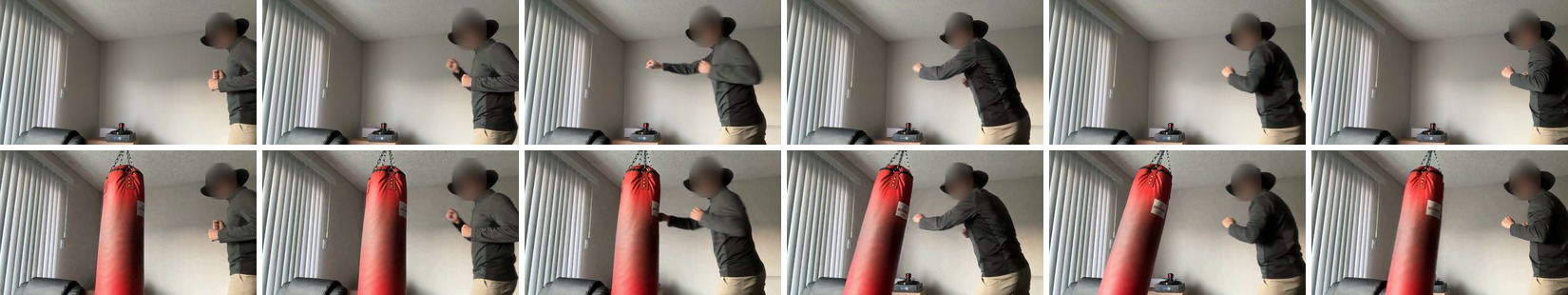}{2.2, 2.5, 2.8, 3.2, 3.5, 3.8}\par\vspace{6pt}
  \livegrid{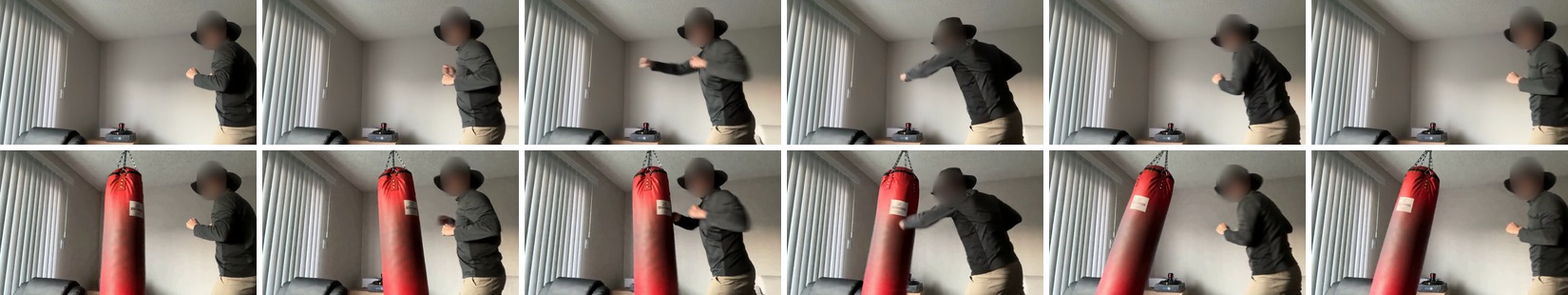}{4.0, 4.3, 4.6, 4.8, 5.1, 5.4}
  \caption{Live session, punching bag interaction. Two consecutive punches.
  In each, the bag hangs within reach before the punch, tilts away when the
  fist lands, and swings back.}
  \label{fig:live-bag-2}
\end{figure*}

\begin{figure*}[tp]
  \centering
  \livegrid{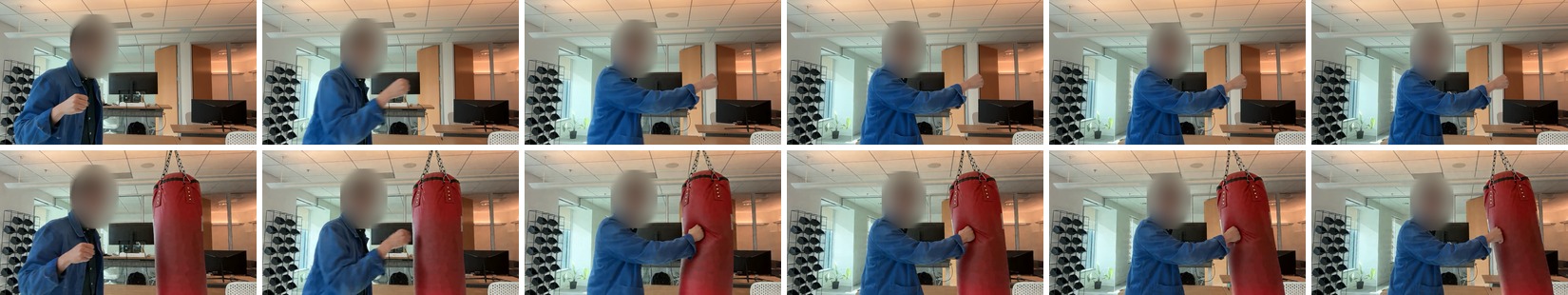}{6.9, 7.1, 7.3, 7.4, 7.6, 7.8}
  \caption{Live session, punching bag interaction. The bag hangs beside the
  boxer and is pushed back when the punch lands.}
  \label{fig:live-bag-3}
\end{figure*}

\begin{figure*}[tp]
  \centering
  \livegrid{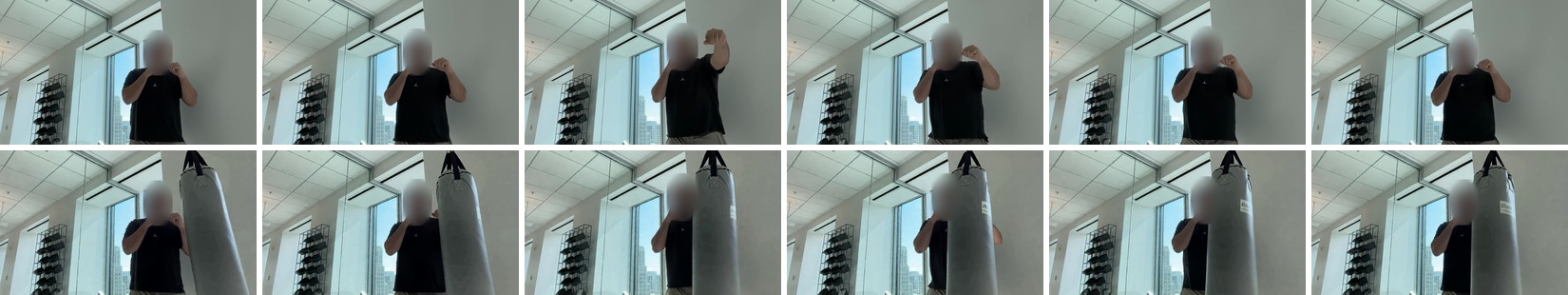}{25.2, 25.5, 25.7, 26.0, 26.2, 26.5}\par\vspace{6pt}
  \livegrid{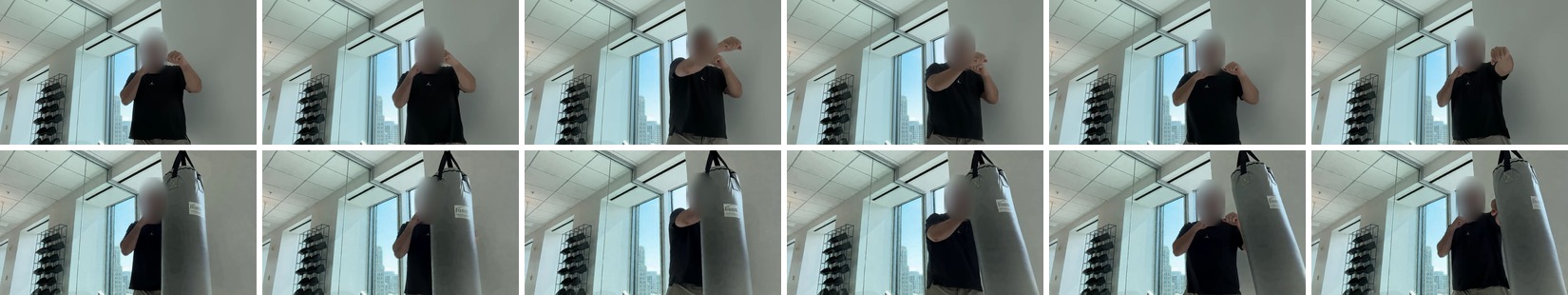}{26.6, 26.9, 27.2, 27.4, 27.7, 28.0}
  \caption{Live session, punching bag interaction. Two consecutive
  combinations. The bag swings away from the boxer after each punch and
  swings back toward the boxer.}
  \label{fig:live-bag-4}
\end{figure*}

\begin{figure*}[tp]
  \centering
  \livegrid{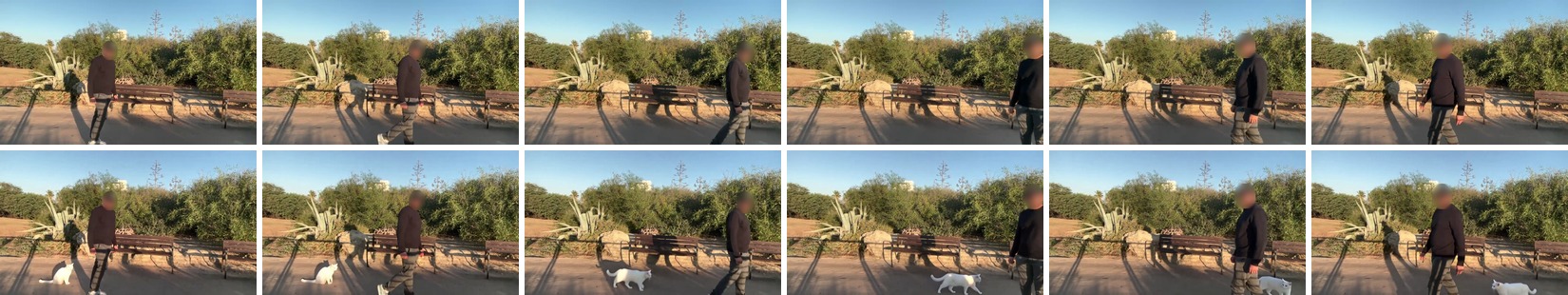}{1.5, 2.8, 4.1, 5.4, 6.7, 8.0}
  \caption{Live session, cat following. The white cat starts beside the
  standing person and walks along the path with them as they cross the
  frame.}
  \label{fig:live-cat-1}
\end{figure*}

\begin{figure*}[tp]
  \centering
  \livegrid{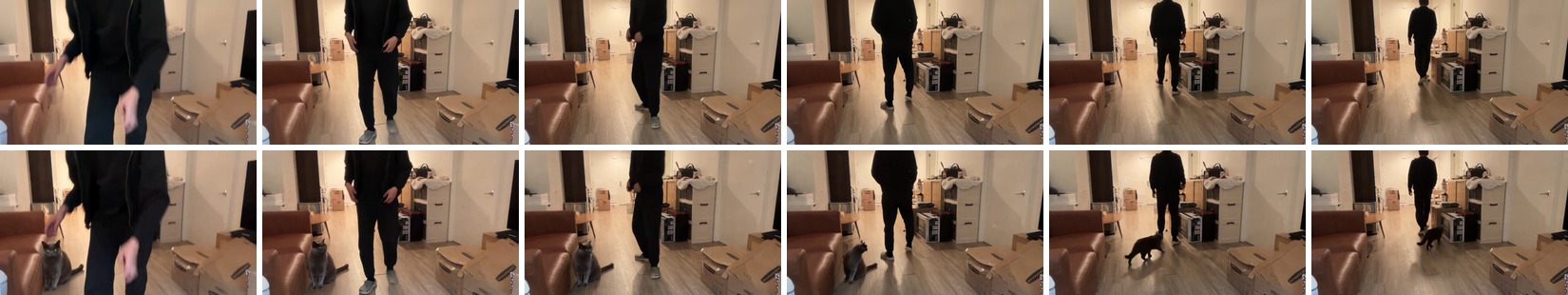}{3.0, 3.9, 4.8, 5.8, 6.7, 7.6}
  \caption{Live session, cat following. As the person walks away down
  the hallway, the cat gets up from beside the sofa and follows.}
  \label{fig:live-cat-3}
\end{figure*}

\begin{figure*}[tp]
  \centering
  \livegrid{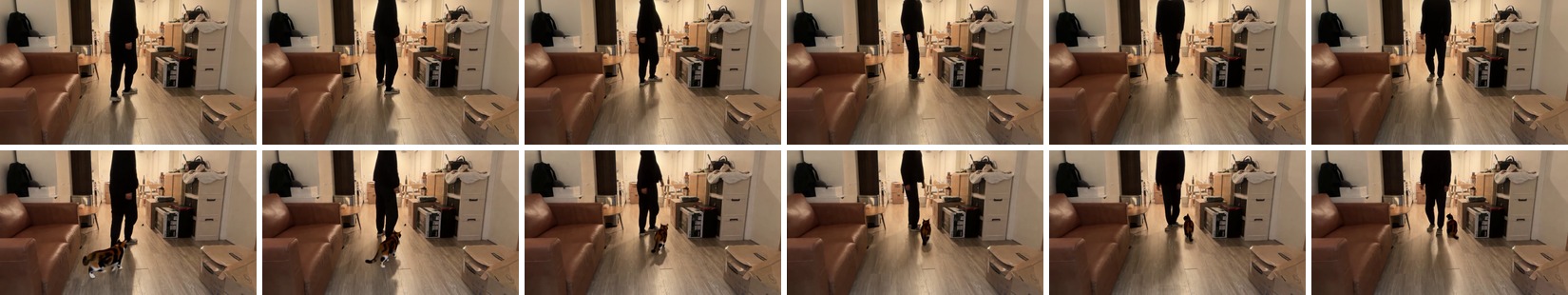}{5.0, 5.8, 6.6, 7.5, 8.3, 9.1}
  \caption{Live session, cat following. As the person walks away down
  the hallway, the cat walks behind them.}
  \label{fig:live-cat-4}
\end{figure*}

\begin{figure*}[tp]
  \centering
  \livegrid{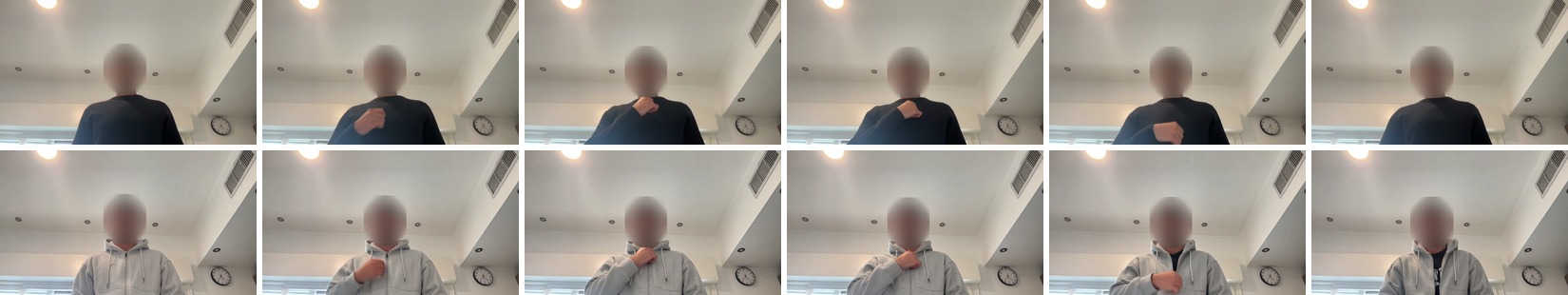}{1.5, 2.1, 2.6, 3.2, 3.7, 4.3}\par\vspace{6pt}
  \livegrid{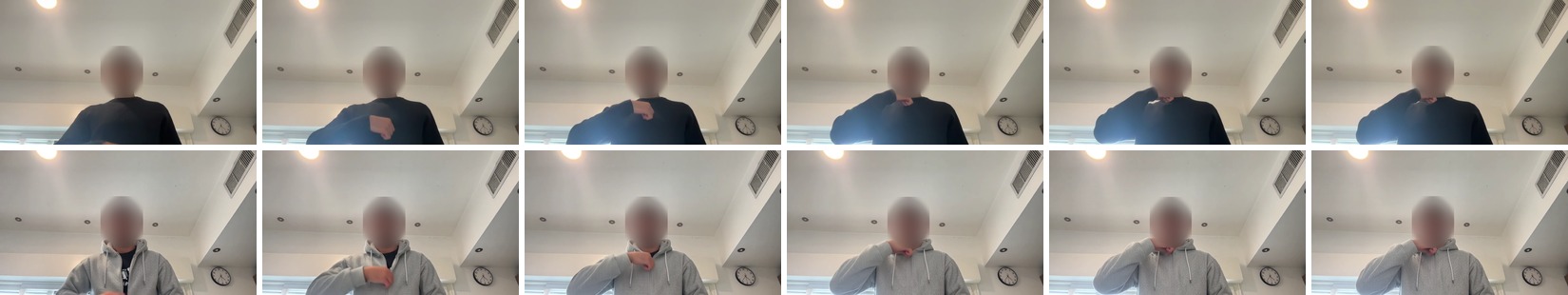}{6.1, 6.3, 6.5, 6.6, 6.8, 7.0}
  \caption{Live session, garment zipping. Top: the hoodie closes as the
  hand moves up the chest and opens again as the hand moves back down.
  Bottom: the hand pulls up to the collar, and the hoodie closes with it.}
  \label{fig:live-zip-1}
\end{figure*}

\begin{figure*}[tp]
  \centering
  \livegrid{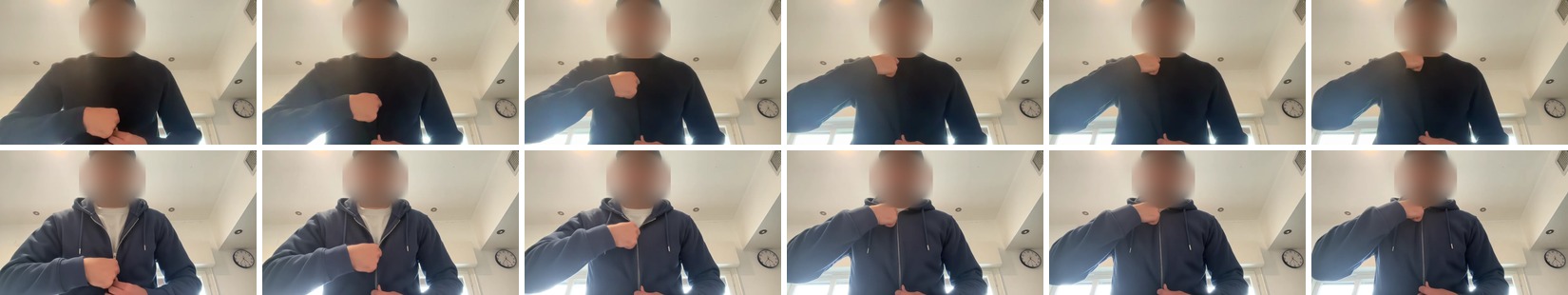}{9.5, 9.8, 10.1, 10.4, 10.7, 11.0}
  \caption{Live session, garment zipping. The hoodie closes from the waist
  to the collar as the hand moves up.}
  \label{fig:live-zip-2}
\end{figure*}

\begin{figure*}[tp]
  \centering
  \livegrid{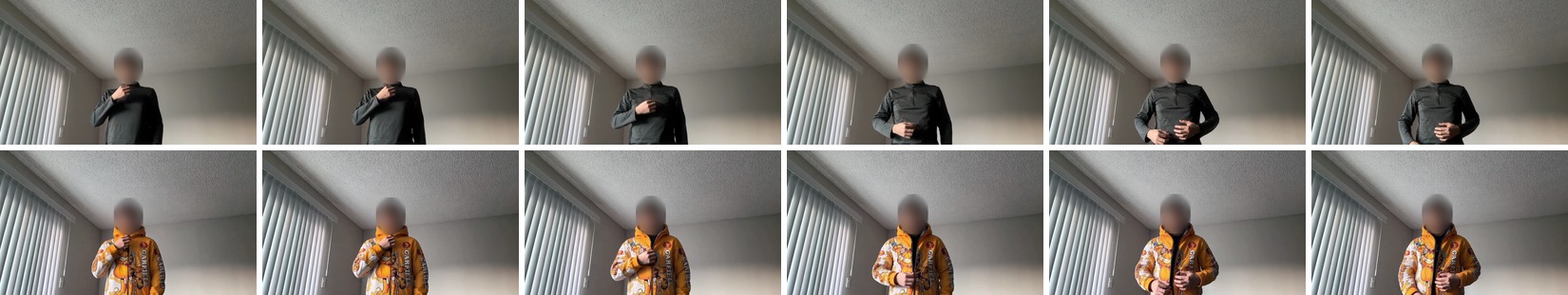}{1.9, 2.6, 3.3, 4.1, 4.8, 5.5}
  \caption{Live session, garment zipping. The hand moves down from the
  collar, and the jacket opens.}
  \label{fig:live-zip-3-1}
\end{figure*}

\begin{figure*}[tp]
  \centering
  \livegrid{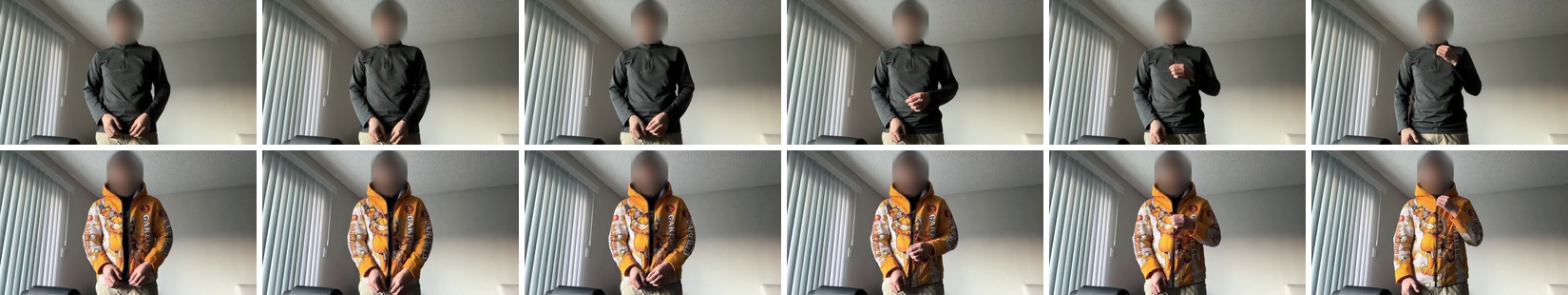}{47.0, 48.1, 49.1, 50.2, 51.2, 52.3}
  \caption{Live session, garment zipping. The hand moves up from the waist, and
  the jacket closes; the jacket keeps the same print as in the earlier
  segment.}
  \label{fig:live-zip-3-2}
\end{figure*}

\begin{figure*}[tp]
  \centering
  \livegrid{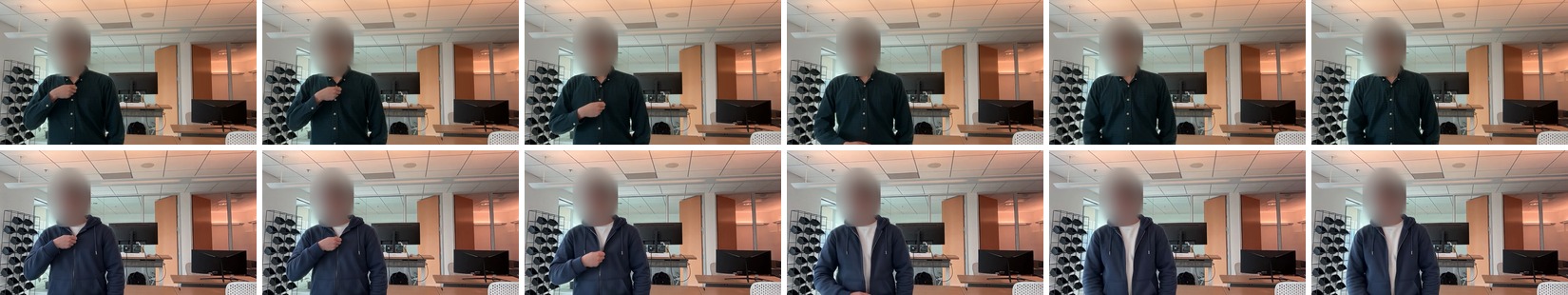}{2.9, 3.3, 3.7, 4.2, 4.6, 5.0}
  \caption{Live session, garment zipping. The hand moves down from the
  chest, and the hoodie opens.}
  \label{fig:live-zip-4}
\end{figure*}

\begin{figure*}[tp]
  \centering
  \livegrid{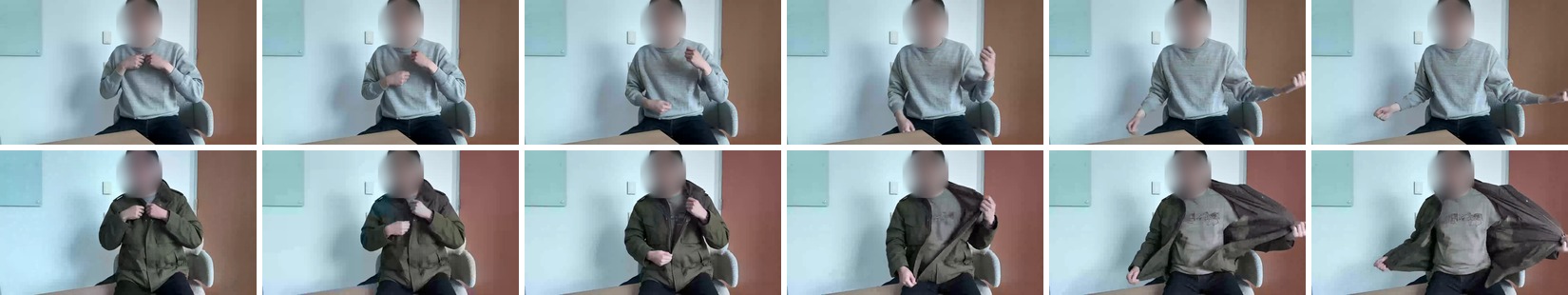}{4.4, 4.8, 5.2, 5.6, 6.0, 6.4}
  \caption{Live session, garment zipping. As the arms spread apart, the
  jacket opens, and its two sides follow the hands outward.}
  \label{fig:live-zip-5}
\end{figure*}

\begin{figure*}[tp]
  \centering
  \livegrid{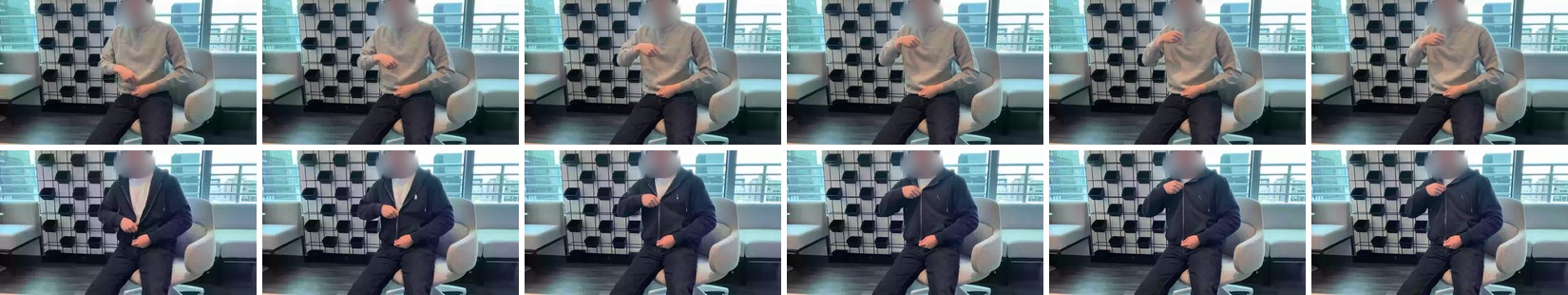}{5.1, 5.5, 5.9, 6.3, 6.7, 7.1}\par\vspace{6pt}
  \livegrid{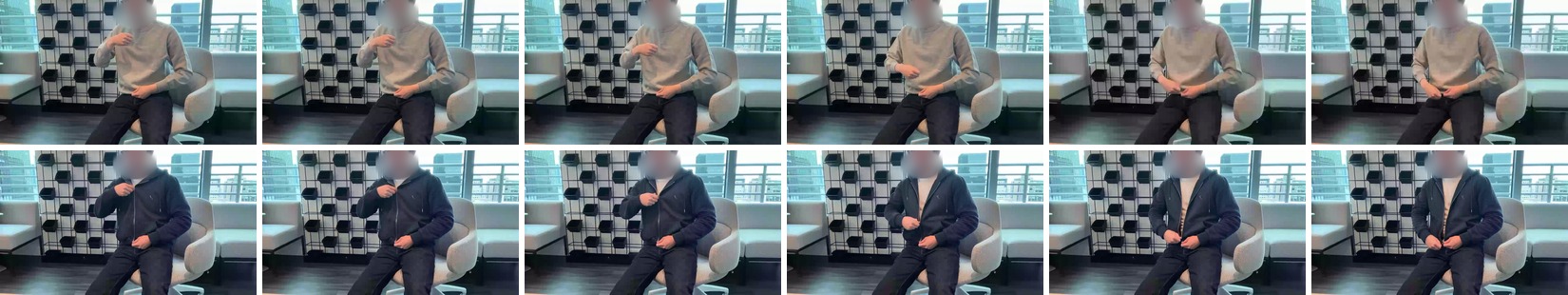}{7.1, 7.5, 7.9, 8.2, 8.6, 9.0}
  \caption{Live session, garment zipping. Top: the hand moves up, and the
  hoodie closes. Bottom: the hand moves back down, and the hoodie opens.}
  \label{fig:live-zip-6}
\end{figure*}

Figures~\ref{fig:live-ball-1}--\ref{fig:live-zip-6} show
frames recorded from live sessions, in which our post-trained few-step
generators run in real time. The input is the user's
camera stream and the output is the generated stream shown back to the
user. Times above each grid are measured from the start of the session.

\begin{itemize}
  \item \emph{Ball interaction} (Figures~\ref{fig:live-ball-1}--\ref{fig:live-ball-6})
  \item \emph{Punching bag interaction} (Figures~\ref{fig:live-bag-1}--\ref{fig:live-bag-4})
  \item \emph{Cat following} (Figures~\ref{fig:live-cat-1}--\ref{fig:live-cat-4})
  \item \emph{Garment zipping} (Figures~\ref{fig:live-zip-1}--\ref{fig:live-zip-6})
\end{itemize}

\paragraph{Long-horizon generation.}
Can RTR support real-time generation over long horizons that far exceed
the duration of its training videos while continuously responding to
the user's motion? We measure the duration of each recorded session
in Figure~\ref{fig:live-durations}. The median session lasts 48\,s,
while the longest session streams continuously for 16.5 minutes,
far exceeding the duration of the videos used for training.
These results show that the distilled autoregressive model
trained with RTR can maintain high-quality generation over long
horizons while accurately rendering interactions in response to
the user's actions.

\begin{center}
\includegraphics[width=0.55\linewidth]{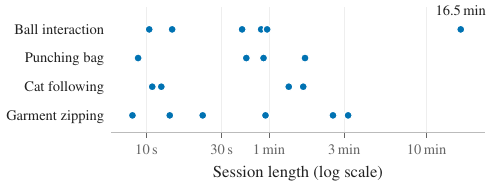}
\captionof{figure}{Duration of each live session shown in
Figures~\ref{fig:live-ball-1}--\ref{fig:live-zip-6}.
The median session lasts 48\,s, while the longest lasts 16.5 minutes.}
\label{fig:live-durations}
\end{center}

\clearpage

\begin{figure*}[tp]
  \centering
  \livegrid{ball_01}{30.4, 30.6, 30.9, 31.1, 31.4, 31.6}
  \caption{Live session, ball interaction. The man passes the basketball
  in an arc across the room to the woman, who catches it.}
  \label{fig:live-ball-6}
\end{figure*}

\begin{figure*}[tp]
  \centering
  \livegrid{cat_01}{1.0, 2.4, 3.8, 5.2, 6.6, 8.0}
  \caption{Live session, cat following. The cat walks with the person as
  they cross the plaza and stays near their feet when they stop.}
  \label{fig:live-cat-2}
\end{figure*}

\end{document}